\pdfoutput=1
\documentclass{article}
\PassOptionsToPackage{sort}{natbib}
\usepackage{iclr2027_conference,times}
\setcitestyle{numbers,square,citesep={,}}
\usepackage[utf8]{inputenc}
\usepackage[T1]{fontenc}
\usepackage{amsmath,amssymb,mathtools}
\usepackage{graphicx,booktabs,array,tabularx,multirow}
\usepackage{flafter,needspace,wrapfig,float,capt-of}
\usepackage{placeins}
\usepackage{algorithm,algpseudocode}
\providecommand{\theHalgorithm}{\arabic{algorithm}}
\usepackage{microtype,xcolor}
\usepackage{tikz,pgfplots}
\usetikzlibrary{arrows.meta,positioning,fit,backgrounds}
\pgfplotsset{compat=1.18}
\usepackage{hyperref}

\hypersetup{colorlinks=true,citecolor=blue,linkcolor=black,urlcolor=black,pdftitle={MLP Cache: A Post-Hoc Memory-Compute Trade-off for Transformer Inference},pdfauthor={Huzheng Yang, Yiqiao Huang, Qingqiao Hu, Dongdi Zhao, Jiaxing Zhang, Di Fu}}

\newcommand{\norm}[1]{\left\lVert #1\right\rVert}
\newcommand{\ind}{\mathbf{1}}
\newcommand{\method}{MLP Cache}
\newcommand{\runin}[1]{\noindent\textbf{\textit{#1}}\ }
\newcommand{\introrunin}[1]{\noindent\textit{#1}\ }
\newcommand{\papertablestyle}{\footnotesize\setlength{\tabcolsep}{1.5pt}\renewcommand{\arraystretch}{1}}

\title{MLP Cache: A Post-Hoc Memory–Compute \\ Trade-off for Transformer Inference}
\author{%
\textbf{Huzheng Yang\textsuperscript{\textdaggerdbl}\enspace Yiqiao Huang\enspace Qingqiao Hu\enspace Dongdi Zhao}\\[2pt]
\textbf{Jiaxing Zhang\thanks{\raggedright Corresponding author: Jiaxing Zhang (\href{mailto:jiaxing.zhang@bytedance.com}{jiaxing.zhang@bytedance.com}).}\quad Di Fu\thanks{Team lead: Di Fu (\href{mailto:yejin.miracle@bytedance.com}{yejin.miracle@bytedance.com}).\quad\textsuperscript{\textdaggerdbl}Huzheng Yang (\href{mailto:huze.yann@gmail.com}{huze.yann@gmail.com}).}}\\[4pt]
\normalfont TikTok}
\iclrfinalcopy

\begin{document}
\maketitle
\lhead{Preprint.}
\begin{abstract}
MLPs impose substantial inference cost in Transformers by applying a full, high-capacity transformation to every token. Deployed workloads revisit recurring regions of the MLP input space, which creates an opportunity for compute reuse beyond exact-match caching. We introduce MLP Cache, a post-hoc cache that stores compact local predictors of a frozen MLP without retraining the backbone. The central challenge is to allocate limited memory across region scale and predictor capacity: broader regions cover more inputs but may require larger predictors, while finer regions are easier to approximate but require more entries. MLP Cache constructs a coarse-to-fine hierarchy using shared graph-spectral coordinates, whose signs define candidate regions and whose continuous values provide features for region-specific predictors. Tree dynamic programming selects region--predictor pairs to maximize workload coverage under memory and approximation-error budgets. On frozen Qwen3.5-9B, MLP Cache replaces 24--28\% of MLP calls in the cached layers on MME-Coarse and MMStar-Coarse. A cached layer saves time when its hit rate times the time one hit saves exceeds its fixed cost of routing and lookup, so the gain is largest in batch-one decoding, where a hit skips the layer's weight reads. At batch one on an Apple M5 Pro, a cache that holds 1.2~GiB in memory makes decoding $1.20\times$ faster with a 0.56-point change in MME-Coarse accuracy, and one that holds about 8~GiB makes it $1.38\times$ faster at a cost of about 3 points; with this larger cache, decoding stays faster up to batch 8. On an A100, batch-one decoding is $1.09$--$1.15\times$ faster against a baseline that runs each decode step as one CUDA graph. A controlled single-MLP benchmark shows that the gain grows with the size of the MLP.

\smallskip\noindent Project page: \url{https://huzeyann.github.io/mlp-cache.html}
\end{abstract}

\newcommand{\introexamplescaption}{%
\textbf{MLP Cache reuses local computation across distinct multimodal requests.}
Despite different images, questions, and answers, cache hits appear across visual tokens and recurring question/answer-option structure.
Orange intensity indicates the fraction of layers in which each token's MLP call is served by the cache.
Both examples use the same $B=4$ GiB/layer, $\tau=.003$ cache on the official MMStar option-letter prompt.%
}

\begin{figure}[h]
\centering
\vspace{-8pt}
\includegraphics[width=\linewidth]{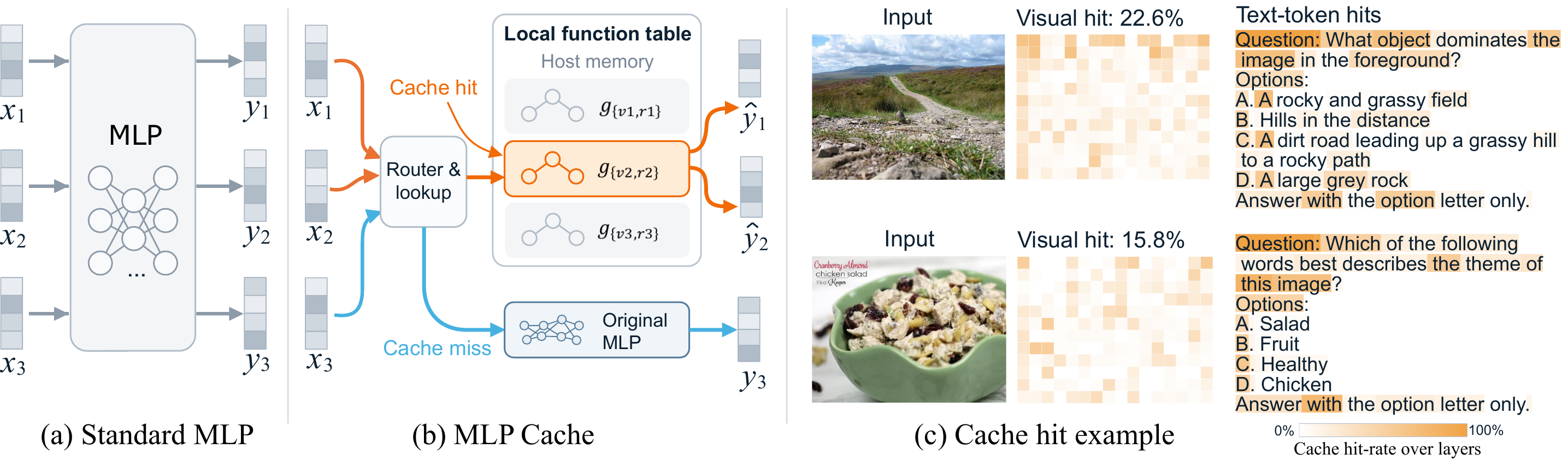}
\vspace{-10pt}
\caption{A standard MLP use full-capacity function for every input, \textbf{MLP Cache} lookup a saved local function for recurring inputs, thus trade memory for compute. Cache hits appear on recurring image background and question-option templates, non-recurring question content don't use cache.}
\vspace{-2pt}
\label{fig:intro-overview}
\end{figure}

\section{Introduction}
\label{sec:introduction}

\introrunin{The cache opportunity.}
A model is trained to cover a broad range of tasks and inputs, while a particular deployment typically serves a much narrower range of requests.
Task-specific recurring prompt and visual patterns induce recurring MLP activations, yet every such activation is still processed by the same full-range MLP. Rather than recomputing the full MLP, can frequently visited portions of the MLP input--output map be cached as much smaller functions?
MLP Cache explores this possibility by storing compact local functions of a frozen MLP.
Figure~\ref{fig:intro-overview} makes the opportunity concrete for VQA: across two distinct image--question pairs, cache hits cover background visual patches as well as recurring question template and answer-option structure.

Existing memory--compute methods establish the value of memory, but the deployment locality above poses a different allocation problem: once the checkpoint is fixed, which recurring parts of its computation deserve the memory budget? Learned-memory systems such as PKM, UltraMem, and Engram~\citep{lample2019pkm,huang2025ultramem,cheng2026engram} allocate memory as part of model training, so the allocation must reflect the workload anticipated during training or be adapted later. Table-based operator approximations such as MADDNESS~\citep{blalock2021maddness} and LUTI-MLP~\citep{sekikawa2020luti} instead replace neural computation with lookup or interpolation, but apply a fixed approximation scheme to the operator. Neither approach directly answers the question raised by deployment locality: once a dense checkpoint is fixed and its serving workload is observed, which parts of the frozen MLP are worth materializing in memory?

\begin{wrapfigure}{r}{0.36\linewidth}
\centering
\vspace{-7pt}
\includegraphics[width=0.97\linewidth]{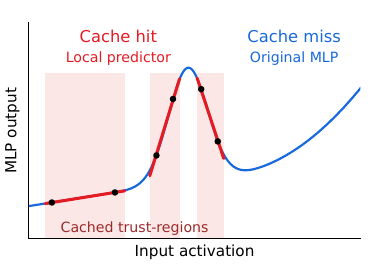}
\vspace{-10pt}
\caption{\raggedright{\textbf{Cache entries} store local functions over trust regions.}}
\label{fig:local-function-primitive}
\label{fig:piecewise-intro}
\vspace{-6pt}
\end{wrapfigure}

\introrunin{A post-hoc cache must use its limited memory budgets where it covers the most recurring computation.}
Each cache entry combines a region of activation space with a compact predictor for the frozen MLP within that region (Figure~\ref{fig:local-function-primitive}).
A broader region can replace more MLP evaluations, but the predictor must capture more variation in the function.
Refining the region makes the local mapping easier to approximate, but divides the workload among more entries.
Predictor capacity creates the same trade-off from the other direction: a larger predictor may preserve one broad region, while several smaller predictors may describe finer regions more efficiently.
MLP Cache therefore chooses \textbf{\textit{region extent}} and \textbf{\textit{predictor capacity}} together, with the goal to \textbf{\textit{maximize hit rate under approximation-error and memory budgets}}.

Storing a separate input projection for every local predictor would make the cache expensive as the number of regions grows. We therefore share a single input projection representation across regions and store only region-specific output projection. The difficulty is that the best shared representation is coupled with the cache structure itself: which representation are useful depends on the regions and predictor capacities being considered, while those choices in turn depend on the fitting error measured in that representation. Jointly optimizing the representation together with these discrete cache decisions would therefore entangle representation learning with region and capacity selection.

We decouple the two by deriving a fixed coordinate system from calibration activations using \textbf{graph-spectral embedding}. The spectral coordinates serve two roles: their continuous values are shared inputs to the local predictors, while their successive signs define nested, coarse-to-fine candidate regions. Once the coordinates are fixed, cache construction becomes a discrete selection problem over region--predictor pairs, choosing those that cover the most workload subject to approximation-error and memory budgets. The graph-spectral solve is expensive but entirely offline; we show that its coordinates can be accurately distilled into a lightweight MLP Router for fast inference.
Unlike principal components, which see only the covariance, spectral coordinates follow the clusters and folds of the activations; they are the better predictor features in every setting we test and gain most where the activations fold (Section~\ref{sec:proof-of-concept}).

\introrunin{When the memory--compute trade pays.}
On frozen Qwen3.5-9B, the cache replaces 24--28\% of MLP calls in the cached layers on MME-Coarse and MMStar-Coarse.
Whether hits save time follows one rule, which reproduces every measured decode change to within 0.3~ms per token: a cached layer pays when its hit rate times the time one hit saves exceeds its fixed cost.
The rule favors batch-one decoding, where a hit skips the layer's weight reads.
On an Apple M5 Pro, a cache that holds 1.2~GiB in memory makes batch-one decoding $1.20\times$ faster with a 0.56-point change in MME-Coarse accuracy, and one that holds about 8~GiB makes it $1.38\times$ faster at a cost of about 3 points and stays faster up to batch 8.
On an A100, batch-one decoding is $1.09$--$1.15\times$ faster against a single-CUDA-graph baseline.

Our contributions are threefold.
First, we identify a post-hoc computation-reuse opportunity in frozen Transformers: deployment workloads can repeatedly revisit local portions of an MLP's input--output map that can be stored and reused without retraining the model.
Second, we introduce \textit{MLP Cache}, which jointly selects region granularity and predictor capacity under memory and approximation-error constraints. Shared graph-spectral coordinates define both the candidate region hierarchy and predictor inputs.
Third, we characterize when the memory--compute trade pays.
A per-layer cost accounting on two platforms explains the measured full-model latency, and identifies three levers that we measure separately: larger MLPs, cheaper lookups, and partitions that cover more.

\section{Local Function Caching}
\label{sec:mlp-cache}
\label{sec:trust-region-reuse}

\begin{figure}[!htbp]
\centering
\includegraphics[width=\linewidth]{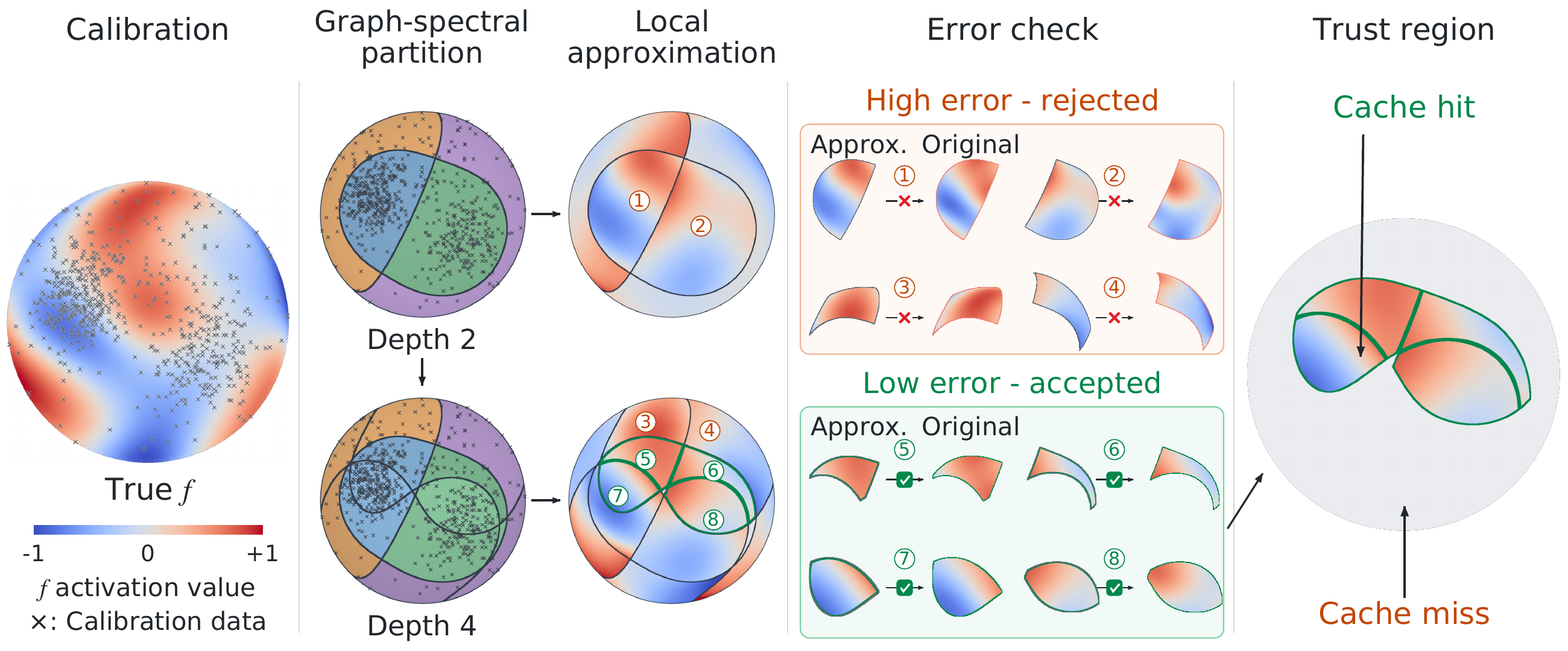}
\vspace{-20pt}
\caption{\textbf{Cache construction on calibration dataset for a frozen MLP function.}
Coarse candidate regions that fail the error check can be refined into smaller alternatives; low-error regions become cached trust regions, while the remaining inputs use the original MLP.
The schematic illustrates this coarse-to-fine construction for a scalar function.}
\vspace{-6pt}
\label{fig:reuse-concept}
\end{figure}

MLP Cache stores local approximations to an MLP and reuses them across different input activations.
Let $f(\mathbf{x})$ denote the MLP, held fixed during cache construction, and let
$\{(\mathbf{x}_i,f(\mathbf{x}_i))\}$ be calibration input--output pairs.
Each cache entry associates an activation region $\mathcal{R}_v$ with a predictor $g_{v,r}$ of capacity $r$.
The region determines which inputs the entry can serve, while the predictor determines its approximation error and storage cost.
Construction generates candidates at multiple region scales and predictor capacities, then searches for a non-overlapping selection under memory and approximation-error budgets.
Figure~\ref{fig:reuse-concept} illustrates this process.

\vspace{-4pt}

\subsection{Constructing Region--Predictor Candidates}
\label{sec:candidate-construction}
\label{sec:spectral-proposals}
\label{sec:candidate-regions}
\label{sec:shared-coordinates}
\label{sec:local-predictors}

A conventional rank-$r$ local predictor takes the form
$g_{v,r}(\mathbf{x})=\mathbf{c}_{v,r}+\mathbf{A}_{v,r}\mathbf{B}_{v,r}^{\top}\mathbf{x}$,
where $\mathbf{B}_{v,r}$ projects the input to $r$ coefficients and $\mathbf{A}_{v,r}$ reconstructs the output.
Storing a separate input projection for every region duplicates input-side parameters across the cache and requires an additional projection when an entry is evaluated.
We instead share a coordinate map $\widehat{\mathbf{s}}_{\phi}(\mathbf{x})\in\mathbb{R}^{m}$ across regions.
Each region selects an index set $\mathcal{I}_{v,r}\subseteq\{1,\ldots,m\}$, with $|\mathcal{I}_{v,r}|=r$, and predicts
\begin{equation}
g_{v,r}(\mathbf{x})
=
\mathbf{c}_{v,r}
+
\mathbf{W}_{v,r}
\widehat{\mathbf{s}}_{\phi,\mathcal{I}_{v,r}}(\mathbf{x}).
\label{eq:predictor}
\end{equation}
The coefficients $\mathbf{W}_{v,r}\in\mathbb{R}^{d_{\mathrm{mlp}}\times r}$ and
$\mathbf{c}_{v,r}\in\mathbb{R}^{d_{\mathrm{mlp}}}$ are fitted separately for each region, where $d_{\mathrm{mlp}}$ is the MLP output dimension.

The choice of shared representation affects which regions can be approximated accurately at a given capacity.
To decouple representation learning from region and capacity selection, we first construct graph-spectral coordinates from calibration activations.
For anchors $\{\mathbf{x}_i\}_{i=1}^{N_{\mathrm{base}}}$, we define
$A_{ij}=\tfrac12\exp(-\|\mathbf{x}_i-\mathbf{x}_j\|_2^2/(2\sigma^2))
+\tfrac12\exp(-\|\mathbf{x}_i-\mathbf{x}_j\|_2/\sigma)$,
with $\sigma$ chosen so that the mean anchor affinity is $0.8$.
Writing $D_{ii}=\sum_j A_{ij}$, we form
$\mathbf{S}=\mathbf{D}^{-1/2}\mathbf{A}\mathbf{D}^{-1/2}$ and solve
$\mathbf{S}\mathbf{u}_j=\lambda_j\mathbf{u}_j$.
The leading $m$ nontrivial eigenvectors define coordinates on the anchors; an out-of-sample extension provides targets $\mathbf{s}^{\star}(\mathbf{x})$ for additional activations.
We train a lightweight MLP Router to predict
$\widehat{\mathbf{s}}_{\phi}(\mathbf{x})\approx\mathbf{s}^{\star}(\mathbf{x})$ and then hold it fixed during candidate construction and selection.

Principal components see the activations only through their covariance; spectral coordinates follow distances along the activations, so the two essentially agree on Gaussian data and separate where the activations are clustered or folded (Appendix~\ref{app:pca-geometry}).
A single global $\sigma$ resolves dense and sparse regions at the same scale; local scaling~\citep{zelnik2004selftuning} instead replaces $\sigma^2$ and $\sigma$ in $A_{ij}$ by $\sigma_i\sigma_j$ and $\sqrt{\sigma_i\sigma_j}$, where $\sigma_i$ is the distance from anchor $i$ to its $k$-th nearest anchor and $k$ is chosen on held-out calibration questions.
We call this variant Local-bandwidth Spectral; nothing else changes.

Both construction and inference use the Router's predicted coordinates.
Their continuous values provide the features in Equation~\ref{eq:predictor}, while their signs define a nested hierarchy of candidate regions.
At depth $h$, the sign prefix is
\begin{equation}
\pi_h(\mathbf{x})
=
\left(
\operatorname{sign}^{+}(\widehat{s}_{\phi,1}(\mathbf{x})),\ldots,
\operatorname{sign}^{+}(\widehat{s}_{\phi,h}(\mathbf{x}))
\right),
\label{eq:spectral-prefix}
\end{equation}
where $\operatorname{sign}^{+}(t)=1$ for $t\geq0$ and $0$ otherwise.
Each observed prefix identifies a region $\mathcal{R}_v$; appending one sign subdivides it into at most two children.

For each eligible region, we fit predictors with capacities $r\in\{2,4,8,16,32\}$.
Nested orthogonal matching pursuit selects $r$ Router coordinates, and ridge regression estimates the corresponding $\mathbf{W}_{v,r}$ and $\mathbf{c}_{v,r}$.
This produces a candidate bank indexed by $(v,r)$, with alternatives spanning both region scale and predictor capacity.

\subsection{Selecting the Cache Under Memory and Error Budgets}
\label{sec:budgeted-selection}
\label{sec:joint-selection}

We measure each candidate by its coverage, approximation error, and storage cost.
Let $N$ be the total number of calibration MLP calls and $N^{\mathrm{hit}}_{v,r}$ the number served by candidate $(v,r)$.
The region's coverage is $\mathrm{Hit}(v,r)=N^{\mathrm{hit}}_{v,r}/N$, and the approximation error is
\vspace{-4pt}
\begin{equation}
\mathrm{Error}(v,r)
=
\frac{1}{N}
\sum_{i:\,\mathrm{served\ by}\,(v,r)}
\frac{
\|g_{v,r}(\mathbf{x}_i)-f(\mathbf{x}_i)\|_2^2
}{
\max\!\left\{
\|\mathbf{x}_i^{\mathrm{residual}}+f(\mathbf{x}_i)\|_2^2,
\delta
\right\}
}.
\label{eq:candidate-error}
\end{equation}
Here $\mathbf{x}_i^{\mathrm{residual}}$ is the residual stream entering the MLP block and $\delta>0$ is a numerical floor.
Calls that fall back to the original MLP contribute zero local approximation error but remain in the denominator $N$.
We use $\mathrm{Memory}(v,r)$ to denote serialized predictor storage.

A cache policy $\mathcal{P}$ contains selected region--predictor pairs $(v,r)$.
Selecting a predictor at a node excludes predictors at its descendants, so the retained regions are non-overlapping.
Policy coverage, error, and storage are therefore the sums of the corresponding candidate quantities.
Given an error budget $\tau$ and a predictor-memory budget $B$, the selection objective is
\vspace{-2pt}
\begin{equation}
\max_{\mathcal{P}}\ \mathrm{Hit}(\mathcal{P})
\quad\text{subject to}\quad
\mathrm{Error}(\mathcal{P})\leq\tau,
\qquad
\mathrm{Memory}(\mathcal{P})\leq B.
\label{eq:cache-policy-problem}
\end{equation}

\vspace{-6pt}
We search for a policy by assigning nonnegative prices $\lambda_{\mathrm{err}}$ and $\lambda_{\mathrm{mem}}$ to error and storage.
At each node, retaining a larger predictor competes with retaining predictors in finer descendant regions.
For example, a rank-16 parent stores 17 output vectors, whereas two rank-4 children store 10 in total.
For a fixed price pair, the candidate utility and the optimal
subtree utility are
\begin{equation}
\begin{aligned}
u(v,r)
&= \mathrm{Hit}(v,r)
 - \lambda_{\mathrm{err}}\mathrm{Error}(v,r)
 - \lambda_{\mathrm{mem}}\mathrm{Memory}(v,r), \\[4pt]
U(v)
&= \max\Bigl\{
    0,\;
    \max_r u(v,r),\;
    \sum_{c\in\operatorname{child}(v)} U(c)
   \Bigr\}.
\end{aligned}
\label{eq:tree-dp-main}
\end{equation}
The inner maximum ranges over eligible predictors at $v$.
The three options are fallback, retaining one predictor at $v$,
and combining policies from its children.
Bottom-up dynamic programming maximizes this utility for each
price pair.
We sweep a finite grid of prices and retain the highest-coverage
policy found that satisfies the construction budgets.

\phantomsection\label{sec:layer-selection}
Because the layer caches are selected independently, their approximation errors can interact during model execution.
We therefore calibrate the enabled-layer set using next-token KL divergence from the original model on calibration trajectories.
Starting with all layer caches enabled, we greedily disable the layer whose removal gives the lowest output KL divergence.

\runin{From coverage to latency.}
On every call a cached layer pays a fixed cost $c_{\mathrm{fix}}$ for the Router, the lookup and the merge, and it saves $s_{\mathrm{hit}}$ per hit, so it shortens a forward pass when $\mathrm{Hit}\cdot s_{\mathrm{hit}}>c_{\mathrm{fix}}$.
Both terms depend on the phase, batch size and hardware (Section~\ref{sec:runtime-performance}); layers that stop paying can be disabled at deployment without a rebuild.

\subsection{Selective Online Execution}
\label{sec:online-execution}
\label{sec:cache-application}

For a new activation $\mathbf{x}$, the Router predicts $\widehat{\mathbf{s}}_{\phi}(\mathbf{x})$.
An auxiliary support score rejects inputs with low predicted affinity to the calibration anchors before lookup.
For an accepted input, the coordinate signs determine the prefix in Equation~\ref{eq:spectral-prefix}, and lookup returns a retained entry if one exists.

\phantomsection\label{sec:predictor-support}
To limit extrapolation within a matched entry $(v,r)$, we also check the fitted range of every coordinate in $\mathcal{I}_{v,r}$.
A width parameter $\alpha$ scales each interval about its midpoint: $\alpha=1$ preserves the fitting range, $\alpha<1$ narrows it, and $\alpha>1$ expands it.
The predictor is used only when all selected coordinates lie within their scaled intervals; otherwise, the original MLP executes.

The Router, prefix directory, coordinate indices and support metadata reside on the GPU; the INT8 coefficients $\mathbf{W}_{v,r}$ and $\mathbf{c}_{v,r}$ stay outside GPU memory.
With unified memory (Apple M5 Pro), the table stays on SSD, memory holds the entries that hits use (an absent entry is loaded while the original MLP serves that call), and lookup, reconstruction and merge run on the GPU inside the compute graph.
With separate memory (A100), the table is in host memory; a CPU thread reconstructs the hit rows while the GPU runs the original MLP on the misses, and each decode step is one CUDA graph (Appendix~\ref{app:runtime}).

\section{Experiments}
\label{sec:experiments}

We evaluate MLP Cache on frozen Qwen3.5-9B~\citep{qwen2026qwen35}, with caches constructed from Cauldron General VQA~\citep{huggingfacem42024cauldron}. The primary evaluation uses 240 MME questions on existence, count, position, and color, denoted MME-Coarse, and 250 MMStar coarse-perception questions, denoted MMStar-Coarse~\citep{fu2023mme,chen2024mmstar}. Answer accuracy is averaged over three sampling generation runs. Appendix~\ref{app:full-benchmarks} extends this to all 3,874 MME and MMStar questions with paired intervals and shows that no evaluation image appears in the construction set.

\runin{Cache configurations.} The two principal full-model configurations use \(B=1\) GiB per enabled layer with \(\tau=.001\), and \(B=4\) GiB per enabled layer with \(\tau=.003\); we call them the 1~GiB/layer and 4~GiB/layer caches. Both enable caching in the 28 calibration-selected layers. The budget \(B\) covers stored predictor coefficients and scales; reported hit rates count replaced MLP calls across the enabled layers. Runtime is measured on an NVIDIA A100 with BF16 and GPTQ W4A16 weights, and on an Apple M5 Pro with BF16 and MLX 4-bit weights.

\subsection{Where Does the Reuse Happen?}
\label{sec:observed-reuse}

\begin{figure}[!htbp]
\centering
\vspace{-4pt}
\includegraphics[width=0.9\linewidth]{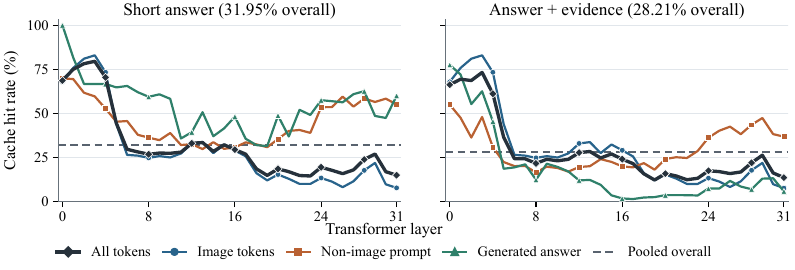}
\vspace{-10pt}
\caption{\textbf{Longer generation reveals a strong layer-wise separation between prompt and answer reuse.}
With short answers, generated tokens remain highly reusable in later layers; when the model must also provide answer and evidence, later-layer answer reuse is low while prompt reuse is high.
Curves show image, non-image prompt, generated-answer, and pooled hit rates at each layer.
Plots are on 240 MME-Coarse questions and cache configuration $B=4$ GiB/layer, $\tau=.003$.}
\vspace{-4pt}
\label{fig:token-layer-hits}
\end{figure}

\runin{Reusable computation is structured across layers.}
At the higher-coverage $B=4$ GiB/layer, $\tau=.003$ operating point, MLP Cache serves 27.67\% and 24.09\% of MLP calls in the 28 cache-enabled layers on MME-Coarse and MMStar-Coarse, respectively (Table~\ref{tab:model-results-submitted}).
To inspect the full layer profile, Figure~\ref{fig:token-layer-hits} evaluates the corresponding per-layer caches with all 32 layers enabled and separates image, non-image prompt, and generated-answer calls.
In both response formats, image-token hit rates peak in the shallow stack and fall later; prompt hit rates decline through the middle layers, then rise again toward the end.

\runin{Answer reuse changes sharply with the requested output.}
In Figure~\ref{fig:token-layer-hits}, the two panels use the same 240 MME-Coarse questions, images, cache, and sampling seeds; only the final response instruction changes from a short yes/no answer to an answer with brief visual evidence.
With short answers, generated-token hits remain frequent even in later layers.
Across layers 16--31, their hit rate is 49.09\%, close to the 45.80\% prompt hit rate.
With evidence responses, the answer hit rate across layers 16--31 falls to 6.17\%, while prompt calls still hit at 31.67\%.
The short-answer format can therefore obscure the separation between late prompt and answer reuse: its short, highly constrained generated tokens remain frequently accepted, whereas tokens in evidence responses rarely do.
With the deployed caches, evidence answers keep accuracy within the 95\% interval of BF16, as generated tokens outside the cached regions fall back to the original MLP (Appendix~\ref{app:full-benchmarks}).

\runin{This pattern reveals a layer asymmetry between prompt and answer reuse.}
One interpretation is that early layers are still forming a useful representation of the image and question, while deeper layers may devote more input-dependent transformation to the evolving answer when generation requires visual evidence.
Hit rate alone does not establish layer importance or a causal decomposition of the network.
It does raise the question of whether input processing and generation should traverse the same number of layers.
DeepSeek-V4.1-Flash makes a related architectural choice: its causal encoder--decoder lets prefill prompt tokens bypass full decoder computation~\citep{deepseek2026v41flash}.

\subsection{How should reusable local functions be represented?}
\label{sec:proof-of-concept}
\label{sec:region-discovery}

\runin{Shared spectral coordinates target small predictors.}
We compare shared Spectral coordinates with an independent low-rank projection from the full MLP input on the same layer-16 regions and held-out examples, using approximately matched parameter bytes per predictor. Table~\ref{fig:fixed-region-equal-bytes} shows a crossover. At the smallest matched budget, shared Spectral predictors have lower held-out error at every reported depth; as more parameters are devoted to one region, the more flexible full-X predictor eventually becomes more accurate.
This is the regime we care about. MLP Cache does not seek the most expressive predictor for one region; it seeks to cover many recurring regions under a fixed total memory budget. Cheap entries allow the same budget to retain more regions or allocate more capacity elsewhere. In addition, small predictors are fast for cache lookups in inference.

\begin{wraptable}{r}{0.40\textwidth}
\vspace{-8pt}
\centering\footnotesize
\setlength{\tabcolsep}{1.5pt}\renewcommand{\arraystretch}{1.08}

\resizebox{\linewidth}{!}{%
\begin{tabular}{@{}lccc@{}}
\toprule
\multicolumn{4}{c}{Approximation error: MSE ($\times10^{-3}$)} \\
\midrule
\multirow{2}{*}{\shortstack[l]{Partition\\depth}} &
\multicolumn{3}{c}{Predictor payload (KiB)} \\
& 80 & 144 & 272 \\
\midrule
24 &
\textbf{17.40}/17.93 &
15.59/\textbf{15.30} &
13.88/\textbf{12.85} \\
60 &
\textbf{1.53}/1.58 &
1.31/\textbf{1.28} &
1.10/\textbf{0.99} \\
96 &
\textbf{0.42}/0.43 &
0.36/\textbf{0.35} &
0.30/\textbf{0.27} \\
\bottomrule
\end{tabular}%
}
\vspace{-6pt}
\captionof{table}{
Each entry is Spectral / full-X fitting error; the 80/144/272 KiB columns pair ranks 4/2, 8/4, and 16/8. Shared Spectral coordinates have lower error at small payload size.}
\label{fig:fixed-region-equal-bytes}

\vspace{-0pt}

\end{wraptable}

\runin{Shared coordinates enable earlier fallback.} Full-X support checks depend on the region-specific projection \(B_v^\top x\), so support-rejected queries cannot enter the dense MLP path until that projection completes; a host-side projection additionally requires transferring the full activation. MLP Cache instead checks support directly in Router coordinates already available on the GPU.

\noindent\runin{Spectral coordinates against PCA and $k$-means.}
Table~\ref{tab:hierarchy-summary} builds complete one-layer caches whose partition and predictor features come from one set of coordinates; full PCA uses principal components for both and needs no Router.
With a local bandwidth (Section~\ref{sec:candidate-construction}), the spectral cache covers 1.1--3.9 points more than full PCA in all four settings, most at layer 2 with 1~GiB (77.11\% against 73.21\%), and spectral coordinates are the better predictor features under every partition, layer and budget.
The gain follows the geometry: on a Gaussian sample with the same covariance the spectral coordinates essentially reproduce the principal components, while on the activations they depart most at layer 2, where the activations fold (geodesic--Euclidean rank correlation 0.13--0.21 for text tokens, against 0.61 for the Gaussian; Appendix~\ref{app:pca-geometry}).
The bisecting partitions can cover more, but a Router reproduces their signs far less accurately (below 80\%, against 99.46\%), so they serve as references.

\begin{table}[t]
\centering\footnotesize
\setlength{\tabcolsep}{2.5pt}\renewcommand{\arraystretch}{1.05}
\begin{tabular*}{\linewidth}{@{\extracolsep{\fill}}lrrrrrrr@{}}
\toprule
 & & & Spectral & Spectral, & Bisecting & Bisecting & Spectral $-$ PCA\\
 & SimHash & PCA & (paper) & local bw. & $k$-means$^\dagger$ & Spectral$^\dagger$ & features\\
\midrule
Layer 16, 1 GiB & 9.56 & 14.48 & 14.04 & \textbf{15.75} & 15.88 & 15.77 & +0.5\\
Layer 16, 4 GiB & 15.68 & 23.95 & 22.97 & \textbf{25.33} & 20.95 & 22.33 & +0.7\\
Layer 2, 1 GiB & 25.05 & 73.21 & 73.58 & \textbf{77.11} & 80.49 & 79.15 & +0.8\\
Layer 2, 4 GiB & 41.68 & 79.41 & 80.31 & \textbf{80.49} & 80.69 & 81.06 & +2.3\\
\bottomrule
\end{tabular*}
\vspace{-5pt}
\caption{\textbf{Hit rate (\%) of complete one-layer caches whose partition and predictor features come from the same coordinates}, on all MME and MMStar questions ($\tau=.003$). Bold: best cache routable in one pass. $^\dagger$Node-specific splits; reference only. Last column: mean gain of spectral over PCA predictor features across six partitions, positive in all 24 cases (Appendix~\ref{app:pca-geometry}).}
\label{tab:hierarchy-summary}
\vspace{-6pt}
\end{table}

\subsection{What limits cache coverage?}
\label{sec:construction-analysis}
\label{sec:memory-analysis}
\label{sec:data-analysis}

Three resources constrain the cache: approximation error, calibration data size, and predictor memory.

\begin{figure}[!htbp]
\centering
\vspace{-6pt}
\includegraphics[width=0.8\linewidth]{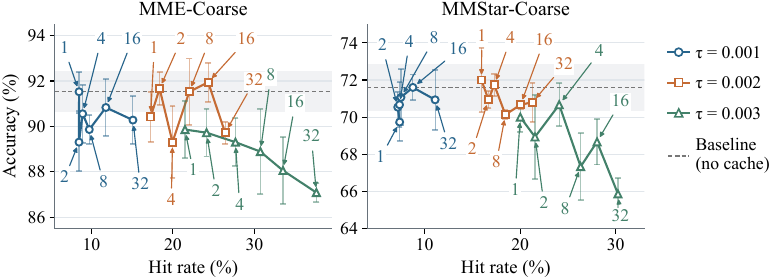}
\vspace{-10pt}
\caption{\textbf{Error and memory budgets expose the accuracy--reuse operating points.}
Each curve varies the memory budgets from 1 to 32 GiB per layer at a fixed construction target $\tau$.}
\vspace{-6pt}
\label{fig:budget-operating-points}
\end{figure}

\runin{The error budget controls how aggressively the MLP is approximated.}
Figure~\ref{fig:budget-operating-points} varies predictor-storage ceilings from 1 to 32 GiB per enabled layer and construction targets $\tau\in\{.001,.002,.003\}$, while keeping the disabled-layer mask fixed.
More permissive targets generally expose higher-coverage policies, but benchmark accuracy does not change monotonically with storage or coverage.
The sweep therefore exposes distinct accuracy--reuse operating points.

\runin{Unused memory budget.} The 1 GiB/layer and 4 GiB/layer configurations have nominal ceilings of 28 and 112 GiB across the 28 cached layers, yet use 17.77 and 96.36 GiB of predictor payload. The construction procedure treats memory as a ceiling rather than filling it mechanically.

\begin{figure}[!htbp]
\centering
\vspace{-2pt}
\includegraphics[width=0.8\linewidth]{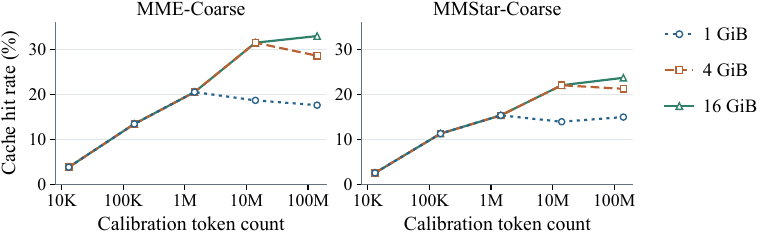}
\vspace{-8pt}
\caption{\textbf{Larger memory budgets need more calibration data.}
At 10K--1M fitting activations, the 1, 4, and 16 GiB budgets select the same policy; toward 10M--100M, the storage budgets begin to separate in coverage.
This layer-16 study fixes the Spectral representation and $\tau=.003$ and evaluates all policies on the same MME-Coarse and MMStar-Coarse inputs.}
\vspace{-10pt}
\label{fig:data-size-budget}
\end{figure}

\runin{The memory ceiling and calibration data size.} In Figure~\ref{fig:data-size-budget}, we study the memory budgets at layer 16 at fixed error budget $\tau = 0.003$, we construct cache while varying the number of calibration data size and the memory budgets. With small fitting populations, the 1, 4, and 16 GiB budgets select the same policy: additional memory has no candidate regions to store. Near 100M fitting activations, the budgets diverge. Increasing storage from 1 to 16 GiB raises coverage from 17.62\% to 32.93\% on MME-Coarse and from 14.99\% to 23.69\% on MMStar-Coarse. Conversely, at 1 GiB, adding fitting data beyond roughly one million activations yields no further measured coverage gain.

\subsection{When does reuse improve wall-clock?}

\label{sec:runtime-performance}
\label{sec:cache-execution}
\label{sec:online-routing}

Table~\ref{tab:model-results} reports the full model on two platforms, and Table~\ref{tab:layer-cost} breaks the change down per cached layer.

\begin{table}[t]
\centering\footnotesize
\setlength{\tabcolsep}{2.4pt}\renewcommand{\arraystretch}{1.02}
\begin{tabular*}{\linewidth}{@{\extracolsep{\fill}}lrrrrrrrrrr@{}}
\toprule
 & Memory & Acc. & & TTFT & End to & \multicolumn{5}{c}{Decode at batch}\\
\cmidrule(l){7-11}
 & (GiB) & (\%) & Req./s & (ms) & end (ms) & 1 & 2 & 4 & 8 & 16\\
\midrule
M5 Pro, BF16 & -- & 91.25 & 3.63 & 214.8 & 275.4 & 60.60 & 32.3 & 62.1 & 114.6 & 184.0\\
\quad + 1 GiB/layer & 1.1 & 90.69 & 3.78 & 213.6 & 264.3 & 50.66 & +10.7 & +3.6 & $-$3.8 & $-$13.0\\
\quad + 4 GiB/layer & 8.5 & 88.19 & 3.93 & 210.2 & 254.2 & 43.83 & +23.4 & +11.8 & +4.7 & $-$7.2\\
M5 Pro, 4-bit & -- & 91.25 & 4.30 & 211.5 & 232.7 & 21.18 & 91.2 & 148.5 & 170.9 & 204.4\\
\quad + 1 GiB/layer & 1.2 & 91.81 & 4.22 & 216.2 & 236.7 & 20.54 & $-$4.0 & $-$7.5 & +1.7 & $-$3.0\\
\quad + 4 GiB/layer & 8.1 & 87.92 & 4.39 & 208.4 & 227.6 & 18.94 & $-$1.4 & $-$5.5 & +5.7 & +1.1\\
\midrule
A100, BF16 & -- & 91.53 & 5.76 & 122.3 & 173.6 & 16.19 & 122.4 & 234.6 & 431.5 & 745.6\\
\quad + 1 GiB/layer & 17.8 & 90.14 & 4.73 & 164.0 & 211.3 & 14.85 & +0.9 & $-$8.0 & $-$7.3 & $-$15.7\\
\quad + 4 GiB/layer & 96.4 & 88.89 & 4.62 & 171.7 & 216.5 & 14.02 & +6.4 & $-$4.4 & $-$5.5 & $-$15.6\\
A100, GPTQ W4A16 & -- & 91.53 & 5.68 & 145.0 & 176.0 & 9.41 & 201.8 & 342.5 & 492.3 & 640.5\\
\quad + 1 GiB/layer & 17.8 & 90.69 & 4.59 & 186.0 & 218.1 & 9.76 & $-$9.5 & $-$9.2 & $-$10.3 & $-$3.7\\
\quad + 4 GiB/layer & 96.4 & 89.17 & 4.33 & 199.8 & 231.1 & 9.44 & $-$10.4 & $-$8.0 & $-$7.9 & $-$1.7\\
\bottomrule
\end{tabular*}
\vspace{-5pt}
\caption{\textbf{Full-model results on two platforms (MME-Coarse, 28 cached layers).}
Memory: predictor memory held, after warm-up on the M5 Pro (table on SSD) and the whole table in host memory on the A100 (Appendix~\ref{app:runtime}). Accuracy: the timed runs; Appendix~\ref{app:full-benchmarks} gives paired intervals. Decode: ms/token at batch 1; tokens/s at batch 2--16, with cache rows as the change against the baseline (\%).}
\label{tab:model-results}

\vspace{6pt}
\setlength{\tabcolsep}{2pt}
\begin{tabular*}{\linewidth}{@{\extracolsep{\fill}}lrrrrl@{}}
\toprule
Setting & Hit (\%) & MLP time & Fixed cost & Saved by hits & Full-model change\\
\midrule
M5 Pro, BF16, decode at batch 1 & 42.9 / 64.4 & 1.00 & 0.08 & 0.44 / 0.67 & $1.20\times$ / $1.38\times$\\
M5 Pro, 4-bit, decode at batch 1 & 34.8 / 55.5 & 0.25 & 0.09 & 0.11 / 0.17 & $1.03\times$ / $1.12\times$\\
A100, BF16, decode at batch 1 & 38.6 / 50.7 & 0.25 & 0.04 & 0.08 / 0.11 & $1.09\times$ / $1.15\times$\\
M5 Pro, BF16, prefill of one request & 27.4 & 4.41 & $-$0.05 & 0.09 & TTFT $-$2.0\%\\
M5 Pro, 4-bit, prefill of one request & 25.6 & 3.81 & 0.29 & 0.42 & TTFT $-$2.0\%\\
A100, BF16, prefill of one request & 26.3 & 0.47 & 0.98 & $-$1.13 & prefill +59~ms\\
\bottomrule
\end{tabular*}
\vspace{-5pt}
\caption{\textbf{Time per cached layer (ms per decode token or prefill request).}
Fixed cost: a run with every lookup forced to miss minus the baseline; saved by hits: that run minus the normal cached run. Decode rows: 1 / 4~GiB/layer; prefill rows: 4~GiB/layer.}
\label{tab:layer-cost}
\vspace{-8pt}
\end{table}

\runin{Full-model results.}
On the M5 Pro with BF16 weights, both caches make batch-one decoding faster, by $1.20\times$ and $1.38\times$, and requests per second rise by 4.5\% and 8.0\%; the time to first token falls as well, so the gain does not rely on a long answer.
The gain comes from the hits: with every lookup forced to miss, the cached path costs 2.2--2.5~ms per decode step.
With 4-bit weights decoding is still $1.03\times$ and $1.12\times$ faster.
On the A100, batch-one BF16 decoding is $1.09\times$ and $1.15\times$ faster against a baseline that runs each decode step as one CUDA graph (16.19~ms per token; 18.10 with the host-synchronized runtime of Table~\ref{tab:model-results-submitted}), while prefill takes 41--55~ms longer, and with GPTQ weights the cache does not yet add to decoding.

\runin{One rule explains the measured changes.}
A cached layer saves time when its hit rate times the time one hit saves exceeds its fixed cost (Section~\ref{sec:budgeted-selection}); with both terms measured as in Table~\ref{tab:layer-cost}, the rule reproduces every measured change in decode latency to within 0.3~ms per token.
In batch-one decoding a hit skips the whole layer, weight reads included: on the M5 Pro a BF16 MLP layer takes 1.00~ms, mostly reading 302~MB of weights, against a fixed cost of 0.08~ms, while on the A100 it takes only 0.25~ms.
In prefill a hit only removes rows from a matrix product, so the saving is small.
On the A100 each cached layer also pays 0.98~ms on the host even when nothing hits, more than the 0.47~ms MLP it replaces, because the routing decision and the hit rows travel between GPU and CPU (Appendix~\ref{app:runtime}); unified memory removes this cost.
CUDA graphs alone would not remove it; holding the entries that hits use in GPU memory would, and they are small enough, 8~GiB for the benchmark and 35~MiB for decoding.

\runin{Batch size sets the operating range.}
In a batch, the MLP runs as soon as one request misses, so its weights are read however many others hit.
With all 28 layers cached, decoding stays faster up to batch 2 on the A100, and on the M5 Pro up to batch 4 and 8 with the two caches.
Layers with low hit rates stop paying first, so the cached set can follow the batch size without a rebuild: caching only the seven layers with the highest decode hit rate keeps M5 decoding faster up to batch 8 and within 1\% of the baseline at batch 16 (Appendix~\ref{app:runtime}).

\runin{Each term has a measured lever.}
At a 50\% hit rate, a single cached MLP decodes $1.23\times$, $1.45\times$ and $1.63\times$ faster on the A100 for 4B-, 9B- and 27B-shaped MLPs; moving the decode lookup into the compute graph removed 0.88~ms per token; and a partition routable in one pass that covered like the bisecting references would add 1.4--7.0 points of hit rate (Appendix~\ref{app:pca-geometry}).

\vspace{-1pt}
\subsection{How does the cache adapt to workload shift?}
\vspace{-1pt}
\label{sec:workload-shift}

A shifted workload creates two problems: old predictors may begin extrapolating beyond their fitted support; the new workload may contain recurring local behavior absent from the original cache.

\runin{The full benchmarks.}
On all of MME and MMStar with three seeds and 95\% paired intervals (Appendix~\ref{app:full-benchmarks}), every accuracy change on coarse perception lies within its interval of zero.
The other categories (charts, OCR, code, math, logic) are a workload shift: the support check sends many unfamiliar inputs back to the original MLP, and the remaining hits cost 2--7 points at the predictor-range width of 1.25.

\runin{Restrict extrapolation.} We keep the 4 GiB/layer cache fixed and vary only its predictor-support width on MMStar Math and Logical. Reducing the width from 1.4 to 1.0 raises Math accuracy from 51.60\% to 60.67\% while reducing coverage from 9.44\% to 7.12\%. On Logical, accuracy rises from 55.87\% to 60.00\% while coverage falls from 14.85\% to 12.19\%. The predictors and hierarchy do not change; more queries simply fall back to the original MLP.
Uncached BF16 scores 64.00\% and 66.27\% here, and width 0.9 brings the cache to 61.33\% and 60.40\%; across all shifted categories, width 0.9 recovers 43--97\% of the loss without a rebuild.
On held-out inputs, overall error relative to construction is 2.0--3.1$\times$ without the support check, 1.0--1.4$\times$ at width 1.25 and 0.5--0.8$\times$ at 0.9.

\begin{figure}[!htbp]
\centering
\vspace{-4pt}
\includegraphics[width=0.95\linewidth]{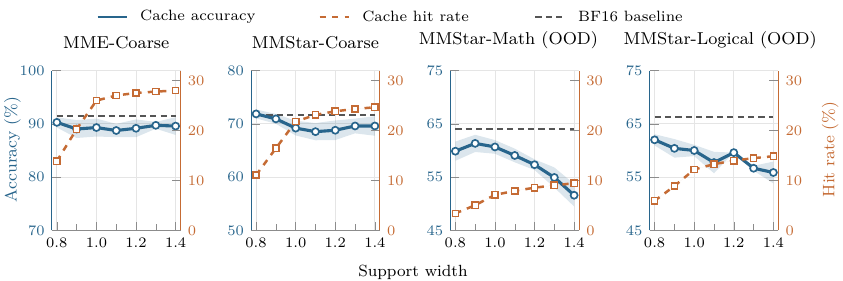}
\vspace{-8pt}
\caption{\textbf{Tightening predictor support width under workload shift.}
Narrower support rejects more calls on MMStar Math and Logical, recovering accuracy while reducing cache coverage.
The $B=4$ GiB/layer, $\tau=.003$ cache is fixed and only predictor-support width varies.
Blue shows accuracy, orange hit rate, and the gray dashed line the uncached BF16 baseline.}
\vspace{-10pt}
\label{fig:support-width-accuracy}
\end{figure}

\runin{Update cache.}
We expand the cache tree to cover the shifted workload.
The graph-spectral coordinates constructed on the original distribution may leave
parts of the new distribution insufficiently subdivided.
Recomputing spectral coordinates with the new data can reveal
finer subdivisions in those regions.
We therefore augment the original anchor graph with new-workload
inputs and obtain updated coordinates $s^\star_{\mathrm{new}}(x)$.
On separate calibration inputs, we fit a linear alignment $R$
so that $R^\top s^\star(x)$ approximates
$s^\star_{\mathrm{new}}(x)$.
We extract a few leading eigen directions of the residual
$s^\star_{\mathrm{new}}(x)-R^\top s^\star(x)$ and append their
projections to the aligned original coordinates.
The number of added coordinates is selected by
coordinate-reconstruction error.
We use the extended coordinates to build a supplemental tree
and fit local predictors on the new workload.
The original cache remains unchanged.
In the experiment at Qwen3.5-9B layer~16, with error budget $\tau=0.003$ and memory budget $B=4$ GiB for the old cache tree and $B = 0.1$ GiB for the added tree, the new tree uses 3 added coordinates, and the combined tree raises the cache
hit rate on MMStar Math from $8.02\%$ to $11.68\%$.
It takes about 16 minutes per layer, against 8.8 hours for a full rebuild (Appendix~\ref{app:construction-cost}).

\vspace{-2pt}
\section{Related Work}
\vspace{-2pt}
\label{sec:related-work}

\runin{Exact reuse in LLM inference.}
KV caching reuses previously computed attention keys and values; vLLM's PagedAttention manages and shares the cached state~\citep{kwon2023pagedattention}.
SGLang's RadixAttention reuses KV states for identical prefixes~\citep{zheng2024sglang}, and RadixMLP deduplicates shared-prefix computation within a forward pass~\citep{feil2026radixmlp}.
Such exact reuse preserves existing computation results.
\method{} instead approximates new MLP outputs by sharing predictor parameters across distinct activations.

\runin{Learned memory and conditional computation.}
PKM, UltraMem, and LookupFFN combine learned addressing with stored values or parameters~\citep{lample2019pkm,huang2025ultramem,zeng2023lookupffn}; Engram uses token $n$-gram lookup~\citep{cheng2026engram}; MoLE and MemoryLLM obtain token-indexed precomputation by making the relevant component inputs depend on token embeddings~\citep{jie2025mole,jaiswal2026memoryllm}.
Sparse MoE and PEER likewise access only part of a larger parameter collection for each input~\citep{shazeer2017moe,he2024peer}.
Learned memory and sparse experts establish the broader memory--computation trade-off.
Related approaches also start from existing models: MoEfication partitions pretrained FFN parameters and routes inputs to subsets~\citep{zhang2022moefication}.
MLP Cache instead fits separate local predictors to a fixed operator's observed outputs, retains the original MLP as fallback.

\runin{Contextual sparsity and visual-token pruning.}
Contextual sparsity predicts which neurons to compute for each input~\citep{liu2023dejavu,liu2025teal} but still reads the selected weights; a cache hit replaces the layer output and reads no MLP weight.
Visual-token pruning removes image tokens after an early layer~\citep{chen2024fastv} or freezes them where they change little~\citep{yuan2025shortv}; a cache approximates the output instead, so it also covers the text tokens that carry the decode gain.

\runin{Spectral representations for addressing and regression.}
Normalized cuts and spectral hashing use graph spectra for partitioning and binary addressing~\citep{shi2000ncut,weiss2008spectralhashing}; spectral series regression uses eigenfunctions as prediction features~\citep{lee2016spectral}.
We use coordinate signs to define nested regions and continuous coordinates to fit local MLP predictors.

\runin{Quantization and execution kernels.}
GPTQ, SmoothQuant, AWQ, and FLUTE reduce the cost of operator evaluation through quantization and kernel design~\citep{frantar2023gptq,xiao2023smoothquant,lin2024awq,guo2024flute}.
Quantization reduces the cost of an evaluation, whereas a cache replaces selected evaluations with local predictions.
We evaluate combinations in which hits use cached predictors and misses use the quantized backbone.

\vspace{-2pt}
\section{Conclusion and Future Work}
\vspace{-2pt}
\label{sec:conclusion}

\runin{Conclusion.}
MLP Cache turns deployment-specific redundancy in frozen MLPs into a post-hoc memory--compute trade by materializing recurring local functions.
The amount of reusable computation depends on the workload and cache budget. On Qwen3.5-9B, MLP Cache replaces 24--28\% of MLP calls in the cached layers, and a cached layer saves time when its hit rate times the time one hit saves exceeds its fixed cost.
The trade therefore pays where reading MLP weights is slow relative to a lookup, as in batch-one decoding on an Apple M5 Pro ($1.20\times$ with 1.2~GiB in memory).
With quantized weights each hit saves a cheaper read, so the cache adds to quantization only where the lookup is cheap relative to the quantized MLP: on the M5 Pro, not yet on the A100.

\runin{Limitations.}
All results use one backbone and short-answer perception workloads.
The decode gain shrinks with batch size (faster up to batch 2 on the A100 and 4--8 on the M5 Pro with every layer cached), and A100 prefill is slower because each cached layer routes its hits through the host.
Per-token errors of training-free approximations compound over long generations~\citep{zhou2024sirius,dong2025caprese,liu2025quanthurts,lian2026inflates,lotfi2026overthink,alimaskina2026extreme}; generated tokens that leave the cached regions fall back to the exact MLP, but long-form and reasoning workloads remain to be evaluated.

\runin{Future work.}
Future work should make cache construction service-aware and adaptive to workload shift.
Holding the entries that hits use in A100 memory would remove the host path; a partition routable in one pass, chosen separately from the predictor features, would add coverage; and mixture-of-experts models suggest caching the most active experts.

\bibliographystyle{unsrtnat}
\bibliography{references}
\clearpage
\appendix
\raggedbottom
\setcounter{table}{0}
\renewcommand{\thetable}{A\arabic{table}}
\renewcommand{\theHtable}{appendix.\arabic{table}}
\renewcommand{\thealgorithm}{A\arabic{algorithm}}
\renewcommand{\theHalgorithm}{appendix.\arabic{algorithm}}
\setcounter{algorithm}{0}
\section{Cache-Hit Examples and Layer Profiles}
\label{app:token-hit-qualitative}

\subsection{Per-layer cache-hit example}

\begin{figure}[H]
\centering
\includegraphics[width=\linewidth,height=0.68\textheight,keepaspectratio]{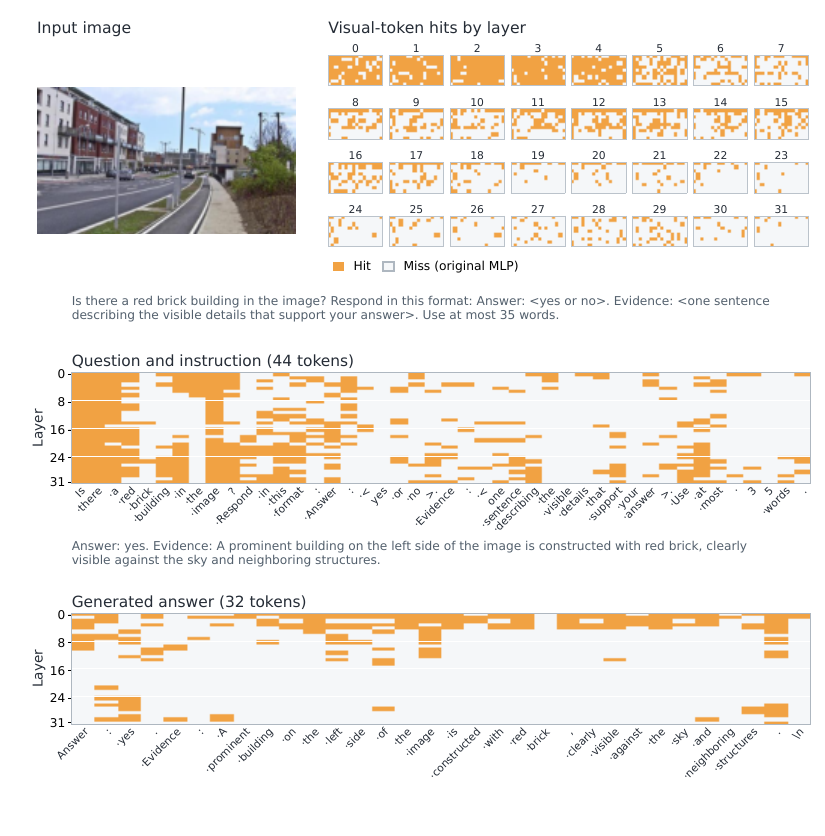}
\caption{\textbf{MME Q820: cache decisions vary across layers on a color question.}
The upper panels show the 144 visual tokens at each layer.
The lower panels show the question, instruction, and consumed answer tokens.
The complete prompt and generated answer appear above their maps.}
\label{fig:q820-all32-token-hits}
\end{figure}

\begin{figure}[H]
\centering
\includegraphics[width=\linewidth,height=0.87\textheight,keepaspectratio]{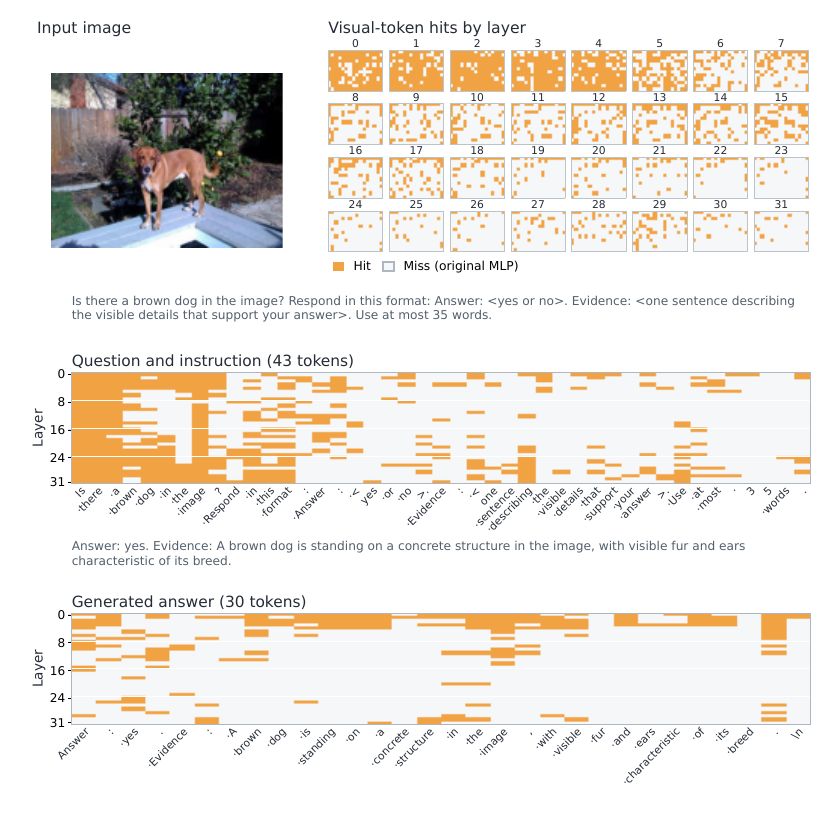}
\caption{\textbf{MME Q830: per-layer cache hits on a dog-recognition question.}
Each visual map preserves the $12\times16$ arrangement of the 192 image tokens.
The text maps show the visible prompt and consumed answer tokens, with the same colors and cache settings as Figure~\ref{fig:q820-all32-token-hits}.}
\label{fig:q830-all32-token-hits}
\end{figure}

\begin{figure}[H]
\centering
\includegraphics[width=\linewidth,height=0.87\textheight,keepaspectratio]{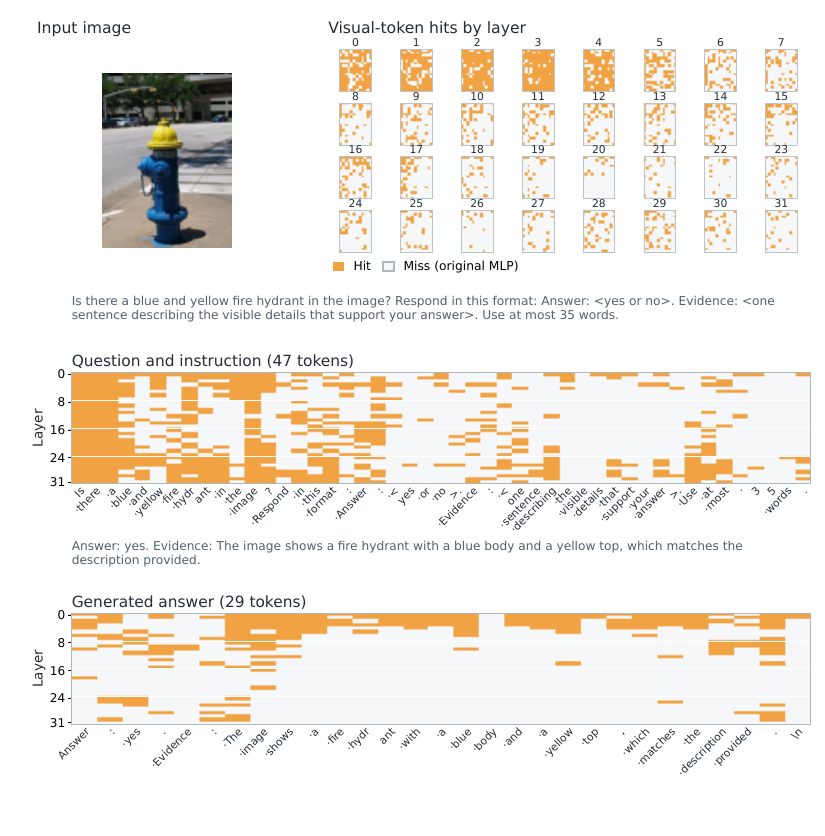}
\caption{\textbf{MME Q850: per-layer cache hits on a fire-hydrant question.}
Each visual map preserves the $16\times12$ arrangement of the 192 image tokens.
The prompt and generated answer are shown verbatim.
Colors and cache settings match Figure~\ref{fig:q820-all32-token-hits}.}
\label{fig:q850-all32-token-hits}
\end{figure}

Figures~\ref{fig:q820-all32-token-hits}--\ref{fig:q850-all32-token-hits} show cache decisions at all 32 MLP layers for three MME requests.
The cache uses $B=4$ GiB/layer and $\tau=.003$.
Orange cells mark cache hits; pale cells execute the original MLP.
Visual maps preserve patch locations, and text maps preserve token order.
Each answer token is recorded when consumed during decoding.
The labeled text maps contain the visible question, instruction, and answer; chat-template and control tokens are omitted.

\clearpage

\clearpage

\clearpage
\subsection{Different cache configuration}

The following four examples compare $B=1$ and $B=4$ GiB/layer at the same construction target $\tau=.003$.
Both budgets receive the same image, answer-plus-evidence prompt, and random seed, with caching enabled in the same 28 layers.
Color intensity is the fraction of enabled layers with a hit for each token.
Each budget generates its own answer; the overlays follow that answer's consumed tokens.
The examples cover MME color and counting questions and MMStar spatial-relation and sport-recognition questions.

\begin{figure}[H]
\centering
\includegraphics[width=\linewidth,height=0.73\textheight,keepaspectratio]{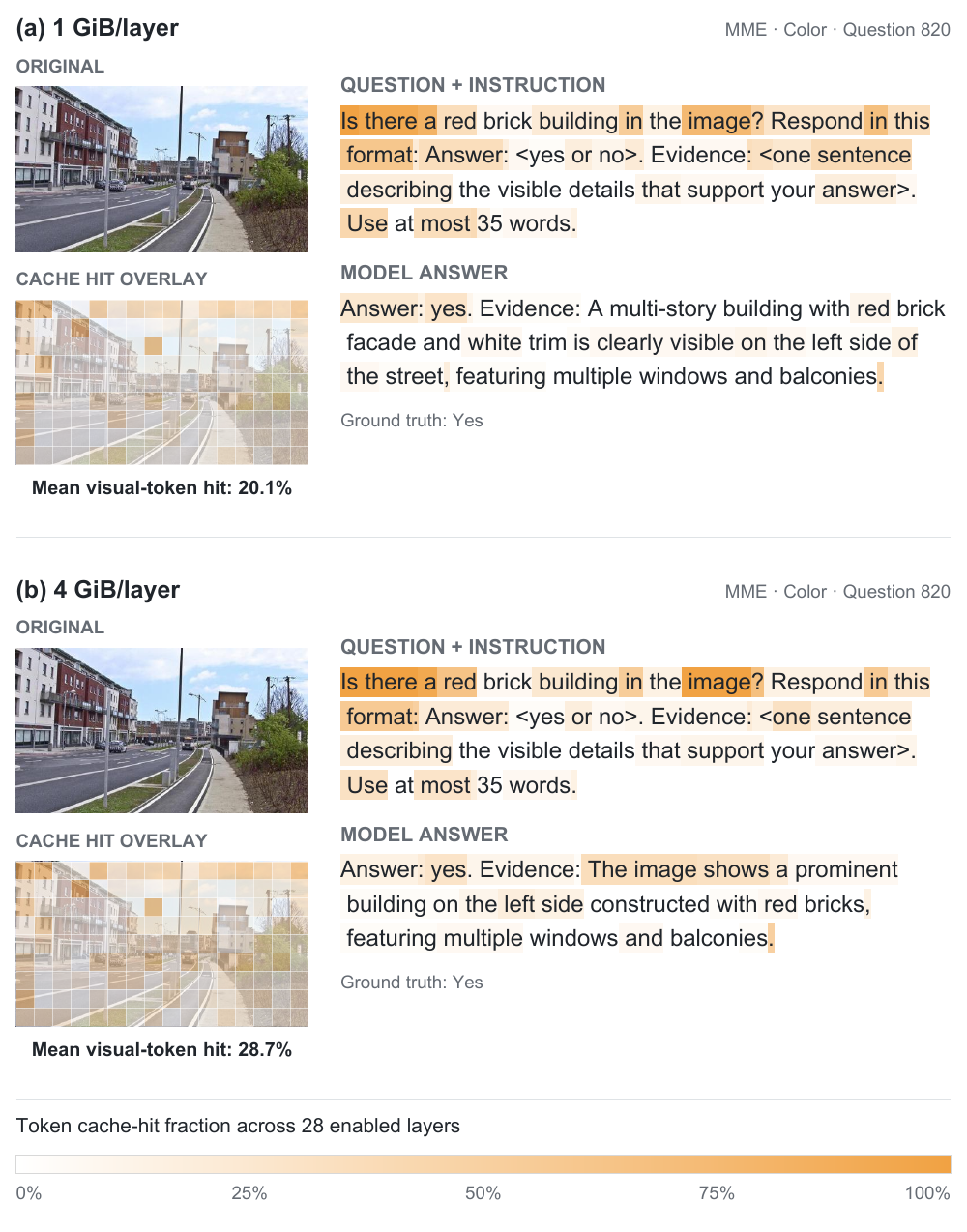}
\caption{\textbf{A larger predictor budget increases visual-token reuse in this MME color example.}
The 1 and 4 GiB/layer caches use the same $\tau=.003$ target and request.
Orange intensity shows the fraction of enabled layers accepting each token; the image label reports the mean visual-token hit rate.}
\label{fig:qualitative-mme}
\end{figure}

\clearpage
\begin{figure}[H]
\centering
\includegraphics[width=\linewidth,height=0.88\textheight,keepaspectratio]{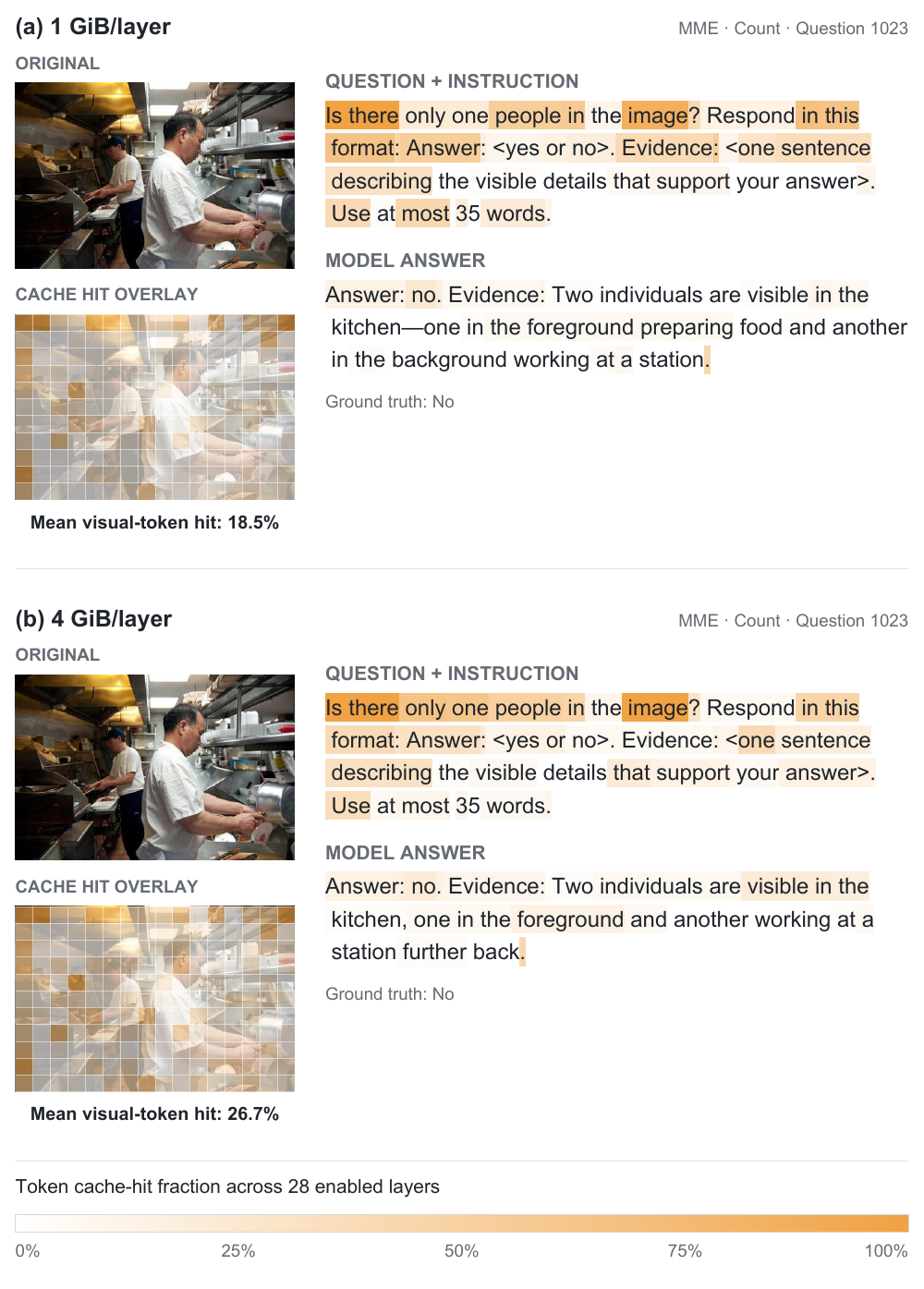}
\caption{\textbf{The higher-budget cache accepts more visual-token calls on this MME counting request.}
Both caches receive the same answer-plus-evidence instruction.
Displayed prompts and answers are verbatim; colors follow Figure~\ref{fig:qualitative-mme}.}
\label{fig:qualitative-mme-count}
\end{figure}

\clearpage
\begin{figure}[H]
\centering
\includegraphics[width=\linewidth,height=0.88\textheight,keepaspectratio]{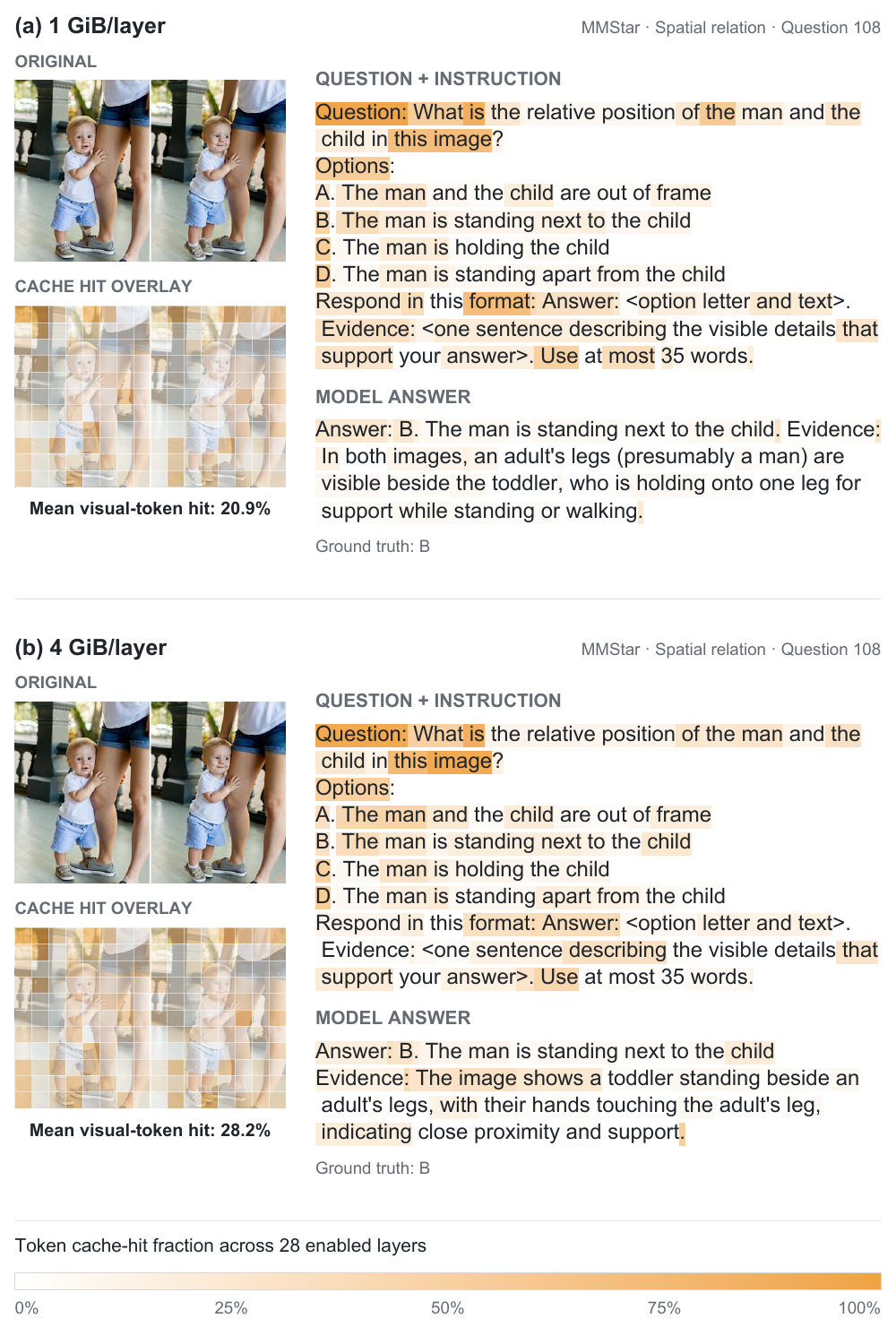}
\caption{\textbf{The higher-budget cache increases visual-token reuse on this MMStar spatial-relation request.}
Both caches receive the same image and instruction, and each generates its own explanation.
Colors follow Figure~\ref{fig:qualitative-mme}.}
\label{fig:qualitative-mmstar}
\end{figure}

\clearpage
\begin{figure}[H]
\centering
\includegraphics[width=\linewidth,height=0.88\textheight,keepaspectratio]{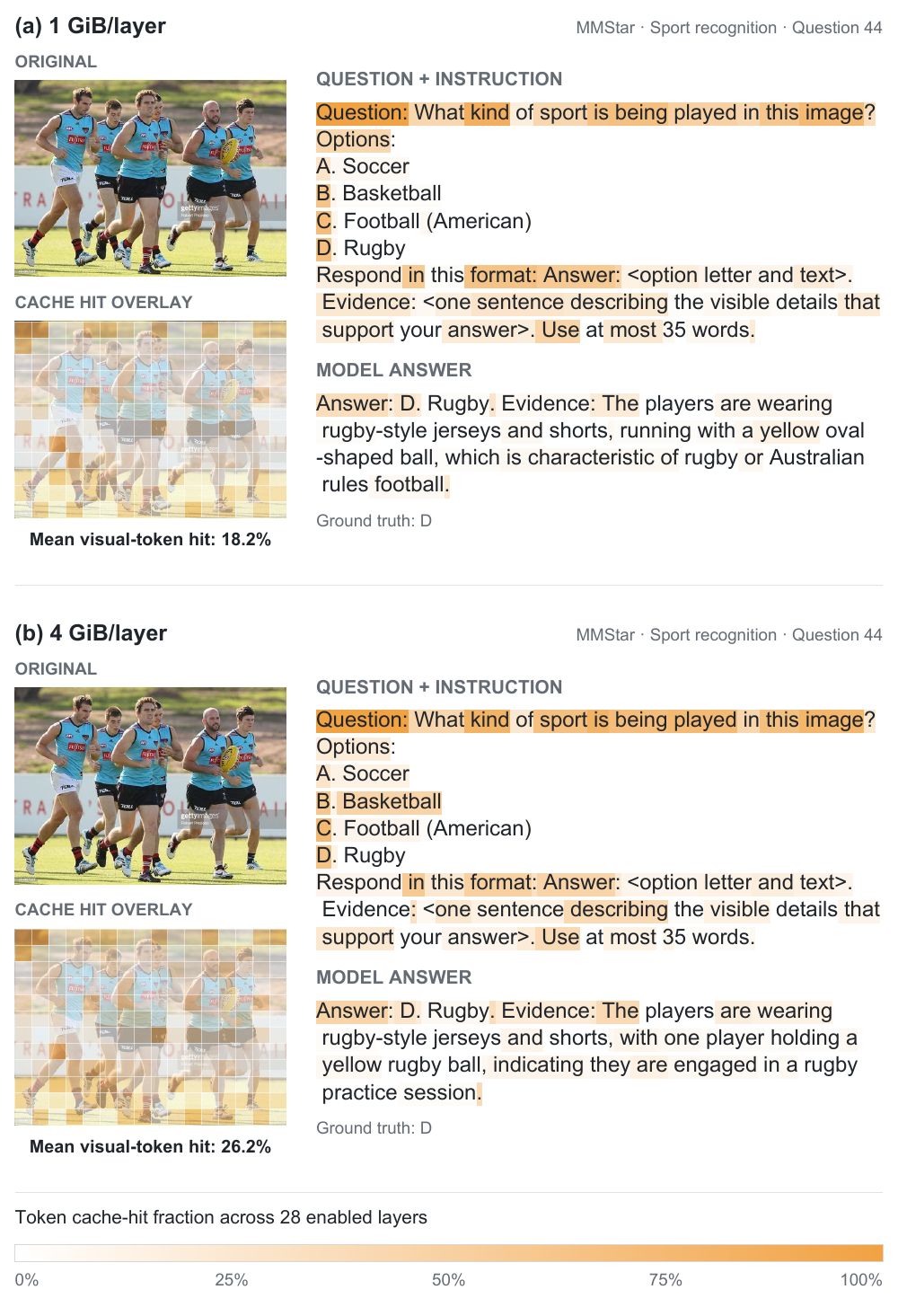}
\caption{\textbf{The higher-budget cache increases visual-token reuse on this MMStar sport-recognition request.}
Both caches use the same input and random seed.
Colors follow Figure~\ref{fig:qualitative-mme}.}
\label{fig:qualitative-mmstar-sport}
\end{figure}

\clearpage
\subsection{Token--layer profile accounting}
\label{app:aggregate-hit-profile}
\label{app:aggregate-hit-plan}

Figure~\ref{fig:token-layer-hits} pools per-question counters over 240 MME-Coarse questions and three sampling runs for two response instructions.
Both runs use $B=4$ GiB/layer, $\tau=.003$, and all 32 layer caches.
The short-answer run has 1,590,658 hits among 4,978,304 calls (31.9518\%); the answer-plus-evidence run has 1,767,825 hits among 6,267,488 calls (28.2063\%).
Image, non-image prompt, and consumed-answer counts sum to the total at every layer.
The non-image prompt group combines question content, response instructions, and template/control tokens.

\runin{Deep-layer answer tokens.}
Across layers 16--31, the short-answer run has 17,020 hits among 34,672 consumed-answer calls (49.09\%) and 155,358 hits among 339,216 prompt calls (45.80\%).
The answer-plus-evidence run has 22,019 hits among 356,704 consumed-answer calls (6.17\%) and 209,583 hits among 661,776 prompt calls (31.67\%).
Each percentage is a pooled hit-count ratio on the corresponding generated trajectories.

\runin{Selected-layer denominator.}
The selected-28-layer run disables caches at layers $0,1,3,31$ and records 1,205,242 hits among 4,355,904 enabled-layer calls (27.6692\%).
Including the four disabled layers gives 4,978,176 calls and a 24.2105\% all-layer rate.
Each layer-mask configuration generates its own continuation, so its call counts are recorded separately.
\FloatBarrier
\Needspace{8\baselineskip}

\section{Partition and Prediction-Coordinate Comparisons}
\label{sec:partition-analysis}
\label{app:fixed-region-fit}

The experiments separate two questions: how well different coordinates fit the same local MLP function, and how the partition--coordinate combination changes cache coverage.
Both studies use Qwen3.5-9B layer 16 and the frozen Cauldron 10\% construction population, with 14,018,343 physical rows and logical occurrence weight 37,625,312.

\subsection{Fitting error with regions and ranks fixed}

\runin{Paired predictors.}
We compare Spectral Router scores, normalized $k$-means squared-distance differences, and continuous Gaussian SimHash projections.
For each coordinate family, the predictor has the form
$g_{v,r}(\mathbf x)=\mathbf c_{v,r}+\mathbf W_{v,r}\mathbf z_{\mathcal I_{v,r}}(\mathbf x)$.
The region $v$, rank $r$, fitting observations, targets, and occurrence weights remain fixed.
Each fit selects $r$ of the family's 127 coordinates by nested OMP, then estimates its own $\mathbf W_{v,r}$ and unpenalized intercept with ridge coefficient $10^{-8}$.
The fitted coefficients are evaluated in FP32 on all observations assigned to the sampled region.

\runin{Region populations.}
Non-bisecting Spectral, Bisecting $k$-means, and SimHash partitions contribute 43,231, 35,435, and 35,792 retained entries, respectively, from their 4 GiB, $\tau=.003$ policies.
The source policies were constructed with Spectral prediction coordinates.
We sample 5,000 entries from each policy, stratified by modality and selected rank $r\in\{2,4,8,16,32\}$, before fitting the three coordinate families.

\runin{Construction fitting error.}
For region $v$ and coordinate family $f$, we compute
\[
 E_{v,f}=
 \frac{\sum_{i\in v}w_i
 \|\mathbf c_{v,f}+\mathbf W_{v,f}\mathbf z_{i,f}-\mathbf y_i\|_2^2
 /\max(\|\mathbf r_i^{\mathrm{pre}}+\mathbf y_i\|_2^2,\epsilon)}
 {\sum_{i\in v}w_i}.
\]
The table estimates the mean regional error over each source policy, with inverse inclusion-probability weights for the stratified sample.
This gives each retained entry equal weight in the population summary.

\begin{table}[!htbp]
\centering
\footnotesize
\setlength{\tabcolsep}{2pt}
\begin{tabular*}{\linewidth}{@{\extracolsep{\fill}}lrrr@{}}
\toprule
Fitting error $\downarrow$ & \multicolumn{3}{c}{Prediction coordinates}\\
\cmidrule(l){2-4}
Region partition & Spectral & $k$-means-derived & SimHash \\
\midrule
Non-bisecting Spectral & \textbf{7.141} & 7.502 & 7.587 \\
Bisecting $k$-means & \textbf{6.421} & 6.820 & 6.941 \\
SimHash & \textbf{8.345} & 8.568 & 8.984 \\
\bottomrule
\end{tabular*}
\caption{\textbf{Spectral coordinates give the lowest mean fitting error across all three fixed-region populations.}\newline
Each row fixes the selected regions and predictor ranks; columns refit those same regions with Spectral, $k$-means-derived, or SimHash coordinates and report mean regional NMSE ($10^{-3}$).}
\label{tab:fixed-region-fit}

\end{table}

\textbf{Spectral coordinates have the lowest mean fitting error in all three sampled partitions.}
The reduction is 2.6--7.5\% relative to the alternative coordinate families.
The paired comparison is within each row: all three fits approximate the same regional functions at the same ranks.

\subsection{Coverage across three partitions and three coordinate families}
\label{app:crossed-policy-records}

Each of the three partitions is paired with each continuous-coordinate family at predictor-payload ceilings of 0.25, 0.5, 1, and 4 GiB.
Within a partition, addresses and candidate regions remain fixed.
Coordinate selection, fitted coefficients, retained regions, and ranks are recomputed for each of the nine combinations.

\runin{Construction and replay.}
All combinations use ranks $\{2,4,8,16,32\}$, at least $4r$ physical observations for rank $r$, ridge coefficient $10^{-8}$, and parent-or-descendant policy selection.
The construction target is $\tau=.003$.
Policy search uses 15 error prices and the union of two RAM-price grids with 97 and 193 interior points.
Final predictors use full 4,096-dimensional outputs, block-128 INT8 quantization, and predictor-range width 1.25.

Coverage is measured on native trajectories from 2,374 MME and 1,500 MMStar questions, with 971,446 physical layer-16 inputs.
The combined hit rate divides total logical hit mass by total call mass across both datasets.
Table~\ref{tab:partition-coverage} displays the full $3\times3$ comparison at each budget.

\begin{table}[!htbp]
\centering\footnotesize
\setlength{\tabcolsep}{3pt}
\begin{minipage}[t]{0.485\linewidth}
\centering
0.25 GiB\par\smallskip
\begin{tabular*}{\linewidth}{@{\extracolsep{\fill}}lrrr@{}}
\toprule
Partition & \multicolumn{3}{c}{Prediction coordinates}\\
\cmidrule(l){2-4}
 & Spectral & $k$-means & SimHash\\
\midrule
Spectral & 16.48 & 15.78$^{\dagger}$ & 13.77\\
$k$-means & 13.19 & 12.33 & 14.65\\
SimHash & 7.86 & 7.90 & 11.10\\
\bottomrule
\end{tabular*}
\end{minipage}\hfill
\begin{minipage}[t]{0.485\linewidth}
\centering
0.5 GiB\par\smallskip
\begin{tabular*}{\linewidth}{@{\extracolsep{\fill}}lrrr@{}}
\toprule
Partition & \multicolumn{3}{c}{Prediction coordinates}\\
\cmidrule(l){2-4}
 & Spectral & $k$-means & SimHash\\
\midrule
Spectral & 16.48 & 15.78$^{\dagger}$ & 15.54\\
$k$-means & 14.60 & 14.07 & 14.65\\
SimHash & 10.43 & 10.04 & 11.10\\
\bottomrule
\end{tabular*}
\end{minipage}\par\medskip
\begin{minipage}[t]{0.485\linewidth}
\centering
1 GiB\par\smallskip
\begin{tabular*}{\linewidth}{@{\extracolsep{\fill}}lrrr@{}}
\toprule
Partition & \multicolumn{3}{c}{Prediction coordinates}\\
\cmidrule(l){2-4}
 & Spectral & $k$-means & SimHash\\
\midrule
Spectral & 15.77 & 14.80 & 15.54\\
$k$-means & 16.21 & 15.89 & 12.22\\
SimHash & 14.15 & 14.20 & 11.10\\
\bottomrule
\end{tabular*}
\end{minipage}\hfill
\begin{minipage}[t]{0.485\linewidth}
\centering
4 GiB\par\smallskip
\begin{tabular*}{\linewidth}{@{\extracolsep{\fill}}lrrr@{}}
\toprule
Partition & \multicolumn{3}{c}{Prediction coordinates}\\
\cmidrule(l){2-4}
 & Spectral & $k$-means & SimHash\\
\midrule
Spectral & 23.38 & 21.75$^{\dagger}$ & 20.41\\
$k$-means & 21.43 & 20.95$^{\dagger}$ & 20.37\\
SimHash & 18.67 & 18.01$^{\dagger}$ & 16.80\\
\bottomrule
\end{tabular*}
\end{minipage}
\caption{\textbf{Three partitions crossed with three prediction-coordinate families.}
Entries are combined MME+MMStar hit rates (\%) at layer 16.
Each panel fixes the predictor-payload budget.
$\dagger$ marks construction NMSE above $\tau=.003$.}
\label{tab:partition-coverage}
\end{table}

\runin{Coverage depends on both choices.}
At 4 GiB, Spectral coordinates yield the highest coverage within every partition: 23.38\%, 21.43\%, and 18.67\% for Spectral, $k$-means, and SimHash partitions.
At 0.25 GiB, Spectral coordinates give the highest coverage in the Spectral partition, while SimHash coordinates give the highest coverage in the other two partitions.
The preferred coordinate family therefore depends on both the partition and the storage budget.

\runin{Construction error and realized payload.}
Table~\ref{tab:partition-coordinate-errors} reports full-output construction residual NMSE after quantization and actual predictor payload.
Five of the 36 configurations exceed the construction target; daggers identify those points in both tables.
All payloads remain below their nominal ceilings.
A rank-$r$ predictor stores $r+1$ output vectors, each with 4,096 INT8 coefficients and 32 FP16 scales, for $4{,}160(r+1)$ bytes.

\begin{table}[!htbp]
\centering\footnotesize
\setlength{\tabcolsep}{4pt}
\begin{tabular*}{\linewidth}{@{\extracolsep{\fill}}rllrr@{}}
\toprule
\shortstack{Budget\\(GiB)} & Partition & Coordinates & \shortstack{Construction\\NMSE ($10^{-3}$)} & \shortstack{Payload\\(GiB)}\\
\midrule
0.25 & Spectral & Spectral & 2.868 & 0.062\\
 &  & $k$-means & 3.070$^{\dagger}$ & 0.068\\
 &  & SimHash & 2.663 & 0.230\\
 & $k$-means & Spectral & 2.096 & 0.227\\
 &  & $k$-means & 2.286 & 0.238\\
 &  & SimHash & 2.881 & 0.082\\
 & SimHash & Spectral & 1.421 & 0.223\\
 &  & $k$-means & 1.586 & 0.235\\
 &  & SimHash & 2.850 & 0.037\\
\midrule
0.5 & Spectral & Spectral & 2.868 & 0.062\\
 &  & $k$-means & 3.070$^{\dagger}$ & 0.068\\
 &  & SimHash & 2.895 & 0.444\\
 & $k$-means & Spectral & 2.240 & 0.485\\
 &  & $k$-means & 2.480 & 0.484\\
 &  & SimHash & 2.881 & 0.082\\
 & SimHash & Spectral & 1.813 & 0.496\\
 &  & $k$-means & 1.964 & 0.462\\
 &  & SimHash & 2.850 & 0.037\\
\midrule
1 & Spectral & Spectral & 2.189 & 0.963\\
 &  & $k$-means & 2.426 & 0.991\\
 &  & SimHash & 2.895 & 0.444\\
 & $k$-means & Spectral & 2.415 & 0.943\\
 &  & $k$-means & 2.700 & 0.950\\
 &  & SimHash & 2.112 & 0.966\\
 & SimHash & Spectral & 2.318 & 0.982\\
 &  & $k$-means & 2.587 & 0.992\\
 &  & SimHash & 2.048 & 0.995\\
\midrule
4 & Spectral & Spectral & 2.881 & 2.091\\
 &  & $k$-means & 3.174$^{\dagger}$ & 2.034\\
 &  & SimHash & 2.905 & 2.221\\
 & $k$-means & Spectral & 2.825 & 2.235\\
 &  & $k$-means & 3.192$^{\dagger}$ & 2.226\\
 &  & SimHash & 2.870 & 2.822\\
 & SimHash & Spectral & 2.876 & 1.607\\
 &  & $k$-means & 3.048$^{\dagger}$ & 1.450\\
 &  & SimHash & 2.901 & 1.926\\
\bottomrule
\end{tabular*}
\caption{\textbf{Construction error and predictor payload for the 36 crossed policies.}
Spectral and $k$-means denote Non-bisecting Spectral and Bisecting $k$-means partitions.
$\dagger$ marks construction NMSE above $\tau=.003$.
Payload is the serialized INT8 predictor size.}
\label{tab:partition-coordinate-errors}
\end{table}

\runin{Partition and coordinate storage.}
The matching partition--coordinate frontends occupy 32.5 MiB for Spectral, 7.94 MiB for SimHash, and 121.60 GiB for the unoptimized recursive $k$-means implementation.
The $k$-means total includes the centroid tree, directory arrays, and feature coefficients.
Crossed configurations need the state for both address routing and coordinate computation.
The predictor-payload ceilings in the tables account for the local output maps; frontend state and runtime workspaces are separate.

\clearpage
\subsection{Fitting-error distributions by modality and rank}

\begin{figure}[!htbp]
\centering
\includegraphics[width=\linewidth]{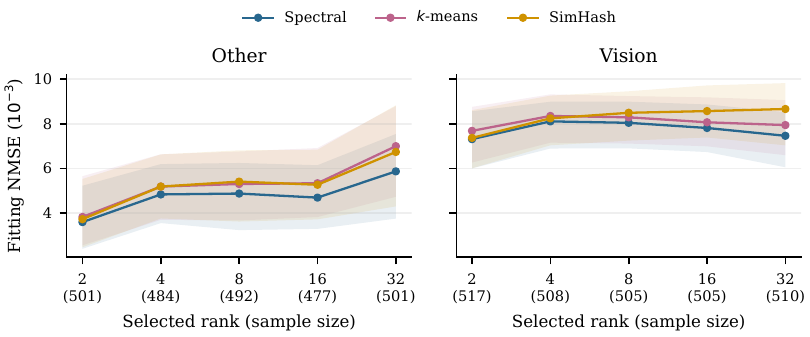}
\caption{\textbf{Construction fitting errors on fixed Spectral regions.}
Points show the median regional residual NMSE; bands span the interquartile range.
Each coordinate family uses the same regions, ranks, and targets.
Parentheses give the number of paired regions for each modality and rank.}
\label{fig:fixed-spectral-fit}
\end{figure}

\begin{figure}[!htbp]
\centering
\includegraphics[width=\linewidth]{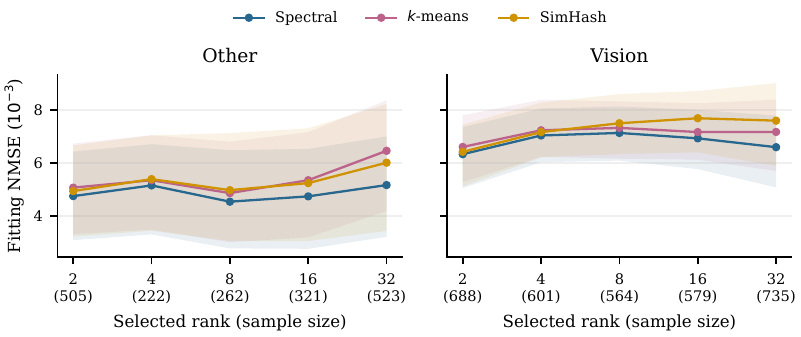}
\caption{\textbf{Construction fitting errors on fixed Bisecting $k$-means regions.}
Points and bands use the same definitions as Figure~\ref{fig:fixed-spectral-fit}.
Each rank groups the regions assigned that rank in the source policy.}
\label{fig:fixed-kmeans-fit}
\end{figure}

Figures~\ref{fig:fixed-spectral-fit} and~\ref{fig:fixed-kmeans-fit} show the distribution of paired regional errors.
The Spectral fit has lower error than the $k$-means and SimHash fits on 96.90\% and 95.23\% of sampled Other regions from the Spectral policy, and on 87.94\% and 86.44\% of its Vision regions.
The corresponding proportions for the $k$-means policy are 96.18\% and 94.22\% for Other, and 87.15\% and 86.55\% for Vision.
For the SimHash policy, the proportions are 86.76\% and 97.24\% for Other, and 61.64\% and 88.68\% for Vision.

\runin{Sampling and numerical checks.}
Within each modality--rank stratum, a frozen hash ordering selects entries without replacement.
The Spectral and $k$-means samples redistribute undersubscribed strata within their own source policy; the SimHash sample takes 500 entries from each of ten strata.
The study contains 45,000 fits over 15,000 sampled entries.
Direct evaluation on exact MLP outputs checks 90 preselected fits; the largest absolute discrepancy from the sufficient-statistic error is $3.61\times10^{-6}$.

\subsection{Spectral coordinates against PCA, $k$-means and SimHash: the complete grid}
\label{app:pca-geometry}

\runin{Protocol.}
Every cache in Table~\ref{tab:grid-full} is built for one layer on the same 10\% Cauldron sample (14.0M MLP inputs), under the same predictor-payload ceiling and error target $\tau=.003$, and is evaluated on all 3,874 MME and MMStar questions.
Rows fix the partition and columns fix the predictor features; the diagonal holds the complete caches of Table~\ref{tab:hierarchy-summary}, full PCA among them.
Coordinates are computed exactly here; at inference a Router computes the spectral ones (Table~\ref{tab:router-pca}).
The local bandwidth $k$ is chosen per layer and budget on 500 held-out Cauldron questions, never on the benchmarks.
Bisecting $k$-means and Bisecting Spectral route an input through node-specific splits; they serve as references, not deployable caches.
Memory for the Router or its equivalent is not in the ceiling: per layer it is about 2~MiB for PCA, 32.5~MiB for the spectral Router and 7.9~MiB for SimHash.

\begin{table}[!htbp]
\centering\scriptsize
\setlength{\tabcolsep}{2.2pt}\renewcommand{\arraystretch}{1.05}
\newcommand{\gridhead}{Partition $\backslash$ features & SH & PCA & KM & NBS & LBS & BS\\\midrule}
\begin{minipage}[t]{0.49\linewidth}\centering
\textbf{Layer 16, 1 GiB}\\[2pt]
\begin{tabular}{@{}lrrrrrr@{}}
\toprule\gridhead
SimHash & 9.56 & 12.25 & 13.06 & 13.35 & 13.79 & 12.62\\
PCA & 16.87 & 14.48 & 14.38 & 15.26 & 15.25 & 13.88\\
Bisect.\ $k$-means & 12.22 & 16.14 & 15.88 & 16.22 & 16.39 & 14.81\\
Non-bisect.\ Spectral & 15.06 & 13.72 & 14.05 & 14.04 & 14.56 & 13.51\\
Local-bw.\ Spectral & 16.62 & 14.52 & 14.31 & 15.44 & 15.75 & 13.57\\
Bisect.\ Spectral & 13.13 & 17.69 & 16.63 & 17.75 & 17.78 & 15.77\\
\bottomrule
\end{tabular}
\end{minipage}\hfill
\begin{minipage}[t]{0.49\linewidth}\centering
\textbf{Layer 16, 4 GiB}\\[2pt]
\begin{tabular}{@{}lrrrrrr@{}}
\toprule\gridhead
SimHash & 15.68 & 17.41 & 17.21 & 18.88 & 19.02 & 17.38\\
PCA & 21.58 & 23.95 & 22.64 & 24.12 & 24.56 & 22.37\\
Bisect.\ $k$-means & 20.37 & 21.39 & 20.95 & 21.41 & 21.49 & 20.31\\
Non-bisect.\ Spectral & 20.22 & 22.67 & 21.96 & 22.97 & 23.30 & 21.63\\
Local-bw.\ Spectral & 21.28 & 23.49 & 23.22 & 24.93 & 25.33 & 22.96\\
Bisect.\ Spectral & 21.75 & 23.69 & 22.41 & 24.36 & 24.38 & 22.33\\
\bottomrule
\end{tabular}
\end{minipage}

\vspace{6pt}
\begin{minipage}[t]{0.49\linewidth}\centering
\textbf{Layer 2, 1 GiB}\\[2pt]
\begin{tabular}{@{}lrrrrrr@{}}
\toprule\gridhead
SimHash & 25.05 & 31.41 & 33.40 & 31.66 & 30.67 & 32.71\\
PCA & 65.77 & 73.21 & 73.53 & 74.16 & 74.16 & 72.75\\
Bisect.\ $k$-means & 72.61 & 79.99 & 80.49 & 80.53 & 80.79 & 79.74\\
Non-bisect.\ Spectral & 68.26 & 72.64 & 73.24 & 73.58 & 73.74 & 72.47\\
Local-bw.\ Spectral & 68.86 & 75.98 & 71.91 & 76.89 & 77.11 & 71.60\\
Bisect.\ Spectral & 73.01 & 79.30 & 79.18 & 80.55 & 80.32 & 79.15\\
\bottomrule
\end{tabular}
\end{minipage}\hfill
\begin{minipage}[t]{0.49\linewidth}\centering
\textbf{Layer 2, 4 GiB}\\[2pt]
\begin{tabular}{@{}lrrrrrr@{}}
\toprule\gridhead
SimHash & 41.68 & 67.24 & 69.81 & 69.08 & 67.97 & 69.37\\
PCA & 74.40 & 79.41 & 79.91 & 81.73 & 81.80 & 79.01\\
Bisect.\ $k$-means & 75.42 & 80.97 & 80.69 & 81.53 & 81.45 & 80.54\\
Non-bisect.\ Spectral & 72.88 & 77.44 & 78.82 & 80.31 & 79.90 & 77.71\\
Local-bw.\ Spectral & 74.59 & 77.86 & 78.56 & 80.58 & 80.49 & 78.09\\
Bisect.\ Spectral & 76.87 & 79.74 & 82.21 & 83.06 & 83.61 & 81.06\\
\bottomrule
\end{tabular}
\end{minipage}
\caption{\textbf{Hit rate (\%) of one cache layer for every partition and every set of predictor features.}
SH: SimHash; KM: $k$-means; NBS: Non-bisecting Spectral (the paper's coordinates); LBS: Local-bandwidth Spectral; BS: Bisecting Spectral.}
\label{tab:grid-full}
\end{table}

\runin{Reading the grid.}
As predictor features, the paper's spectral coordinates (NBS column) beat principal components (PCA column) under every partition, layer and budget, 24 of 24, by 1.1 points on average, at the same error per accepted token (held-out ratio 0.92--1.09).
With a local bandwidth, the complete spectral cache (diagonal) covers more than full PCA in all four settings: 15.75, 25.33, 77.11 and 80.49\%, which is 1.1--3.9 points above full PCA.
A Bisecting Spectral partition with the paper's spectral features reaches 17.75, 24.36, 80.55 and 83.06\%, 1.4--7.0 points above the deployed cache; a partition that can be routed in one pass at this coverage is the extension Section~\ref{sec:runtime-performance} refers to.
Held-out error is reported rather than matched: at layer 16, the error per accepted token on MME + MMStar is 19.6--21.4$\times10^{-3}$ for the two bisecting partitions, against 25.2--27.6$\times10^{-3}$ for PCA and the deployed partition.

\subsection{How far the spectral coordinates are from principal components}

\runin{Similarity on native activations.}
Table~\ref{tab:pca-similarity} compares the first 16 coordinates of each method with the top 16 principal components of the same activations: the canonical correlations between the two subspaces, and the share of the 16 address bits (the signs of the coordinates, which define the region address) that agree after matching each coordinate to one principal component.
At layer 16 the paper's coordinates stay close to the principal components; at layer 2 a quarter of their address bits differ, and a local bandwidth moves them further at both layers.

\begin{table}[!htbp]
\centering\footnotesize
\setlength{\tabcolsep}{3pt}\renewcommand{\arraystretch}{1.05}
\begin{tabular*}{\linewidth}{@{\extracolsep{\fill}}lrrrr@{}}
\toprule
 & \multicolumn{2}{c}{Canonical correlation} & \multicolumn{2}{c}{Address bits agreeing with PCA}\\
\cmidrule(lr){2-3}\cmidrule(l){4-5}
Coordinates & Layer 16 & Layer 2 & Layer 16 & Layer 2\\
\midrule
Non-bisecting Spectral (paper) & 0.96--0.98 & 0.92--0.93 & 87--89\% & 72--76\%\\
Local-bandwidth Spectral & 0.94--0.96 & 0.84--0.87 & 77--82\% & 68--74\%\\
Bisecting Spectral & 0.73--0.82 & 0.64--0.76 & 64--68\% & 64--65\%\\
Bisecting $k$-means (reference) & 0.63--0.64 & 0.38--0.69 & 61--63\% & 60--63\%\\
SimHash (reference) & 0.40--0.43 & 0.34--0.35 & 58--61\% & 60\%\\
\bottomrule
\end{tabular*}
\caption{\textbf{First 16 coordinates against the top 16 principal components}, range over image and text tokens.}
\label{tab:pca-similarity}
\end{table}

\runin{A same-covariance control.}
Principal components depend on the data only through its covariance, so a Gaussian sample with the same mean and covariance has the same principal components up to sampling noise.
If the spectral coordinates departed from the principal components on the activations but not on such a matched Gaussian, the departure would come from structure beyond the covariance.
For each layer and token type we sampled 12,000 of the paper's 1M spectral-basis anchors (three independent draws), drew a matched Gaussian, and ran the paper's spectral construction unchanged on both: the affinity of Section~\ref{sec:candidate-construction} with one $\sigma$ at mean affinity 0.8, and normalized-cut eigenvectors.
We repeated the run with a local bandwidth, $k=30$.
Table~\ref{tab:same-cov} reports the share of the 16 address bits that agree with the principal components of the same set.
On the matched Gaussian 84--96\% agree, the rest because components of nearly equal variance can swap order.
On the activations, the paper's kernel agrees 1--5 points less at layer 16 and 8--16 points less at layer 2, and a local bandwidth lowers the agreement to 63--82\% while the matched Gaussian stays where it was.
The values on the activations are close to those of Table~\ref{tab:pca-similarity}, which used native rows rather than anchors.

\begin{table}[!htbp]
\centering\footnotesize
\setlength{\tabcolsep}{3pt}\renewcommand{\arraystretch}{1.05}
\begin{tabular*}{\linewidth}{@{\extracolsep{\fill}}lrrrr@{}}
\toprule
 & \multicolumn{2}{c}{Paper's kernel} & \multicolumn{2}{c}{Local bandwidth}\\
\cmidrule(lr){2-3}\cmidrule(l){4-5}
Layer, tokens & Activations & Matched Gaussian & Activations & Matched Gaussian\\
\midrule
Layer 16, text & 90--92 & 93--96 & 72--74 & 93--96\\
Layer 16, image & 89--90 & 92--95 & 78--82 & 92--95\\
Layer 2, text & 74--77 & 84--88 & 63--66 & 84--88\\
Layer 2, image & 76--78 & 86--93 & 67--69 & 86--92\\
\bottomrule
\end{tabular*}
\caption{\textbf{Address bits agreeing with principal components (\%)}, range over three draws of anchors.}
\label{tab:same-cov}
\end{table}

\runin{The geometry behind the departure.}
On the same anchors we measured the intrinsic dimension (TwoNN estimator) and the Spearman correlation between geodesic distance on the 10-nearest-neighbour graph and Euclidean distance.
A correlation equal to that of the matched Gaussian means that the data are flat at the scale of the graph; a lower one means that they fold.
The activations are locally 8--28 dimensional at both layers, against 140--197 for the matched Gaussian (Table~\ref{tab:geometry}).
What separates the layers is folding.
At layer 16 the geodesic--Euclidean correlation equals that of the matched Gaussian: the activations occupy a low-dimensional but flat region, where the spectral coordinates depart least from the principal components.
At layer 2 it is lower, 0.58--0.63 for image tokens and 0.13--0.21 for text tokens, and the spectral coordinates depart most.
Spectral coordinates therefore have the most to add where the activations have curved geometric structure, and the cache results agree: at layer 2 with 1~GiB, Local-bandwidth Spectral covers 77.11\% against 73.21\% for full PCA, and of the calls that full PCA leaves to the original MLP it serves 15\% at 1~GiB and 5\% at 4~GiB, against 1.5--1.8\% at layer 16.
The tree search and the budgeted selection do not create the difference: on the construction data, the PCA cache and the Local-bandwidth Spectral cache reach the same coverage, within 0.7 points in all four settings, at the same error target and memory budget; the difference appears on unseen benchmark inputs.

\begin{table}[!htbp]
\centering\footnotesize
\setlength{\tabcolsep}{3pt}\renewcommand{\arraystretch}{1.05}
\begin{tabular*}{0.7\linewidth}{@{\extracolsep{\fill}}lrr@{}}
\toprule
Layer, tokens & Intrinsic dimension & Geodesic--Euclidean correlation\\
\midrule
Layer 16, text & 18--19 / 140 & 0.72--0.76 / 0.74\\
Layer 16, image & 27--28 / 156 & 0.74--0.76 / 0.72\\
Layer 2, text & 8--9 / 197 & 0.13--0.21 / 0.61\\
Layer 2, image & 25--26 / 160 & 0.58--0.63 / 0.71\\
\bottomrule
\end{tabular*}
\caption{\textbf{Geometry of the anchors}, activations / matched Gaussian, range over three draws.}
\label{tab:geometry}
\end{table}

\subsection{Cost of the Router against a PCA projection}

PCA computes its coordinates with one exact projection, while the spectral coordinates need a Router.
Table~\ref{tab:router-pca} gives the time, size and sign accuracy of both, and Table~\ref{tab:hit-stages} the stages of one batch-one hit on the A100, where only the coordinate stage differs.
A Router at half the paper's width keeps at least 99.1\% of the held-out coordinate signs at 14.3~$\mu$s per M5 decode token, against 19.4~$\mu$s at the paper's width and 8.0~$\mu$s for PCA.

\begin{table}[!htbp]
\centering\scriptsize
\setlength{\tabcolsep}{2pt}\renewcommand{\arraystretch}{1.05}
\begin{tabular*}{\linewidth}{@{\extracolsep{\fill}}lrrrrrr@{}}
\toprule
 & & \multicolumn{3}{c}{Time ($\mu$s)} & \multicolumn{2}{c}{Sign agreement (\%)}\\
\cmidrule(lr){3-5}\cmidrule(l){6-7}
Coordinates (Router width) & Params & \shortstack{M5 decode\\1 token} & \shortstack{M5 prefill\\285 tokens} & \shortstack{A100\\4,096 tokens} & Held-out & MME + MMStar\\
\midrule
PCA projection & 0.52M & 8.0 & 76 & 39 & exact & exact\\
Router, 128 & 1.06M & 13.3 & 80 & 66 & 98.8--99.0 / 98.6--99.0 & 97.7--98.6 / 96.9--98.5\\
Router, 256 & 2.13M & 14.3 & 109 & 117 & 99.3--99.4 / 99.1--99.3 & 98.3--99.2 / 97.8--99.0\\
Router, 512 (paper) & 4.26M & 19.4 & 170 & 224 & 99.4--99.7 / 99.1--99.6 & 98.4--99.6 / 97.7--99.4\\
Router, 1024 & 8.52M & 40.5 & 327 & 349 & -- & --\\
\bottomrule
\end{tabular*}
\caption{\textbf{Router or PCA: time, size and sign accuracy of the coordinates, per layer.} BF16 weights; M5 times inside our runtime, A100 times in a single-MLP benchmark. Sign agreement is over all 127 coordinates at layers 2 and 16, image and text tokens, for the paper's coordinates / Local-bandwidth Spectral.}
\label{tab:router-pca}
\end{table}

\begin{table}[!htbp]
\centering\footnotesize
\setlength{\tabcolsep}{3pt}\renewcommand{\arraystretch}{1.05}
\begin{tabular*}{0.62\linewidth}{@{\extracolsep{\fill}}lrr@{}}
\toprule
Stage & Router & PCA\\
\midrule
Coordinates (Router or PCA) & 20.1 & 7.4\\
Prefix lookup and support check & 2.3 & 2.3\\
Routing decision, GPU to CPU & 4.3 & 4.3\\
CPU reconstruction (rank 4, INT8) & 5.4 & 5.5\\
Copy of the hit row, CPU to GPU & 4.0 & 4.0\\
Launch, polling and synchronization & 18.4 & 18.3\\
Input copy & 1.5 & 1.5\\
\midrule
Total & 56.0 & 43.3\\
\bottomrule
\end{tabular*}
\caption{\textbf{One batch-one cache hit on the A100, per layer ($\mu$s).}}
\label{tab:hit-stages}
\end{table}

\clearpage
\section{Fixed-Region Predictor Comparison}
\label{app:fixed-region-predictor}
\label{app:design-validation-plan}

Table~\ref{fig:fixed-region-equal-bytes} compares shared Spectral coordinates with independent full-input projections at matched per-entry storage.
Both predictor families approximate the same local MLP functions on the same evaluation inputs.

\runin{Predictor families and matched storage.}
For a region $v$ and rank $r$, the full-X predictor is
\[
 g_{v,r}(\mathbf x)=\mathbf c_{v,r}+\mathbf A_{v,r}\mathbf B_{v,r}^{\top}\mathbf x,
\]
where $\mathbf B_{v,r}$ maps the 4,096-dimensional MLP activation to $r$ coefficients and $\mathbf A_{v,r}$ maps those coefficients to the 4,096-dimensional output.
The Spectral predictor instead selects $r$ of the Router's 127 coordinates and fits an independent output map and intercept for each region.
The reported comparison pairs Spectral ranks $4,8,16$ with full-X ranks $2,4,8$, giving approximately $80,144,272$ KiB of FP32 predictor parameters per entry.
The payload counts the region-specific FP32 parameters. Shared Router weights and serving metadata are accounted for separately.
Full-X is affine in the raw input; the Spectral fit is affine in the nonlinear Router coordinates.

\runin{Fixed regions and grouped holdout.}
At Qwen3.5-9B layer 16, the trained Spectral Router fixes the Non-bisecting Spectral address tree for all compared predictors.
We sample up to 500 eligible regions per prefix depth, stratified by modality and bucket population.
Cauldron 10\% rows are split by complete question--answer or canonical image group into 70\% fitting, 10\% calibration, and 20\% untouched test data.
At a given prefix depth, both methods use the same regions and physical rows.
The reported residual NMSE divides squared prediction error by $\|\mathbf r^{\mathrm{pre}}+f(\mathbf x)\|_2^2$ and uses inverse region-inclusion probabilities in the aggregate.
The held-out evaluation directly applies the FP32 predictors to every sampled input.

\runin{Observed approximation crossover.}
At the smallest matched entry size, shared Spectral coordinates yield lower held-out error at every reported prefix depth; full-X yields lower error at the two larger matched sizes.
The small-entry result motivates the shared-coordinate representation in Section~\ref{sec:proof-of-concept}.
The fixed-rank comparison with $k$-means-derived and SimHash features in Appendix~\ref{app:fixed-region-fit} instead measures fitting error on already selected construction regions.

\runin{Support-decision dependency.}
When predictor support is checked in region-specific projected coordinates, full-X must evaluate $\mathbf B_{v,r}^{\top}\mathbf x$ before deciding whether a matching query should fall back.
A host-side projection first needs the full activation on the CPU; a GPU-side projection needs its regional matrix resident or transferred.
Already identified lookup misses can take the original MLP path without this work, but support-rejected calls become known only after the projection and check.
Shared Spectral coordinates are already available on the GPU for addressing and permit the range check before host predictor access.

\FloatBarrier
\Needspace{8\baselineskip}
\section{Layer Selection}
\label{app:layer-selection-details}

\subsection{Conditional greedy search}

Let $D$ be the set of layers whose caches are disabled, $\mathcal Q$ the calibration questions, and $T_q$ the number of recorded answer tokens for question $q$.
At answer position $t$, $p_{\mathrm{native},q,t}$ and $p_{D,q,t}$ are the original and cached models' full-vocabulary next-token distributions, conditioned on the same image, prompt, and preceding answer tokens.
The selection score averages KL over answer positions within each question and then gives every question equal weight:
\begin{equation}
 \mathcal L(D)=\frac1{|\mathcal Q|}
 \sum_{q\in\mathcal Q}\frac1{T_q}\sum_{t=1}^{T_q}
 D_{\mathrm{KL}}\!\left(p_{\mathrm{native},q,t}\,\|\,p_{D,q,t}\right).
 \label{eq:selection-kl}
\end{equation}
Set $D_0=\varnothing$ and, for $k=0,\ldots,K-1$, select
\[
 \ell_{k+1}=\arg\min_{\ell\notin D_k}\mathcal L(D_k\cup\{\ell\}),
 \qquad D_{k+1}=D_k\cup\{\ell_{k+1}\}.
\]
Ties are resolved by the implementation's fixed layer-index rule.
Every candidate retains the same trees and per-layer predictor-storage budgets.
Disabling a layer restores the original MLP and bypasses its Router and cache.
The retained layers keep their original predictor budgets and coefficients.
We adopt $K=4$ removals, leaving 28 cache-enabled layers.
If all choices increase KL at a step, the least-increasing candidate is selected and its negative gain is recorded.
The four-step procedure evaluates $32+31+30+29=122$ candidates, plus the all-enabled baseline.
Table~\ref{tab:model-results-submitted} fixes the disabled set to $\{0,1,3,31\}$ for all cache configurations.

\subsection{Calibration trajectories and numerical profile}

The completed search uses 1,000 complete questions, 3,293 answer tokens, and 249,770 prompt-plus-answer tokens from the frozen Cauldron General calibration sample.
The questions belong to the Cauldron calibration population used for tree construction.
Questions are distributed over worker shards, but aggregation gives every question equal weight, irrespective of shard size or answer length.
The experiment uses layer indices 0--31.

Inputs and answer tokens come from the immutable execution index.
The first answer token is predicted from the prompt; subsequent tokens are predicted incrementally from their preceding recorded tokens using the native recurrent/KV state machinery.
The actual last answer token is included in the loss.
Each question and candidate mask initializes independent language state and computes real vision features.
Only CPU input preprocessing and frozen native reference outputs are reused.
Full-sequence teacher forcing is not substituted for incremental decoding without parity evidence.

The objective uses native-to-candidate KL at temperature 1 over the entire vocabulary, without top-$k$ truncation, KL clipping, or a cap on any question's contribution.
Final normalized hidden states are passed through the unchanged LM head, with FP32 log-softmax for scoring.
The criterion uses full-model output distributions over all measured positions.

The reference profile uses BF16 model execution, disables TF32, enables deterministic PyTorch algorithms, and fixes the cuBLAS workspace configuration to \texttt{:4096:8}.
Fresh native references were generated under that same profile after long-answer repeatability checks.
The completed native, all-enabled calibration, selected-mask, and fixed-edge-mask comparisons use that matching profile and the same frozen runtime implementation.

\subsection{Marginal benefit of disabling additional caches}
\label{app:layer-selection-marginal-benefit}

For the $0.003$ construction error budget and 4 GiB per cache-enabled layer,
Table~\ref{tab:layer-selection-marginal-kl} reports the completed conditional greedy trajectory.
The marginal reduction is $\mathcal L(D_{k-1})-\mathcal L(D_k)$; the cumulative reduction is relative to the all-cache-enabled baseline $D_0$.
No released budget is reassigned to the remaining caches.
The complete removal order is $1\to3\to0\to31\to26\to15\to27\to11$.
Scores for $D_0$ through $D_6$ reuse the frozen earlier search.
Before extending the search, we recomputed native hidden states and the six-removal configuration on all 1,000 calibration questions, requiring exact agreement with the saved native states and per-question KL, Jensen--Shannon divergence, negative log-likelihood, top-1, and answer-token metrics.
The two additional rounds evaluated all 26 and 25 remaining candidates, respectively, using the same calibration questions, trees, and numerical profile.

\begin{table}[!htbp]
\centering
\small
\begin{tabular}{rrrrr}
\toprule
Disabled & Newly disabled & Calibration KL & Marginal reduction & Cumulative reduction \\
\midrule
0 & --- & 0.104 & --- & 0.00\% \\
1 & 1 & 0.084 & 0.020 & 19.16\% \\
2 & 3 & 0.073 & 0.011 & 29.47\% \\
3 & 0 & 0.062 & 0.011 & 40.31\% \\
4 & 31 & 0.056 & 0.006 & 45.97\% \\
5 & 26 & 0.054 & 0.003 & 48.56\% \\
6 & 15 & 0.050 & 0.003 & 51.82\% \\
7 & 27 & 0.049 & 0.002 & 53.36\% \\
8 & 11 & 0.046 & 0.002 & 55.48\% \\
\bottomrule
\end{tabular}
\caption{\textbf{Greedily disabling cache layers reduces calibration KL at every step of this observed path.}
The 1,000-question search uses $B=4$ GiB/layer and $\tau=.003$; layer indices are zero-based, and each row adds one more disabled cache to the preceding mask.}
\label{tab:layer-selection-marginal-kl}
\end{table}

\begin{table}[!htbp]
\centering
\small
\begin{tabular}{rrrrr}
\toprule
Disabled & MME Acc. (\%) & $\Delta$ MME (pp) & MMStar Acc. (\%) & $\Delta$ MMStar (pp) \\
\midrule
0 & $85.83\pm2.20$ & --- & $66.27\pm1.29$ & --- \\
1 & $85.69\pm1.05$ & $-0.14$ & $65.87\pm0.83$ & $-0.40$ \\
2 & $84.72\pm2.37$ & $-0.97$ & $67.87\pm0.46$ & $+2.00$ \\
3 & $86.94\pm0.48$ & $+2.22$ & $68.27\pm0.23$ & $+0.40$ \\
4 & $89.31\pm1.05$ & $+2.36$ & $70.67\pm1.15$ & $+2.40$ \\
5 & $89.17\pm1.50$ & $-0.14$ & $69.73\pm1.01$ & $-0.93$ \\
6 & $88.33\pm0.83$ & $-0.83$ & $71.07\pm0.61$ & $+1.33$ \\
7 & $88.75\pm1.50$ & $+0.42$ & $71.20\pm0.00$ & $+0.13$ \\
8 & $90.14\pm1.97$ & $+1.39$ & $70.67\pm1.01$ & $-0.53$ \\
\bottomrule
\end{tabular}
\caption{\textbf{Lower calibration KL does not translate monotonically into benchmark accuracy.}
Rows evaluate the same greedy masks as Table~\ref{tab:layer-selection-marginal-kl} on 240 MME and 250 MMStar questions; accuracy is mean $\pm$ sample standard deviation over three generation runs.
Signed changes are relative to the preceding mask, and zero removals means all 32 caches are enabled.}
\label{tab:layer-selection-marginal-quality}
\end{table}

Every quality point in Table~\ref{tab:layer-selection-marginal-quality}, including the four-removal configuration, is newly evaluated on the same frozen benchmark images and prompts.
The generation profile is non-thinking, temperature 0.7, top-$p$ 0.8, top-$k$ 20, min-$p$ 0, generated-output-only presence penalty 1.5, repetition penalty 1, one beam, and a 64-token cap.
The base seed and question identity determine the sampling seed, shared across masks; every question independently executes its vision tower and language state.
The model, trees, per-enabled-layer budget, and numerical runtime are fixed.
These autoregressive quality runs are separate from the Cauldron calibration KL scoring; historical greedy-generation MME records are not mixed into this curve.
All 13,230 question evaluations remain in the accuracy denominator, including truncated and unparsed outputs.

Relative to all caches enabled, four removals lower calibration KL by 45.97\% and increase mean MME and MMStar accuracy by 3.47 and 4.40 percentage points, respectively.
Eight removals lower KL by 55.48\% and increase mean accuracy by 4.31 and 4.40 percentage points.
Thus, extending four removals to eight further lowers calibration KL by 17.60\%, while the mean MME gain is 0.83 percentage points and mean MMStar accuracy is unchanged.
The observed accuracy changes are nonmonotonic despite monotonically decreasing calibration KL.
The primary configuration uses four removals; the table reports the observed accuracy at each additional removal count.

\FloatBarrier
\Needspace{8\baselineskip}
\section{Supplementary Output-Fidelity Evaluation}
\label{app:output-fidelity}

Section~\ref{sec:layer-selection} describes how output differences guide layer selection; Equation~\eqref{eq:selection-kl} and the 1,000-question execution protocol are given in Appendix~\ref{app:layer-selection-details}, together with the adopted four-layer masks.
Here we evaluate all seven frozen Table~\ref{tab:model-results-submitted} configurations on the same MME-Coarse 240 questions (60 each for existence, count, position, and color) and MMStar-Coarse 250 questions.
The original short-answer prompts, images, processor, and tokenizer are unchanged.
The 1 and 4 GiB/layer caches retain their respective construction-error targets of 0.001 and 0.003, the same fitted predictors and coordinate ranges, and the same disabled layers $\{0,1,3,31\}$.

\runin{Common trajectories and aggregation.}
We use the original BF16 sampled answer-token trajectories with seeds 11, 22, and 33.
Each model receives the same image, prompt, and recorded preceding tokens, with independent real vision computation and fresh native incremental language state for every question.
A logit at an answer position predicts that token from its preceding prefix.
We include all answer positions, including formatting, special, and termination tokens and positions where all caches fall back.
There are 1,470 question--trajectory replays and 5,910 answer positions per configuration, or 10,290 replays and 41,370 positions in total.
We use the same BF16, GPTQ, and SmoothQuant quality-evaluation implementations on H100, including each model's own LM head and the frozen cache's natural hit/fallback behavior.
Five-question canaries spanning all four MME categories and MMStar verify exact raw-logit agreement between incremental replay and forced native generation for all seven configurations.
Independent BF16 repeats and a second H100 give exact agreement; disabling the GPTQ cache also verifies that its compatibility adjustment leaves uncached logits unchanged.
For a question with $T_q$ answer positions, set each position's weight to $\alpha_{q,t}=1/(|\mathcal Q|T_q)$.
Thus positions are averaged within each question, then questions receive equal weight separately within each dataset.
We report the mean and sample standard deviation across the three reference trajectories.
This standard deviation describes trajectory variation, not replay randomness or statistical significance.

\runin{Definitions.}
Let $z_t,\widetilde z_t\in\mathbb R^V$ denote reference and candidate logits.
Use vocabulary-centered logits $z_t^c=z_t-\operatorname{mean}(z_t)\mathbf1$.
With $\sum_t\alpha_t=1$, define
\begin{equation}
 \mathrm{Error}_{\mathrm{logit}}=\sum_t\alpha_t
 \frac{\norm{\widetilde z_t^c-z_t^c}_2^2}
 {\max(\norm{z_t^c}_2^2,10^{-12})}.
 \label{eq:logit-nmse}
\end{equation}
Centering removes uniform offsets that leave softmax unchanged.
For reference top-1 and top-2 tokens $a_t,b_t$ and candidate top-1 $\widetilde a_t$, define
\begin{align}
 F_{\mathrm{top1}}&=100\sum_t\alpha_t\ind[a_t\ne\widetilde a_t],\label{eq:top1-flip}\\
 \mathrm{Error}_{\mathrm{margin}}&=\sum_t\alpha_t
 |(\widetilde z_{t,a_t}-\widetilde z_{t,b_t})-(z_{t,a_t}-z_{t,b_t})|.\label{eq:margin-change}
\end{align}
The margin uses the same reference token pair in both models.
Ties use the smallest token ID, consistently for top-1 flips and the reference top-two pair.
Finally, with $p_t=\operatorname{softmax}(z_t)$ and $\widetilde p_t=\operatorname{softmax}(\widetilde z_t)$ at temperature 1,
\begin{equation}
 \overline D_{\mathrm{KL}}=
 \sum_t\alpha_t\sum_{v=1}^V p_{t,v}
       (\log p_{t,v}-\log\widetilde p_{t,v}).
 \label{eq:output-kl}
\end{equation}
We convert native logits to FP32 and use stable log-softmax over the complete 248,320-token vocabulary.
The metric measures conditional next-token deviation along the shared prefixes.
Centered-logit NMSE weights vocabulary coordinates equally, whereas KL weights them by the reference probabilities, so the metrics need not order configurations identically.
For direct quantization-plus-cache comparisons, the quantized model alone supplies $z_t$ and its reference top-two pair, while the preceding tokens remain the same BF16-recorded tokens.
We compute the divergence directly between the two compared models.

\begin{table}[H]
\centering\papertablestyle
\begin{tabular*}{\linewidth}{@{\extracolsep{\fill}}llrrrr@{}}
\toprule
Workload & Configuration & \shortstack{KL\\(nats) $\downarrow$} & \shortstack{Top-1 flip\\(\%) $\downarrow$} & \shortstack{Centered-logit\\NMSE $\downarrow$} & $|\Delta m|\downarrow$\\
\midrule
MME-Coarse & Original BF16 & $0$ & $0$ & $0$ & $0$\\
 & Ours (1 GiB/layer) & $0.0567{\scriptstyle\,\pm\,1.5\!\times\!10^{-5}}$ & $9.48{\scriptstyle\,\pm\,0}$ & $0.123{\scriptstyle\,\pm\,0.0004}$ & $1.35{\scriptstyle\,\pm\,0.0067}$\\
 & Ours (4 GiB/layer) & $0.0939{\scriptstyle\,\pm\,0.00023}$ & $11.4{\scriptstyle\,\pm\,0}$ & $0.149{\scriptstyle\,\pm\,0.00058}$ & $1.74{\scriptstyle\,\pm\,0.012}$\\
 & GPTQ W4A16 & $0.015{\scriptstyle\,\pm\,5.9\!\times\!10^{-5}}$ & $2.6{\scriptstyle\,\pm\,0}$ & $0.0587{\scriptstyle\,\pm\,5\!\times\!10^{-5}}$ & $0.744{\scriptstyle\,\pm\,0.0081}$\\
 & GPTQ + Ours & $0.118{\scriptstyle\,\pm\,0.00043}$ & $13.6{\scriptstyle\,\pm\,0}$ & $0.161{\scriptstyle\,\pm\,0.00035}$ & $1.85{\scriptstyle\,\pm\,0.014}$\\
 & SmoothQuant W8A8 & $0.0312{\scriptstyle\,\pm\,3.8\!\times\!10^{-5}}$ & $4.27{\scriptstyle\,\pm\,0}$ & $0.0664{\scriptstyle\,\pm\,0.00017}$ & $0.965{\scriptstyle\,\pm\,0.012}$\\
 & SmoothQuant + Ours & $0.0893{\scriptstyle\,\pm\,0.00014}$ & $11.1{\scriptstyle\,\pm\,0}$ & $0.159{\scriptstyle\,\pm\,0.00015}$ & $1.79{\scriptstyle\,\pm\,0.014}$\\
\midrule
MMStar-Coarse & Original BF16 & $0$ & $0$ & $0$ & $0$\\
 & Ours (1 GiB/layer) & $0.0236{\scriptstyle\,\pm\,0.00012}$ & $1.97{\scriptstyle\,\pm\,0.058}$ & $0.183{\scriptstyle\,\pm\,0.00059}$ & $1.14{\scriptstyle\,\pm\,0.0031}$\\
 & Ours (4 GiB/layer) & $0.0526{\scriptstyle\,\pm\,0.00044}$ & $3.03{\scriptstyle\,\pm\,0.058}$ & $0.245{\scriptstyle\,\pm\,0.00039}$ & $1.37{\scriptstyle\,\pm\,0.0085}$\\
 & GPTQ W4A16 & $0.0152{\scriptstyle\,\pm\,0.00016}$ & $1.24{\scriptstyle\,\pm\,0.0079}$ & $0.124{\scriptstyle\,\pm\,0.00026}$ & $0.978{\scriptstyle\,\pm\,0.0024}$\\
 & GPTQ + Ours & $0.0454{\scriptstyle\,\pm\,0.00058}$ & $3.09{\scriptstyle\,\pm\,0.043}$ & $0.246{\scriptstyle\,\pm\,0.00018}$ & $1.32{\scriptstyle\,\pm\,0.00034}$\\
 & SmoothQuant W8A8 & $0.0114{\scriptstyle\,\pm\,0.00024}$ & $1.09{\scriptstyle\,\pm\,0.025}$ & $0.114{\scriptstyle\,\pm\,0.00017}$ & $0.928{\scriptstyle\,\pm\,0.0056}$\\
 & SmoothQuant + Ours & $0.0684{\scriptstyle\,\pm\,0.00078}$ & $4.55{\scriptstyle\,\pm\,0.05}$ & $0.252{\scriptstyle\,\pm\,0.00034}$ & $1.49{\scriptstyle\,\pm\,0.0043}$\\
\bottomrule
\end{tabular*}
\caption{\textbf{Next-token fidelity reveals output deviations that task accuracy alone does not expose.}
Metrics compare the seven Table~\ref{tab:model-results-submitted} configurations against BF16 along common recorded answer trajectories, averaging positions within each question and then weighting questions equally.
Entries are mean $\pm$ sample standard deviation over three trajectories; the 1 and 4 GiB/layer caches use $\tau=.001$ and $\tau=.003$, respectively.}
\label{tab:output-fidelity}
\end{table}

\begin{table}[H]
\centering\papertablestyle
\begin{tabular*}{\linewidth}{@{\extracolsep{\fill}}llrrrr@{}}
\toprule
Workload & Reference model & \shortstack{KL\\(nats)} & \shortstack{Top-1 flip\\(\%)} & \shortstack{Centered-logit\\NMSE} & $|\Delta m|$\\
\midrule
MME-Coarse & GPTQ W4A16 & $0.114{\scriptstyle\,\pm\,0.00048}$ & $14.4{\scriptstyle\,\pm\,0}$ & $0.178{\scriptstyle\,\pm\,0.0003}$ & $1.66{\scriptstyle\,\pm\,0.033}$\\
 & SmoothQuant W8A8 & $0.118{\scriptstyle\,\pm\,0.00011}$ & $12.5{\scriptstyle\,\pm\,0}$ & $0.191{\scriptstyle\,\pm\,0.00037}$ & $1.92{\scriptstyle\,\pm\,0.013}$\\
\midrule
MMStar-Coarse & GPTQ W4A16 & $0.045{\scriptstyle\,\pm\,0.0008}$ & $3.53{\scriptstyle\,\pm\,0.045}$ & $0.287{\scriptstyle\,\pm\,0.00061}$ & $1.93{\scriptstyle\,\pm\,0.0097}$\\
 & SmoothQuant W8A8 & $0.0731{\scriptstyle\,\pm\,0.00092}$ & $4.83{\scriptstyle\,\pm\,0.03}$ & $0.276{\scriptstyle\,\pm\,0.00031}$ & $1.8{\scriptstyle\,\pm\,0.013}$\\
\bottomrule
\end{tabular*}
\caption{\textbf{Adding the frozen 4 GiB/layer cache introduces measurable next-token deviation relative to each quantized backbone.}
Each quantized model supplies its own reference logits on the same recorded prefixes, so the metrics compare cache composition directly rather than subtracting two BF16-relative deviations.
Aggregation matches Table~\ref{tab:output-fidelity}.}
\label{tab:output-fidelity-composition}
\end{table}

\begin{figure}[H]
\centering
\includegraphics[width=\linewidth]{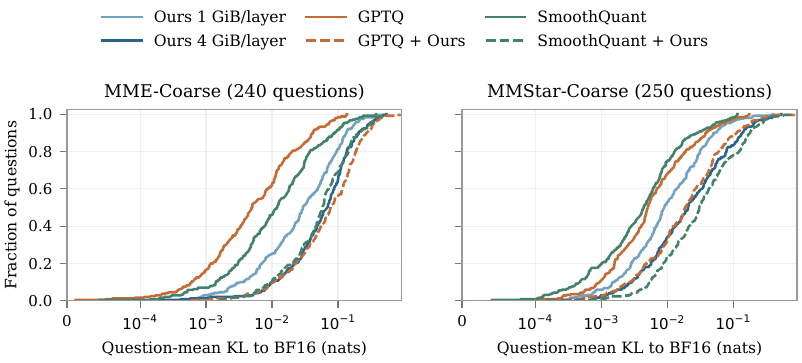}
\caption{\textbf{Cache- and quantization-induced output deviation is heterogeneous across questions.}
Curves show empirical CDFs of question-mean KL to BF16 on MME-Coarse and MMStar-Coarse after averaging the three recorded trajectories for each question.
Dashed curves add the frozen 4 GiB/layer cache to the quantized backbones; BF16 has zero KL and is omitted.}
\label{fig:output-fidelity-distribution}
\end{figure}

\runin{Observed deviations.}
The 1 GiB/layer configuration has mean KL of 0.0567 nats on MME and 0.0236 on MMStar, compared with 0.0939 and 0.0526 for the 4 GiB/layer configuration (Table~\ref{tab:output-fidelity}).
Both quantization-alone baselines have lower mean KL than either BF16 cache configuration on these subsets.
The 1 and 4 GiB caches use different construction targets and achieve different coverage.
Adding the 4 GiB/layer cache produces nonzero direct deviation from each quantized model (Table~\ref{tab:output-fidelity-composition}).
For example, MME SmoothQuant has BF16-relative KL of 0.0312 and SmoothQuant plus cache has 0.0893, but their direct KL is 0.1179, not the difference 0.0581.
Figure~\ref{fig:output-fidelity-distribution} shows heterogeneity across questions: the 4 GiB/layer BF16 cache has question-level median/90th-percentile KL of 0.0688/0.2047 on MME and 0.0207/0.1375 on MMStar.

\runin{First-answer diagnostics and token identity.}
The first-answer context is identical across all three trajectories for a given question.
All seven configurations give exactly zero cross-trajectory spread in first-position KL and flip rate, so we report each unique context once, using seed 11 as its representative, without an independent-seed standard deviation.
For the 1 and 4 GiB/layer BF16 caches, first-position KL is 0.2257/0.3684 on MME and 0.0352/0.1242 on MMStar, with flip rates of 37.92/45.42\% and 6.00/9.20\%, respectively.
Post-hoc inspection of the 240 MME contexts shows that 86 of 91 and 98 of 109 first-position flips for these two caches change only capitalization, such as \texttt{yes} to \texttt{Yes}; the corresponding counts are 25 of 25 for standalone GPTQ and 40 of 41 for standalone SmoothQuant.
The Table~\ref{tab:model-results-submitted} answer parser ignores capitalization, but these changes remain counted in every exact-token flip statistic above.
Machine-readable evidence also records first-answer diagnostics for every configuration and direct comparison, Jensen--Shannon divergence normalized by $\log 2$, and the candidate negative log likelihood of each recorded BF16 answer token.

\runin{Question weighting.}
Every question receives equal weight, including positions served by the original MLP.
The three trajectories share a question identity, and each MME question has a paired counterpart.
Reported standard deviations describe variation across the three recorded trajectories.

\FloatBarrier
\Needspace{8\baselineskip}
\section{Supplementary Evaluation Protocols and Results}
\label{app:complete-model-reporting}

\subsection{Data roles and operating-point configuration}
\label{app:experiment-protocol}

The primary evaluation uses MME existence, count, position, and color (240 questions) and MMStar coarse perception (250 questions).
The layer-selection questions come from the Cauldron General calibration population, which also contributes to cache construction.
Appendix~\ref{app:full-benchmarks} lists the data each construction step uses and audits image overlap with the evaluation sets.

Construction uses $10^6$ spectral anchors per layer and modality, a Router with hidden width 512 and 128 outputs, and predictor ranks $\{2,4,8,16,32\}$ with at least $4r$ physical observations.
Table~\ref{tab:model-results-submitted} compares $B=1$ GiB per enabled layer with $\tau=.001$ and $B=4$ GiB per enabled layer with $\tau=.003$.
Every cache configuration disables layers 0, 1, 3, and 31.
The nominal predictor ceilings across 28 enabled layers are 28 and 112 GiB.
The actual enabled predictor payloads are 19,076,233,280 bytes (17.77 GiB) and 103,460,589,440 bytes (96.36 GiB), excluding Router weights, directories, and workspaces.
Cache coefficients use block-128 symmetric INT8 storage.
GPTQ and SmoothQuant combinations reuse the BF16-trained $B=4$ GiB/layer, $\tau=.003$ cache: hits use the cached predictors, while misses and disabled layers use the quantized backbone.
The quantized runtime preserves the Router's coordinate convention under normalization rescaling.
The cache error budget describes construction on BF16 activations; answer quality is evaluated separately after quantized composition.
Construction analyses use native BF16 layer-16 inputs; layer indices are zero-based.

\subsection{Request measurements and token accounting}
\label{app:request-measurements}
The timing in this subsection uses the host-synchronized A100 runtime (Table~\ref{tab:model-results-submitted}); Appendix~\ref{app:runtime} covers the single-graph runtime and the M5 Pro.
The primary workload contains 240 MME basic-type questions and 250 MMStar coarse-perception questions.
Quality is the mean of three independent non-thinking generation runs with base seeds 11, 22, and 33 and a 64-token output cap.
Sampling uses temperature 0.7, top-$p$ 0.8, top-$k$ 20, min-$p$ 0, presence penalty 1.5, repetition penalty 1, and one beam.
A stable hash of the base seed and question identity determines each question's sampling seed.
Every quality run recomputes the vision tower, prefill, and generation for each question.
Hit rates sum replaced calls and attempted calls over the 28 enabled layers, combining prefill and decode; disabled layers are excluded.
The quality runs use H100 GPUs, while the phase wall-clock and GPU-activity summaries use A100 with the same seven model/cache configurations.

The final GPU measurements use one NVIDIA A100-SXM4-40GB.
Seven conditions run sequentially for three repeats each, for a total of 21 component summaries.
Reported times are means of language-model GPU kernel activity interval unions; sampling kernels, memory copies, CPU lookup/reconstruction, vision-tower work, and idle intervals are excluded.
Overlapping kernel activity is counted once.
The measured language model includes attention, all 32 layers, normalization, and the LM head.
Prefill uses 26 full cohorts of 4,096 real tokens with independent request contexts; the incomplete tail is excluded from the per-cohort mean.
Decode runs one request at a time (B1), with GPU time normalized by the number of decode steps.
The reprofile uses frozen real requests and each condition's natural sampled continuation; output sequences are not forced to match across methods.
GPU-activity ratios use the final BF16 kernel-union means, 332.886620 ms for prefill and 16.042514 ms for decode; these are distinct from the wall-clock reference means below.
Table~\ref{tab:table1-repeat-variability} reports sample standard deviations of the original GPU and quality measurements.

\runin{Phase wall-clock measurements.}
Phase wall-clock timing measures prefill and decode with the learned cache and host reconstruction path active.
It uses the manuscript's per-4,096-real-token prefill-cohort and batch-one per-decode-step reporting conventions.
The BF16 reference means are 414.11 ms/cohort and 18.099 ms/token.
The $\tau=.003$ cache gives 465.98 and 16.447 ms, respectively: a prefill ratio of $0.889\times$ and a decode ratio of $1.100\times$ relative to BF16.
The timing summary contains phase means; per-repeat wall-clock values and exact start/stop events are unavailable.

\begin{table}[!htbp]
\centering\footnotesize
\setlength{\tabcolsep}{2pt}\renewcommand{\arraystretch}{1.16}
\begin{tabular*}{\linewidth}{@{\extracolsep{\fill}}lrrrrr@{}}
\toprule
& \multicolumn{2}{c}{Prefill (ms/cohort)} & \multicolumn{2}{c}{Decode (ms/token)} & BOPs\\
\cmidrule(lr){2-3}\cmidrule(lr){4-5}
Method & GPU & Wall & GPU & Wall & BF16=1\\
\midrule
BF16 & 332.89 & 414.11 & 16.043 & 18.099 & 1.000\\
\quad + Cache ($\tau{=}.001$) & 340.95 & 456.14 & 14.417 & 17.390 & 0.970\\
\quad + Cache ($\tau{=}.003$) & 317.03 & 465.98 & 13.380 & 16.447 & 0.865\\
\midrule
GPTQ W4A16 & 346.82 & 435.39 & 9.158 & 11.187 & 1.018\\
\quad + Cache & 335.91 & 488.27 & 8.579 & 11.806 & 0.877\\
\midrule
SmoothQuant W8A8 & 274.58 & 396.64 & 10.791 & 13.059 & 0.354\\
\quad + Cache & 267.85 & 469.72 & 9.764 & 13.106 & 0.320\\

\bottomrule
\end{tabular*}
\caption{\textbf{GPU activity and wall-clock can move in different directions.}
Wall-clock includes the running cache path, whereas GPU activity counts only the language-model kernel union; BOPs are a theoretical arithmetic proxy rather than a latency measurement.
Rows and predictor budgets match Table~\ref{tab:model-results-submitted}.}
\label{tab:full-model-wall-gpu}
\end{table}

\runin{Incremental effect of caching.}
For the $\tau=.001$ and $.003$ BF16 caches, decode speedups relative to BF16 are $1.041\times$ and $1.100\times$.
Adding the $\tau=.003$ cache to GPTQ changes decode latency from 11.187 to 11.806 ms/token, a ratio of $0.948\times$ relative to GPTQ alone.
Adding it to SmoothQuant changes 13.059 to 13.106 ms/token, a ratio of $0.996\times$ relative to SmoothQuant alone.
Both quantized compositions have slightly higher decode latency than their corresponding quantized baselines.

For BF16 with $\tau=.003$, the supplied GPU-activity mean decreases by 2.663 ms/token in decode, while phase wall-clock decreases by 1.652 ms/token.
In prefill, GPU activity decreases by 15.86 ms/cohort while phase wall-clock increases by 51.87 ms/cohort.
Kernel activity and wall-clock time use separate measurement windows; an aligned full-model trace would be needed to attribute the prefill increase to individual dependencies. Appendix~\ref{app:runtime} gives this attribution with forced-miss controls and a per-stage breakdown.

\begin{table}[!htbp]
\centering\papertablestyle
\begin{tabular*}{\linewidth}{@{\extracolsep{\fill}}lrrrr@{}}
\toprule
Method & MME Acc. (\%) & MMStar Acc. (\%) & Prefill GPU ms & Decode GPU ms\\
\midrule
BF16 & $91.53 \pm 0.87$ & $71.60 \pm 1.20$ & $332.887 \pm 0.132$ & $16.043 \pm 0.002$\\
Ours (1 GiB/layer) & $91.53 \pm 0.87$ & $69.73 \pm 1.01$ & $340.952 \pm 0.031$ & $14.417 \pm 0.008$\\
Ours (4 GiB/layer) & $89.31 \pm 1.05$ & $70.67 \pm 1.15$ & $317.035 \pm 0.028$ & $13.380 \pm 0.035$\\
GPTQ W4A16 & $91.25 \pm 0.42$ & $71.47 \pm 1.01$ & $346.819 \pm 0.051$ & $9.158 \pm 0.002$\\
GPTQ + Ours & $89.31 \pm 1.34$ & $68.67 \pm 1.15$ & $335.910 \pm 0.068$ & $8.579 \pm 0.001$\\
SmoothQuant W8A8 & $92.64 \pm 0.24$ & $71.20 \pm 0.00$ & $274.576 \pm 0.017$ & $10.791 \pm 0.008$\\
SmoothQuant + Ours & $89.31 \pm 2.71$ & $69.60 \pm 1.06$ & $267.850 \pm 0.012$ & $9.764 \pm 0.026$\\
\bottomrule
\end{tabular*}
\caption{\textbf{GPU-activity variation is small across repeats, while task accuracy varies more for some operating points.}
Entries are mean $\pm$ sample standard deviation over three runs; prefill is per 4,096 real tokens and decode per batch-one token.
The 1 and 4 GiB/layer caches use $\tau=.001$ and $\tau=.003$, respectively.}
\label{tab:table1-repeat-variability}
\end{table}

The BOPs column in Table~\ref{tab:full-model-wall-gpu} reports a theoretical bit-operation cost proxy from independent untimed counting replays.
Each condition is normalized to the BF16 cost from the same sampling repeat, followed by the mean across three repeats.
One shared arithmetic cost model includes the Router, lookup and support checks, CPU hit reconstruction, miss MLP computation, attention, normalization, the LM head, and precision conversions.
For operand widths $b_a,b_w$, a MAC costs $b_a b_w+32$ bit operations; a multiplication costs $b_a b_w$, and a cast costs the sum of its input and output widths.
At width $b$, addition, comparison, shifts, bitwise operations, absolute value, and rounding each cost $b$; division costs $b^2$, reciprocal square root costs $2b^2$, and exponential, logarithmic, and trigonometric operations cost $8b^2$.
The complete-workload cost includes all prefill tokens, including the tail, and each counting replay's natural decode continuation.
The normalized means are 1.000 for BF16, 0.970 and 0.865 for the 1 and 4 GiB/layer caches, 1.018 for GPTQ, 0.877 for GPTQ plus cache, 0.354 for SmoothQuant, and 0.320 for SmoothQuant plus cache.
The GPTQ implementation uses packed INT4 multiplication for small batches and per-forward weight dequantization followed by BF16 GEMM for large prefill batches.
Stored weight precision therefore does not by itself determine arithmetic cost: dequantization can increase BOPs even when reduced weight traffic makes decode faster.

Task scores and request timings use each configuration's own autoregressive continuation until its stop event or the common cap.
BF16 output length is not imposed on other configurations.
Cap-limited answers remain in both evaluations, and their fraction accompanies the results.
Paired trajectories are used for output-fidelity diagnostics.
The model and cache are resident before timing; construction and updates are excluded.
Mean output length counts all generated non-padding tokens, including reasoning and terminating tokens when present.

Per-question records retain category and subcategory, answer, correctness, input/output lengths, and input identity.
The records also retain raw hit, query, and fallback-reason counts for each question and layer, separated by Vision/Other and prefill/decode.
Reweighting these frozen-model records can diagnose how a change in category mixture affects aggregate quality and reuse.

\subsection{Fixed-mask storage--coverage--quality sweep}
\label{app:budget-operating-points}

Figure~\ref{fig:budget-operating-points} compares $B\in\{1,2,4,8,16,32\}$ GiB/layer and $\tau\in\{.001,.002,.003\}$ on MME-Coarse and MMStar-Coarse.
Every configuration leaves layers $0,1,3,31$ uncached.
Each point represents a separately selected region--capacity policy; $B$ denotes its nominal construction ceiling.
Accuracy and hit rate are means over three sampling runs, with sample standard deviations shown by error bars.

\runin{Enabled-layer hit rates.}
The source summaries count attempts across all 32 layers, including the four layers with zero cache hits.
Multiplying the hit means and standard deviations by $32/28$ gives the enabled-layer rates used in Table~\ref{tab:model-results-submitted}.
For $B=4$ GiB and $\tau=.003$, the raw rates 24.2105\% and 21.0796\% become 27.6692\% and 24.0910\%.
The $B=1$, $\tau=.001$ and $B=4$, $\tau=.003$ points match the main-table quality and hit means to display precision.

\runin{Recorded quantities.}
The 18 configurations retain independent source identities.
The $\tau=.002$ series comes from the audited diagnostic evaluation.
The figure compares nominal budget, accuracy, and coverage; realized predictor payload and phase timing are available for the selected configurations in Table~\ref{tab:model-results-submitted}.

\subsection{Replacement fraction and runtime boundaries}
\label{app:runtime-boundaries}

Let $\mathrm{Hit}_\ell$ count supported predictions that replace MLP calls, and $N_\ell$ all layer-token queries, on a configuration's own generated trajectories.
For the Table~\ref{tab:model-results-submitted} hit rate, sums include both modalities and only the 28 cache-enabled layers.
The hit fraction is $\sum_{\ell\in\mathcal L_{\mathrm{cache}}}\mathrm{Hit}_\ell/\sum_{\ell\in\mathcal L_{\mathrm{cache}}}N_\ell$, where $\mathcal L_{\mathrm{cache}}$ is the enabled-layer set.
For whole-model accounting, all layers, including disabled layers, enter the denominator below.
If $\mathrm{FLOPs}_\ell$ is the dense MLP operation count per activation, the arithmetic-weighted replacement fraction is
\begin{equation}
 R_{\mathrm{MLP}}
 =\frac{\sum_\ell\mathrm{Hit}_\ell\,\mathrm{FLOPs}_\ell}{\sum_\ell N_\ell\,\mathrm{FLOPs}_\ell}.
 \label{eq:compute-removed}
\end{equation}
For equal-cost MLP layers, this equals the hit fraction when both quantities use the same layer set.
This ratio counts replaced dense-MLP arithmetic on each configuration's own trajectory; Router, reconstruction, and attention costs are accounted for separately.

The runtime keeps Router weights, prefix directories, and support metadata on the GPU, and block-128 INT8 predictor coefficients with their scales in CPU memory.
For hits, the GPU sends entry identifiers and selected coordinate values to the CPU, which reconstructs the output and returns it to the GPU.
Misses use a compacted batch for the original GPU MLP.
This division trades host reconstruction and transfer for reduced GPU MLP work.
The controlled implementation overlaps CPU reconstruction with GPU miss work. Its aligned traces appear below; Table~\ref{tab:model-results-submitted} reports the full-model phase timings.
For rank 4 and output dimension 4,096, one hit uses 16,384 multiply--accumulates and reads 20,800 bytes of INT8 vectors and FP16 scales, or about 20.3 KiB.
Repeated entry accesses can benefit from processor-cache residency; dispersed accesses into the host bank require fresh parameter reads.
Section~\ref{sec:runtime-performance} reports full-model GPU and phase wall-clock measurements alongside controlled execution.
Router training is specified in Appendix~\ref{efficient-implementation-of-the-append-one-teacher}.

The controlled test uses random BF16 weights and synthetic inputs for one SwiGLU layer, with input/intermediate dimensions $(2560,9216)$, $(4096,12288)$, and $(5120,17408)$ for the 4B, 9B, and 27B shapes.
The Router has hidden width 512 and 128 outputs; every hit reconstructs an output from an offset and four coordinate-weighted vectors.
Here $B$ counts activations in one layer call: $B=4096$ for prefill and $B=1$ for sequential decode.
A controlled fraction $h\in\{0,.1,.2,.3,.4,.5,.6\}$ takes the cache path.
For device $D$,
\begin{equation}
 S_D(B,h)=\frac{T^D_{\mathrm{MLP}}(B)}{T^D_{\mathrm{cache}}(B,h)},
 \label{eq:runtime-speedup}
\end{equation}
The denominator includes routing, lookup/support operations, miss execution, reconstruction, transfers or shared-memory handoff, output assembly, and final synchronization.
Timing starts with accelerator-ready inputs and resident weights; initialization, warmup, and graph capture are excluded.
The controlled test measures the execution cost of serving prescribed hits.
\label{app:synthetic-runtime}
\runin{Synthetic workload and implementations.}
Each process allocates one predictor bank of 4,294,963,200 bytes, with block-128 symmetric INT8 vectors, FP32 scales and accumulation, and BF16 outputs.
Eight random input tensors are reused with changing query salts and uniformly hashed predictor accesses.
The directory uses direct-index synthetic buckets with a randomized predictor permutation, a 127-sign hash, finite checks, and four-coordinate support checks.
This executes lookup and reconstruction work without representing a fitted tree or its natural hit rate.
Prefill rounds hit counts to whole rows and compacts the actual miss batch.
Decode realizes each hit fraction with a balanced 20-query sequence, completing each single-row call before submitting the next.
Backend-specific random generators use matching distributions, not bit-identical cross-platform tensors.

The A100-SXM4-40GB implementation uses native C++ scheduling, CUDA graphs for single-row control and dense MLP execution, and a mapped pinned packet for GPU-to-CPU identifiers and coordinates.
Dense baselines and misses use the same captured MLP graph and static-input copy.
Prefill reconstructs 256-row CPU chunks and queues their output transfers while subsequent chunks reconstruct and the GPU executes misses.
Both baseline and cache runs use the same eight GPU-local CPU cores and local first-touch allocation.
M5 Pro uses cached BF16 MPSGraph operations and shared Metal buffers, with native CPU reconstruction and no discrete payload copies.
The Mac is a normal desktop, so background load and thermal variation remain sources of variability.

\runin{Warm-cache measurements.}
All 84 original warm cache configurations (two platforms, three shapes, two phases, and seven hit rates) complete five timed blocks.
The 0--50\% sweep and the later 60\% extension each include fresh standalone baselines for every shape and phase.
Warmup determines repetition counts targeting 0.3 seconds per block, subject to backend caps; sequential decode uses multiples of 20 calls.
For Metal, each cache block has an adjacent same-input dense block, alternating before/after order.
For A100, each shape and phase uses its corresponding standalone dense baseline.
The dashed curves in Figure~\ref{fig:runtime} divide the minimum of five dense block-average latencies by the minimum of five cache block-average latencies, selecting the minima independently.
Metal uses the five adjacent baseline blocks for that hit rate; A100 uses its five standalone baseline blocks.
This best-observed statistic is neither mean performance nor the fastest individual query, and is shown without confidence bands or smoothing.
The 60\% points use the newly measured baselines, without pooling or selecting across runs.
Table~\ref{tab:synthetic-runtime-latencies} uses the same statistic at 50\% hit.

\runin{Cold-cache measurements.}
The new comparison measures all three MLP shapes and seven hit rates in three independent processes per setting.
Each process measures five rounds for both an original-MLP baseline and the complete cache path under each condition.
We take the minimum baseline latency and minimum cache-path latency independently within that process, divide the former by the latter, and report the median of the three process speedups.
Figure~\ref{fig:runtime} shows A100 prefill, A100 decode, and M5 Pro prefill in that order.
Its solid curves use cold queries only; the process minima and maxima are retained with the results, but are not plotted.
These ranges describe three-process variation, not confidence intervals.
For example, at 60\% hit, M5 Pro 27B prefill has median speedup $2.715\times$ and a process range of $1.806$--$2.897\times$.

For prefill, each round measures the first 4,096-token query after eviction.
For decode, a round averages 20 individually timed, strictly serial single-token requests, with eviction before every request.
The deterministic hit masks contain exactly 0, 2, 4, 6, 8, 10, or 12 hits, so intermediate decode hit rates do not rely on treating one query as a fractional hit.
Eviction, initialization, and probe work are outside query timing.
The next 20 queries without further eviction are recorded separately as recovery measurements and are not used for the cold curves.

A100 applies \texttt{CLFLUSH}/\texttt{MFENCE} to the approximately 4 GiB CPU predictor codes and scales; its paired control flushes equally sized unrelated RAM.
GPU allocations remain resident.
On M5 Pro, \texttt{sys\_dcache\_flush} did not pass the efficacy probe, so the accepted runs instead scan a 256 MiB buffer to create capacity eviction.
The paired control repeatedly reads 32 KiB with the same load count.
Every accepted Mac process passes a dependent pointer-chase eviction probe with a latency ratio above $1.15\times$, and predictor and eviction pages are locked in RAM.
This establishes eviction pressure, not invalidation of every predictor line.
The shared CPU/GPU cache hierarchy can also be disturbed, and equal load counts do not imply equal eviction and control durations.
Consequently, the Mac measurements do not isolate cache effects from scheduling or frequency changes and are not strictly equivalent to A100's selective CPU cache-line flushes.

All accepted records pass resident-page, zero-major-fault, and hit-count checks.
The delivered suite contains 39 process runs and 2,910 timing records, including both conditions and the separately recorded recovery queries.
A100 prefill was collected in earlier sessions, so cross-session drift is possible.
A100 decode advances its native random-address sequence: paired conditions match input slots and hit counts but not necessarily predictor addresses.
The new paired controls are retained separately from the original warm block-average measurements.
For A100 4B prefill at 60\% hit, the paired-control median speedup is $1.0005\times$, compared with $0.8590\times$ after predictor-cache flushing.
This control flushes unrelated RAM and is distinct from the $1.0586\times$ point in the original warm sweep.
Because the conditioning and timing protocols differ, the warm-to-cold gap in Figure~\ref{fig:runtime} cannot be attributed entirely to cache eviction.

\begin{table}[!htbp]
\centering\papertablestyle

\begin{tabular*}{\linewidth}{@{\extracolsep{\fill}}llrrrrrr@{}}
\toprule
& & \multicolumn{3}{c}{Prefill (ms/call)} & \multicolumn{3}{c}{Decode (ms/token)}\\
Hardware & Shape & Dense & Cache & Speedup & Dense & Cache & Speedup\\
\midrule
A100 & 4B & 2.5112 & 1.8764 & $1.338\times$ & 0.1364 & 0.1106 & $1.233\times$\\
A100 & 9B & 5.2424 & 3.1020 & $1.690\times$ & 0.2538 & 0.1727 & $1.470\times$\\
A100 & 27B & 8.9731 & 4.9979 & $1.795\times$ & 0.4225 & 0.2582 & $1.636\times$\\
M5 Pro & 4B & 24.4550 & 13.5462 & $1.805\times$ & 0.7464 & 0.5632 & $1.325\times$\\
M5 Pro & 9B & 53.4712 & 27.8814 & $1.918\times$ & 1.3849 & 0.8943 & $1.549\times$\\
M5 Pro & 27B & 107.7030 & 53.3207 & $2.020\times$ & 2.2558 & 1.3317 & $1.694\times$\\
\bottomrule
\end{tabular*}

\caption{\textbf{At 50\% prescribed hits, the warm cache path is faster than the dense MLP for every tested layer size and platform.}
The comparison includes routing, lookup, rank-4 CPU reconstruction, and GPU execution of misses.
Prefill uses 4,096 tokens per call and decode one token; reported latencies are the lowest of five block averages under the original warm-cache protocol.}
\label{tab:synthetic-runtime-latencies}
\end{table}

\begin{figure}[!htbp]
\centering
\includegraphics[width=\linewidth]{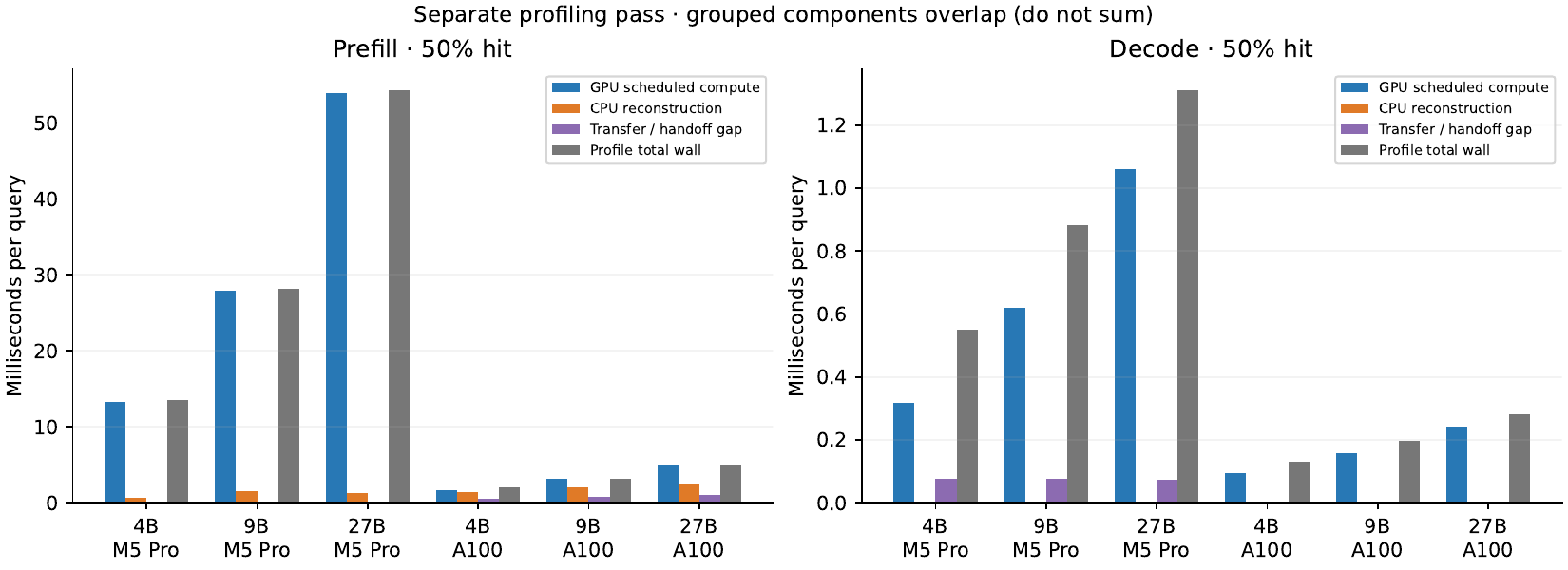}
\caption{\textbf{The cache-service bottleneck depends on platform and execution phase.}
At 50\% prescribed hits, a separate profiling pass reports GPU work, CPU reconstruction, handoff, and total latency for each synthetic layer shape.
Components overlap and should not be summed; M5 Pro uses shared buffers, whereas A100 transfers reconstructed outputs.}
\label{fig:synthetic-runtime-components}
\end{figure}

\runin{CPU, GPU, and handoff timing.}
Profiling uses a separate 20-query pass, rather than adding instrumentation to the speedup measurements.
Figure~\ref{fig:synthetic-runtime-components} separates CPU reconstruction, GPU work, and transfer or handoff time.
Components overlap and must not be summed to obtain total latency.
Metal GPU intervals include every command-buffer segment and may contain internal scheduling gaps; they are not SM-active counters.
Its handoff interval includes control-completion-to-CPU wake and post-dependency assembly scheduling gaps, while physical payload transfer time is zero.
Host waiting and aggregate worker thread CPU time are recorded separately from active elapsed reconstruction time.

\begin{figure}[!htbp]
\centering
\includegraphics[width=\linewidth]{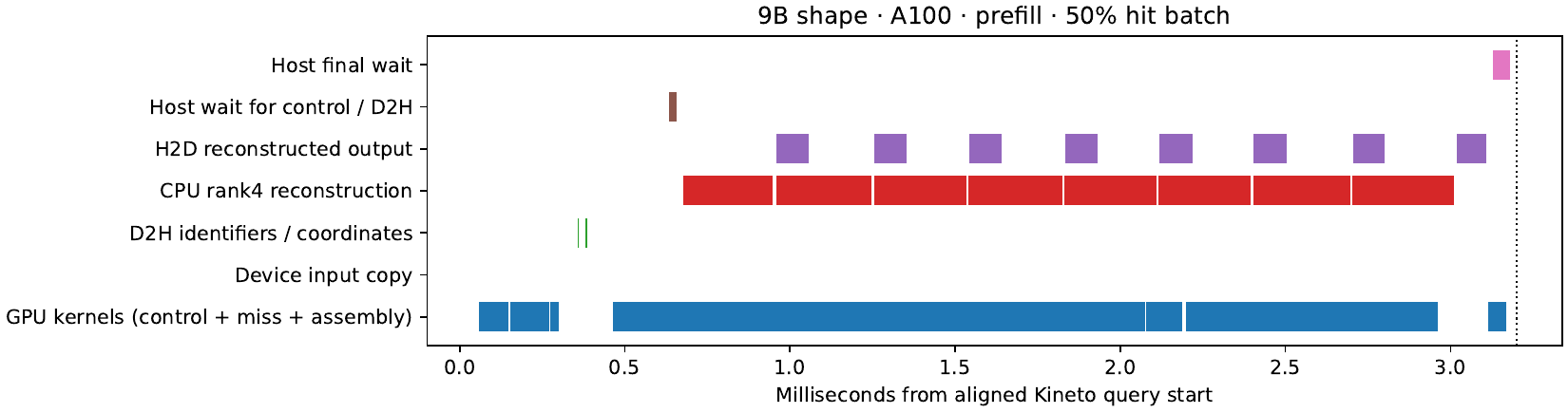}
\par\smallskip
\includegraphics[width=\linewidth]{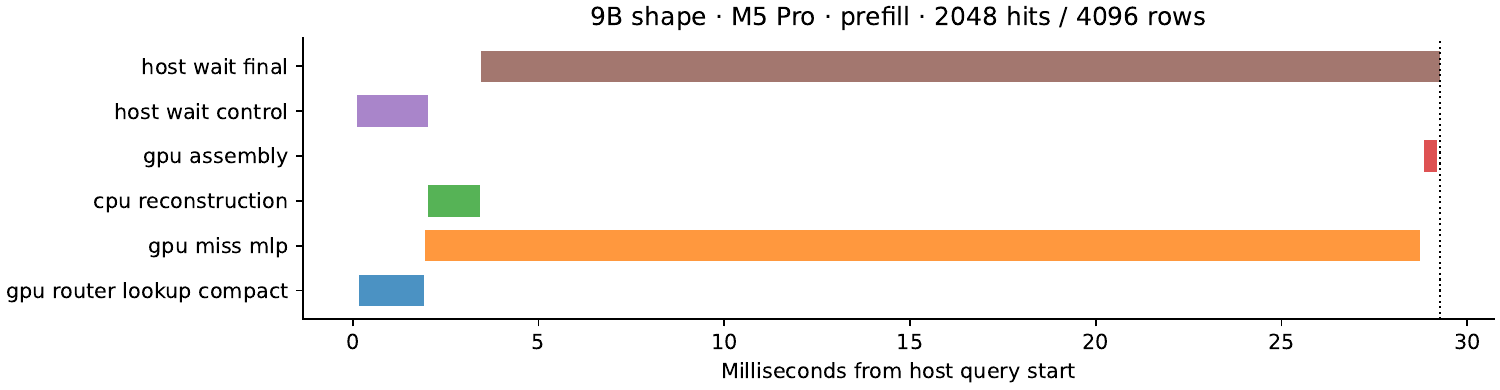}
\caption{\textbf{Prefill hides part of CPU reconstruction behind GPU execution of cache misses.}
Representative 9B, 4,096-token, 50\%-hit timelines show reconstruction overlapping miss computation on both platforms.
A100 transfers reconstructed chunks back to the GPU, while M5 Pro exposes them through shared buffers.}
\label{fig:synthetic-prefill-timelines}
\end{figure}

\begin{figure}[!htbp]
\centering
\includegraphics[width=\linewidth]{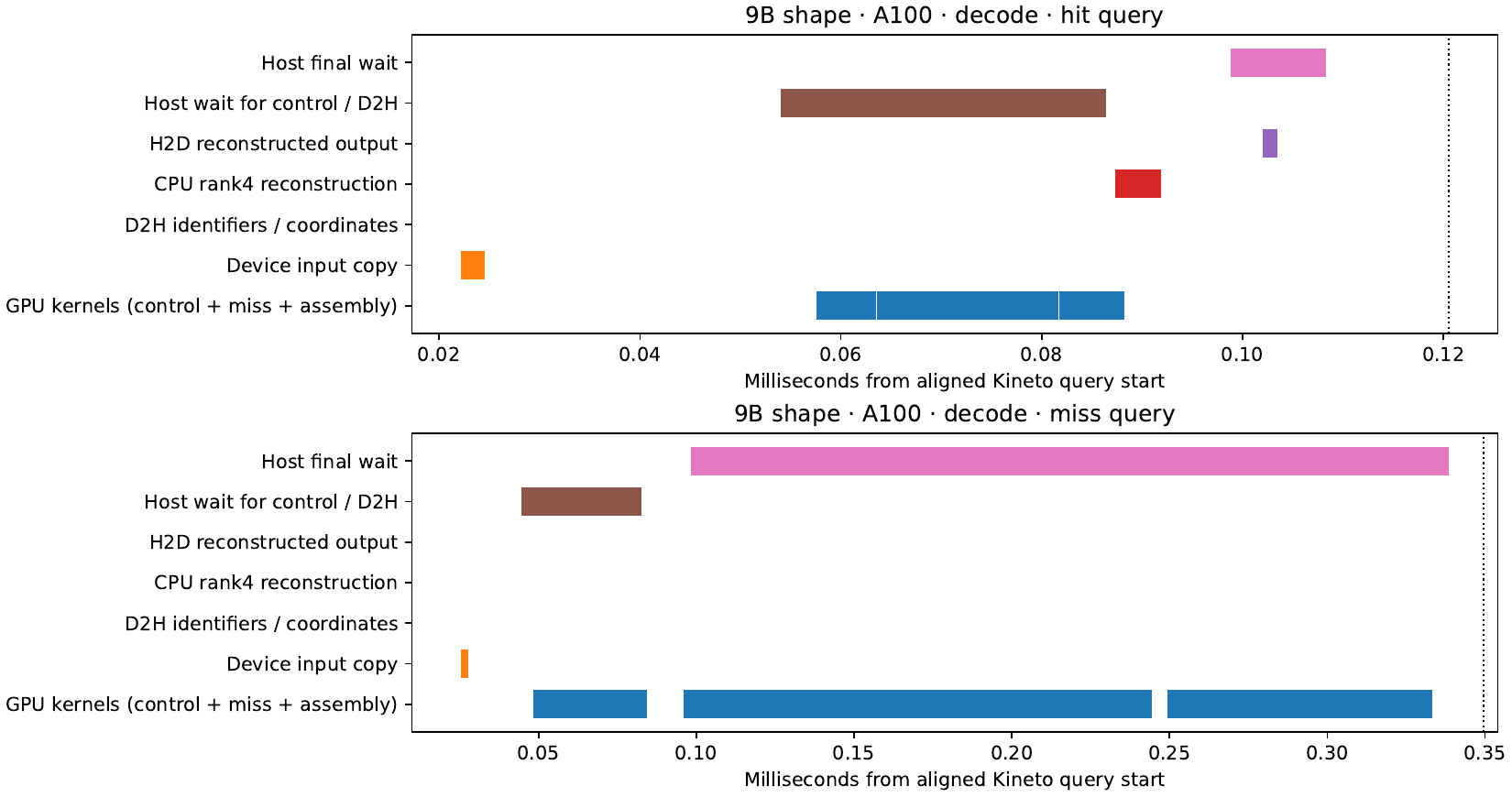}
\par\smallskip
\includegraphics[width=\linewidth]{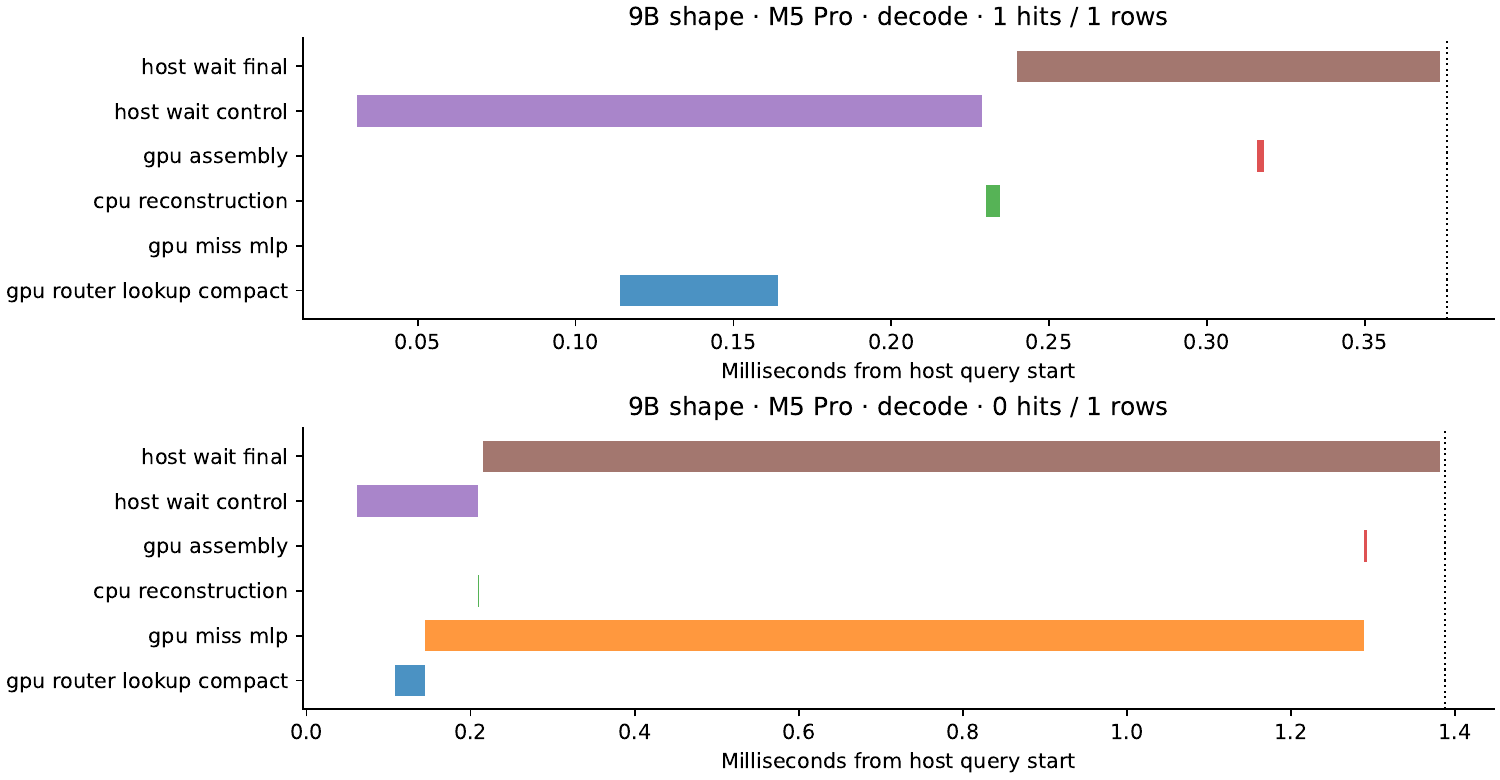}
\caption{\textbf{Decode follows different critical paths for cache hits and misses.}
Representative single-token 9B calls show hit queries reconstructing on the CPU and miss queries executing the GPU MLP.
A100 delivers hit metadata through a mapped host packet; M5 Pro uses shared buffers.}
\label{fig:synthetic-decode-timelines}
\end{figure}

The compact CUDA component records do not align device events with the host clock.
Separate aligned Kineto traces for the 9B shape establish actual CPU/GPU and CPU/transfer overlap.
At 50\% prefill hit, mean CPU reconstruction is 2.37 ms, GPU kernel time is 2.81 ms, and transfers take 0.79 ms, with 2.20 ms CPU/GPU and 0.70 ms CPU/transfer overlap.
The profiled total is 3.40 ms; the independent timing pass has a 3.19 ms block mean and a 3.10 ms block minimum.
Figures~\ref{fig:synthetic-prefill-timelines} and~\ref{fig:synthetic-decode-timelines} show representative execution timelines.
Figure~\ref{fig:runtime} (left) presents the same A100 prefill call as phase spans, grouping the initial metadata transfers and including internal kernel and reconstruction-chunk gaps; the detailed timeline below retains individual events.

For the A100 4B prefill extension at 60\% hit, all five uninstrumented cache blocks take 2.373--2.408 ms per call.
The separate 20-query profiling pass records mean CPU reconstruction of 1.802 ms, GPU miss computation of 1.081 ms, and summed host-to-device event duration of 0.653 ms.
These durations overlap and are not additive.
Device events place the end of the miss MLP before output assembly, while transfers of CPU-reconstructed chunks continue.
This is consistent with a host-path bottleneck, but does not isolate a unique cause of the slowdown or measure a scheduler that uses the remaining GPU capacity for other requests.

\clearpage

\subsection{Controlled construction and workload-shift comparisons}

The construction analyses hold original BF16 layer-16 inputs fixed during offline replay.
The shared data-size/storage figure reports the primary 240-question MME and 250-question MMStar subsets separately; the additional crossed-policy comparison in Appendix~\ref{app:crossed-policy-records} pools full MME and MMStar and crosses three partitions with three continuous-feature representations.
Both studies replay fixed native inputs at layer 16.
Within each fitting-data fraction, the storage comparison reuses the same Router and candidate fits and changes only policy selection at $\tau=0.003$.
The data-size experiment keeps the pretrained L16 Router and basis fixed and varies the tree-construction population.

The frozen-cache workload-shift comparison uses MMStar math and logical reasoning, with 250 questions per category.
It compares BF16, the same 1 and 4 GiB/layer cache configurations as Table~\ref{tab:model-results-submitted}, GPTQ W4A16, and SmoothQuant W8A8.
The cache configurations use construction error budgets 0.001 and 0.003, respectively, and disable caching at layers 0, 1, 3, and 31; the original MLP still executes at those layers.
The quantized baselines do not use the activation cache.

All five methods use the sampling settings above, with base seeds 11, 22, and 33 and stable SHA-256-derived per-question seeds.
The presence penalty applies only to generated tokens and is applied before temperature, top-$k$, and top-$p$ sampling.
Each repeat uses a fresh inference process and executes the vision tower, prefill, and generation independently for every question at batch size one.
The BF16 and cache runs generate directly with a 64-token cap.
The GPTQ and SmoothQuant runs generate up to 1,024 tokens and score the decoded first 64 generated token IDs, or the complete output if EOS occurs earlier.
Only the corresponding 64-token counter snapshots enter hit-rate accounting.
The same frozen multiple-choice parser extracts the answer option for all methods; unparsed answers count as incorrect, and no LLM judge is used.
Reported accuracy is the arithmetic mean and sample standard deviation across three complete runs.

\noindent\begin{minipage}[t]{0.49\linewidth}
\vspace{0pt}
\centering\papertablestyle
\begin{tabular*}{\linewidth}{@{\extracolsep{\fill}}lrr@{}}
\toprule
Cache & \shortstack{MMStar\\Math} & \shortstack{MMStar\\Logical}\\
\midrule
1 GiB/layer & $2.7834\pm0.0042$ & $4.1777\pm0.0062$\\
4 GiB/layer & $8.8034\pm0.0065$ & $14.2521\pm0.0033$\\
\bottomrule
\end{tabular*}
\captionof{table}{\textbf{The frozen cache retains measurable coverage on shifted MMStar Math and Logical workloads.}
Hit rate is mean $\pm$ sample standard deviation over three generation runs and is counted across the 28 cache-enabled layers.}
\label{tab:shift-hit-variability}
\end{minipage}\hfill
\begin{minipage}[t]{0.47\linewidth}
\vspace{0pt}
For each repeat, hit rate is the ratio of total hits to attempted MLP token--layer calls across the 28 cache-enabled layers, including Vision/Other and prefill/decode occurrences.
The original BF16/cache source summaries used all 32 layers; their hit means and standard deviations are converted once by $32/28$, since attempted counts are equal across layers and the four disabled layers have zero hits.
The quantized runs already use the 28-layer denominator and are not rescaled.
Table~\ref{tab:shift-hit-variability} reports mean hit rate and sample standard deviation; uncached BF16, GPTQ, and SmoothQuant have zero hits.
\end{minipage}

\runin{Construction-study configuration.}
\label{app:construction-study-config}
The construction-only storage-budget, tree-data-size, and partition comparisons target layer 16. The full-model fixed-mask sweep in Appendix~\ref{app:budget-operating-points} is a separate study.
Figure~\ref{fig:data-size-budget} crosses $0.01,0.1,1,10,100\%$ tree-fitting fractions with $1,4,16$ GiB ceilings at $\tau=0.003$.
The corresponding physical fitting-token counts are 13,060; 151,342; 1,438,921; 14,018,343; and 140,775,851, including Vision and Other with repeated visual tokens counted once.
The main text refers to these populations by their approximate 10K, 100K, 1M, 10M, and 100M scales; the logarithmic figure positions use actual counts.
Identical selected policies overlap in the figure, and lines connect point estimates.
Its 30 points use the same 490-question selection and native trajectories; no questions are removed between conditions.
At fixed fraction, candidate fits are shared across budgets; actual serialized predictor bytes remain distinct from each nominal ceiling.
The figure displays the same basic question types as Table~\ref{tab:model-results-submitted}.
The 100\% construction condition uses the complete Cauldron General release. Source-image overlap between the benchmark and calibration populations is unverified.

The same full-data L16 Router, spectral basis, predictor-range convention, predictor representation, rank choices, and policy-selection criteria are used for every fraction.
Each subset supplies the observations for all three tree-construction stages: counting, projected-output fitting, and full-output fitting; graph and Router training are not repeated.
All budgets share the same materialized policy at the first three fractions; 4 and 16 GiB also share a policy at 10\%.
Action memberships and predictor indices identify shared policies.
The plot places coincident points at the same coordinates and connects the measured values.
A price-grid audit found additional feasible policies, so the displayed curves describe the policies selected by the recorded sweep.

The 1/4/16 GiB labels denote nominal construction ceilings; point-level serialized payloads remain unreconciled.

\FloatBarrier
\Needspace{8\baselineskip}
\subsection{Predictor-range width sensitivity}
\label{app:support-adaptation}
\label{app:predictor-support-width}

A predictor's coordinate ranges control how far inference inputs can extend beyond its fitting observations.
For a selected coordinate with original fitting bounds $a_j,b_j$, width $\alpha$ defines
\[
c_j=\frac{a_j+b_j}{2},\qquad r_j=\frac{b_j-a_j}{2},\qquad
\widehat s_j\in[c_j-\alpha r_j,\ c_j+\alpha r_j].
\]
Every interval is computed from the original bounds.
The sweep changes only $\alpha$; tree topology, ranks, selected coordinates, fitted coefficients, and all other execution settings remain fixed.

\runin{Evaluation.}
The 1 and 4 GiB/layer caches use $\tau=.001$ and $\tau=.003$, with layers $0,1,3,31$ disabled.
Each setting covers 240 MME-Coarse questions and 250 questions from each of MMStar-Coarse, Fine, Math, and Logical.
The three generation runs use seeds 11, 22, and 33 and the sampling settings in Appendix~\ref{app:request-measurements}.
Accuracy and hit rate are reported as mean $\pm$ sample standard deviation.
Hit rate pools cache hits and attempted calls over the 28 enabled layers.

\providecommand{\supportcell}[4]{\shortstack{$#1\,{\pm}\,#2$\\[-1pt]$#3\,{\pm}\,#4$}}
\begin{table}[H]
\centering\papertablestyle
\begin{tabular*}{\linewidth}{@{\extracolsep{\fill}}lccccc@{}}
\toprule
Width & \shortstack{MME\\Coarse} & \shortstack{MMStar\\Coarse} & \shortstack{MMStar\\Fine} & \shortstack{MMStar\\Math} & \shortstack{MMStar\\Logical}\\
\midrule
0.7 & \supportcell{91.53}{1.05}{2.9408}{0.0004} & \supportcell{71.33}{1.01}{2.2580}{0.0002} & \supportcell{59.60}{1.83}{2.7645}{0.0012} & \supportcell{61.87}{0.23}{0.7145}{0.0012} & \supportcell{66.00}{1.44}{1.1677}{0.0003}\\[3pt]
0.8 & \supportcell{91.81}{0.24}{4.8064}{0.0011} & \supportcell{71.87}{0.61}{3.6841}{0.0011} & \supportcell{59.33}{2.01}{4.5317}{0.0012} & \supportcell{62.40}{1.60}{1.1068}{0.0025} & \supportcell{66.00}{1.06}{1.8623}{0.0009}\\[3pt]
0.9 & \supportcell{91.11}{0.87}{6.6194}{0.0010} & \supportcell{71.33}{0.46}{5.2404}{0.0026} & \supportcell{60.27}{2.54}{6.4265}{0.0013} & \supportcell{65.33}{0.83}{1.6226}{0.0027} & \supportcell{64.53}{1.15}{2.6793}{0.0029}\\[3pt]
1.0 & \supportcell{90.69}{1.46}{7.8739}{0.0021} & \supportcell{70.00}{1.06}{6.5897}{0.0023} & \supportcell{59.60}{2.12}{7.9401}{0.0007} & \supportcell{63.87}{1.40}{2.2268}{0.0019} & \supportcell{62.93}{0.83}{3.5593}{0.0042}\\[3pt]
1.1 & \supportcell{90.00}{0.42}{8.2202}{0.0019} & \supportcell{70.53}{0.61}{7.0073}{0.0033} & \supportcell{60.40}{1.74}{8.3732}{0.0011} & \supportcell{64.80}{0.80}{2.4844}{0.0047} & \supportcell{65.47}{1.97}{3.8789}{0.0029}\\[3pt]
1.2 & \supportcell{90.69}{1.27}{8.4086}{0.0014} & \supportcell{70.13}{1.01}{7.2822}{0.0026} & \supportcell{61.07}{2.66}{8.6088}{0.0017} & \supportcell{64.13}{0.61}{2.6884}{0.0052} & \supportcell{63.33}{1.51}{4.0917}{0.0018}\\[3pt]
1.25 & \supportcell{91.53}{0.87}{8.4843}{0.0027} & \supportcell{69.73}{1.01}{7.3945}{0.0021} & \supportcell{59.33}{1.67}{8.7148}{0.0023} & \supportcell{63.20}{1.06}{2.7834}{0.0042} & \supportcell{63.47}{1.67}{4.1777}{0.0062}\\[3pt]
1.3 & \supportcell{91.39}{1.27}{8.5473}{0.0035} & \supportcell{70.27}{1.01}{7.4837}{0.0050} & \supportcell{58.80}{1.74}{8.8019}{0.0025} & \supportcell{62.40}{0.69}{2.8612}{0.0052} & \supportcell{63.20}{1.06}{4.2545}{0.0077}\\[3pt]
1.4 & \supportcell{91.39}{1.68}{8.6737}{0.0014} & \supportcell{69.07}{1.22}{7.6252}{0.0014} & \supportcell{59.20}{0.40}{8.9480}{0.0006} & \supportcell{60.80}{1.83}{2.9839}{0.0037} & \supportcell{62.80}{1.06}{4.3963}{0.0042}\\[3pt]
1.5 & \supportcell{90.69}{1.97}{8.7554}{0.0032} & \supportcell{69.33}{0.61}{7.7174}{0.0013} & \supportcell{57.60}{1.44}{9.0542}{0.0012} & \supportcell{59.33}{2.41}{3.1026}{0.0037} & \supportcell{61.73}{1.97}{4.5043}{0.0027}\\[3pt]
\bottomrule
\end{tabular*}
\caption{\textbf{Changing predictor-support width substantially changes coverage, with accuracy effects varying by workload.}
For the 1 GiB/layer, $\tau=.001$ cache, each cell reports accuracy (top) and hit rate (bottom), mean $\pm$ sample standard deviation over three runs.}
\label{tab:support-width-1gib}
\end{table}

\begin{table}[H]
\centering\papertablestyle
\begin{tabular*}{\linewidth}{@{\extracolsep{\fill}}lccccc@{}}
\toprule
Width & \shortstack{MME\\Coarse} & \shortstack{MMStar\\Coarse} & \shortstack{MMStar\\Fine} & \shortstack{MMStar\\Math} & \shortstack{MMStar\\Logical}\\
\midrule
0.7 & \supportcell{90.56}{1.05}{8.0295}{0.0012} & \supportcell{70.00}{0.00}{6.5023}{0.0005} & \supportcell{58.27}{2.41}{7.3726}{0.0008} & \supportcell{61.47}{1.29}{2.1829}{0.0008} & \supportcell{62.40}{1.60}{3.6175}{0.0013}\\[3pt]
0.8 & \supportcell{90.28}{0.96}{13.8692}{0.0018} & \supportcell{71.87}{0.83}{11.0724}{0.0009} & \supportcell{55.73}{2.20}{12.7436}{0.0054} & \supportcell{59.87}{1.80}{3.3961}{0.0025} & \supportcell{62.00}{1.06}{5.9157}{0.0020}\\[3pt]
0.9 & \supportcell{89.03}{1.68}{20.2622}{0.0012} & \supportcell{70.93}{0.92}{16.4431}{0.0010} & \supportcell{55.73}{2.05}{18.8057}{0.0127} & \supportcell{61.33}{1.62}{5.0472}{0.0036} & \supportcell{60.40}{1.74}{8.8763}{0.0080}\\[3pt]
1.0 & \supportcell{89.31}{1.68}{25.9907}{0.0032} & \supportcell{69.20}{1.39}{21.7801}{0.0013} & \supportcell{54.93}{3.33}{24.6223}{0.0011} & \supportcell{60.67}{1.29}{7.1174}{0.0069} & \supportcell{60.00}{1.06}{12.1938}{0.0072}\\[3pt]
1.1 & \supportcell{88.75}{1.25}{27.0194}{0.0019} & \supportcell{68.53}{1.62}{23.1345}{0.0019} & \supportcell{53.87}{2.72}{25.9585}{0.0103} & \supportcell{59.07}{1.29}{7.9028}{0.0020} & \supportcell{57.73}{2.01}{13.2705}{0.0172}\\[3pt]
1.2 & \supportcell{89.17}{1.67}{27.5114}{0.0018} & \supportcell{68.80}{1.83}{23.8454}{0.0184} & \supportcell{52.93}{1.29}{26.7168}{0.0317} & \supportcell{57.33}{1.01}{8.5500}{0.0055} & \supportcell{59.60}{0.00}{13.9622}{0.0193}\\[3pt]
1.25 & \supportcell{89.31}{1.05}{27.6692}{0.0005} & \supportcell{70.67}{1.15}{24.0910}{0.0232} & \supportcell{55.20}{1.74}{26.9726}{0.0358} & \supportcell{55.47}{2.84}{8.8034}{0.0065} & \supportcell{57.07}{0.61}{14.2521}{0.0033}\\[3pt]
1.3 & \supportcell{89.72}{0.64}{27.7962}{0.0018} & \supportcell{69.60}{1.39}{24.3277}{0.0132} & \supportcell{54.93}{2.05}{27.1733}{0.0327} & \supportcell{54.93}{1.89}{9.0270}{0.0049} & \supportcell{56.67}{0.46}{14.4665}{0.0187}\\[3pt]
1.4 & \supportcell{89.58}{1.67}{27.9888}{0.0007} & \supportcell{69.60}{1.83}{24.6432}{0.0144} & \supportcell{55.60}{1.06}{27.4912}{0.0110} & \supportcell{51.60}{2.12}{9.4380}{0.0080} & \supportcell{55.87}{2.05}{14.8496}{0.0089}\\[3pt]
1.5 & \supportcell{88.19}{1.27}{28.1279}{0.0008} & \supportcell{70.80}{0.69}{24.8954}{0.0138} & \supportcell{52.67}{3.49}{27.6771}{0.0289} & \supportcell{49.87}{1.97}{9.8038}{0.0043} & \supportcell{53.47}{2.41}{15.1071}{0.0114}\\[3pt]
\bottomrule
\end{tabular*}
\caption{\textbf{Changing predictor-support width substantially changes coverage, with accuracy effects varying by workload.}
For the 4 GiB/layer, $\tau=.003$ cache, each cell reports accuracy (top) and hit rate (bottom), mean $\pm$ sample standard deviation over three runs.}
\label{tab:support-width}
\end{table}

\runin{Width changes the accuracy--coverage trade-off.}
At 4 GiB/layer, reducing width from 1.5 to 0.7 raises Math accuracy from 49.87\% to 61.47\% and Logical accuracy from 53.47\% to 62.40\%.
Their hit rates fall from 9.80\% to 2.18\% and from 15.11\% to 3.62\%, respectively.
The best width varies by workload: at 1 GiB/layer, Math accuracy is 65.33\% at width 0.9 and 61.87\% at width 0.7.

\FloatBarrier
\Needspace{8\baselineskip}
\section{Coordinate Extension under Workload Shift}
\label{app:prefix-maintenance}

This appendix reports coordinate reconstruction and incremental cache coverage for the extension in Section~\ref{sec:workload-shift}.
We first measure how many complementary coordinates reconstruct an updated teacher while retaining the original coordinates, then measure the additional coverage provided by a supplemental tree.
The measurements use frozen layer-16 coordinates.

\subsection{Teachers and workload populations}

The experiment uses frozen Qwen3.5-9B Layer 16, with independent Other and Vision graphs.
Alignment, residual-basis fitting, and dimension selection are performed independently for the two groups.
Each original graph has one million basis inputs and 127 nontrivial coordinates.
Updated graphs augment that basis with MMStar Coarse, Math, or a count-matched Math subset.
Coarse adds 15,665 Other and 42,517 Vision physical rows.
The matched Math subset adds 15,693 and 42,722 rows, respectively; selection preserves complete question or image-component groups, so small count differences remain.
The matched subset approximately equalizes the number of added graph nodes.
Full Math adds 29,837 Other and 73,073 Vision rows and is treated separately as a workload-size stress test.

A separate alignment population comes from the frozen Cauldron 10\% cache: 29,837 Other and 73,073 Vision rows with no exact activation overlap with the old basis.
Both teachers supply append-one coordinates on these same alignment inputs.
No MMStar row is used to fit the alignment.
Coordinates use fixed, teacher-specific inverse-standard-deviation scales without centering.

For the MMStar diagnostic, the old teacher supplies append-one coordinates and the updated teacher supplies direct graph coordinates.
Rows are assigned by source-image identity to residual-basis fitting, dimension selection, and audit groups with target proportions 40\%, 30\%, and 30\%.
The updated graph includes the workload rows from all three groups; the group separation holds out residual-basis fitting and dimension selection, not graph construction.

\subsection{Linear reconstruction and residual coordinates}

Let $\mathbf X_{\mathrm{cal}},\mathbf Y_{\mathrm{cal}}\in\mathbb R^{n\times127}$ contain the scaled old and updated coordinates on the alignment population.
We fit
\begin{equation}
 \mathbf R^\star=\operatorname*{arg\,min}_{\mathbf R}
 \|\mathbf X_{\mathrm{cal}}\mathbf R-\mathbf Y_{\mathrm{cal}}\|_F^2.
 \label{eq:live-linear-alignment}
\end{equation}
The map is an unconstrained linear least-squares fit with zero intercept.
Its residual is the updated-coordinate component left unexplained by the old coordinates.

On the workload inputs, write $\mathbf X$ for the old coordinates and $\mathbf Y$ for the direct updated coordinates.
Their residual is $\mathbf E=\mathbf Y-\mathbf X\mathbf R^\star$.
We fit its SVD on the fitting subset,
\begin{equation}
 \mathbf E_{\mathrm{fit}}=\mathbf U\boldsymbol\Sigma\mathbf V^\top.
\end{equation}
Let $\mathbf V_r$ contain the first $r$ right singular vectors.
The added coordinates and reconstructed updated representation are
\begin{equation}
 \mathbf C_r=\mathbf E\mathbf V_r,\qquad
 \widehat{\mathbf Y}_r=\mathbf X\mathbf R^\star+\mathbf C_r\mathbf V_r^\top.
 \label{eq:live-coordinates}
\end{equation}
An augmented representation retains the old coordinates and appends $\mathbf C_r$.
The original cache keeps its coordinate convention.
Each residual direction can combine several updated coordinates.

Here $\mathbf C_r$ is computed from frozen teacher coordinates.
The supplemental-tree diagnostic below also uses these frozen coordinates; the original Router remains unchanged and no new Router is trained.

\subsection{Dimension selection and held-out reconstruction}

For subset $T$, aggregate reconstruction NMSE is
\begin{equation}
 e_{\mathrm{agg}}(r;T)=
 \frac{\|\mathbf Y_T-\widehat{\mathbf Y}_{r,T}\|_F^2}
      {\|\mathbf Y_T\|_F^2}.
 \label{eq:live-coordinate-error}
\end{equation}
We also report the maximum coordinate-wise NMSE,
\begin{equation}
 e_{\max}(r;T)=\max_j
 \frac{\|(\mathbf Y_T-\widehat{\mathbf Y}_{r,T})_{:,j}\|_2^2}
      {\|\mathbf Y_{T,:,j}\|_2^2}.
\end{equation}
Both metrics are ratios of squared energies, not ratios of Euclidean norms.
For each modality and threshold, the smallest dimension meeting the selection criterion is frozen and evaluated on the audit groups.
The error criterion is applied separately to Other and Vision.

\begin{table}[!htbp]
\centering\small
\begin{tabular}{lrrrr}
\toprule
 & \multicolumn{2}{c}{Coarse} & \multicolumn{2}{c}{Count-matched Math}\\
\cmidrule(lr){2-3}\cmidrule(lr){4-5}
Criterion & Other & Vision & Other & Vision\\
\midrule
Aggregate 10\% & 1 & 0 & 0 & 1\\
Aggregate 5\% & 1 & 0 & 1 & 2\\
Aggregate 1\% & 4 & 0 & 3 & 5\\
Aggregate 0.1\% & 12 & 4 & 13 & 20\\
Maximum coordinate 1\% & 13 & 5 & 12 & 17\\
\bottomrule
\end{tabular}
\caption{\textbf{Compact residual extensions suffice at loose reconstruction tolerances, while stricter criteria require more dimensions.}
Entries give the selected residual dimension for each workload and modality; every displayed configuration meets its frozen audit threshold.}
\label{tab:residual-coordinate-counts}
\end{table}

At aggregate 1\%, audit NMSE is 0.610\% and 0.904\% for Coarse Other and Vision, versus 0.900\% and 0.932\% for matched Math.
Without added coordinates, the corresponding errors are 21.626\%, 0.904\%, 5.977\%, and 26.395\%.
The additional demand for Math at stricter criteria is concentrated in Vision.
At the looser 10\% criterion, each workload needs only one added coordinate across the two modalities.
The added dimension count therefore depends on both workload and reconstruction tolerance.

\subsection{Larger-workload stress test}

Full Math is not count-matched to Coarse and cannot isolate a workload-type effect.
Its Vision residual directions fit the selection groups much better than the audit groups.
Table~\ref{tab:residual-full-math} reports the frozen selection choices and their audit errors.

\begin{table}[!htbp]
\centering\small
\begin{tabular}{rrrr}
\toprule
Aggregate target & Selected dimensions & Audit NMSE (\%) & Audit-curve minimum\\
\midrule
10\% & 3 & 52.823 & 89\\
5\% & 4 & 50.870 & 101\\
1\% & 8 & 47.336 & 110\\
0.1\% & 25 & 43.499 & 118\\
\bottomrule
\end{tabular}
\caption{\textbf{The compact residual extension selected on Full-Math Vision does not generalize to the audit set.}
Selected dimensions satisfy the fitting criterion but retain large audit NMSE; the last column shows the post-hoc audit-curve minimum only to diagnose this gap.}
\label{tab:residual-full-math}
\end{table}

None of these selected Vision extensions meets its target on audit.
For example, eight dimensions satisfy the 1\% selection criterion but yield 47.336\% audit NMSE.
The larger workload therefore does not support the same compact-extension conclusion as the count-matched comparison.

\subsection{Incremental coverage with the original cache retained}
\label{app:incremental-cache-coverage}

We evaluate the frozen Qwen3.5-9B layer-16 Cauldron cache together with the count-matched Math supplemental tree.
This diagnostic uses Other tokens: 10,941 for supplemental-tree construction and 4,752 from 41 source-image groups for audit.
Audit groups are excluded from residual-coordinate selection and supplemental-tree search and fitting.
As in the reconstruction study, the updated teacher graph includes the workload population; this holdout applies to coordinate selection and tree construction.
Both trees are replayed on exactly the same audit token identities.

The original cache retains its 4 GiB policy, construction-error budget of 0.003, Router, 128-bit prefix paths, predictor-support width of 1.25, and INT8 payload.
The supplemental tree uses the linearly aligned original 127 coordinates plus 3 residual coordinates selected at the 1\% reconstruction target.
It is built on the construction population, with a nominal 0.1 GiB ceiling and construction-error budget of 0.003.
The frozen supplemental artifact has 23 nodes, 411,840 bytes of CPU predictor payload, and 8,524 bytes of GPU metadata; these artifact totals include both modalities, while the audit below evaluates Other tokens only.
Its predictors use block-128 symmetric INT8 vectors and stored FP16 scales.
The original cache is queried first; only a miss permits using a supplemental-tree prediction.
Each tree applies its own path, predictor-range, and finite-value checks.
The original prediction is retained when both trees hit.

Table~\ref{tab:incremental-cache-coverage} reports the resulting union.
Of the supplemental tree's 199 hits, 174 are original-cache misses and 25 overlap existing hits.
The union therefore serves 555 rather than 381 tokens: coverage increases by 3.6616 percentage points, or 45.67\% relative to the original hit count.
The 174 newly covered tokens account for 87.44\% of supplemental hits.

\begin{table}[!htbp]
\centering\footnotesize
\setlength{\tabcolsep}{4pt}
\begin{tabular}{lrrrr}
\toprule
 & Tokens & Hit (\%) & Overall NMSE & Served NMSE\\
\midrule
Original cache & 381 & 8.0177 & 0.00818419 & 0.102077\\
Supplement alone & 199 & 4.1877 & 0.0000840203 & 0.00200635\\
Overlap & 25 & 0.5261 & -- & --\\
New hits & 174 & 3.6616 & -- & 0.00171140\\
Merged, original first & 555 & 11.6793 & 0.00824685 & 0.0706109\\
\bottomrule
\end{tabular}
\caption{\textbf{A supplemental tree adds coverage without modifying the original cache.}
On 4,752 layer-16 MMStar Math Other-token audit inputs, querying the original cache first and the supplement only on misses raises coverage from 8.02\% to 11.68\%.
Overall NMSE includes zero-error fallback; served NMSE averages only the indicated hit population.}
\label{tab:incremental-cache-coverage}
\end{table}

Residual NMSE normalizes each squared prediction error by $\|\mathbf r_{\mathrm{pre}}+\mathbf y_{\mathrm{MLP}}\|_2^2$.
The newly covered tokens have mean residual NMSE 0.00171140.
Merged overall NMSE rises slightly because new predictions replace zero-error fallback; original predictions remain unchanged, including on overlapping hits.
On the shifted audit population, the original cache's overall residual NMSE is 0.00818.

A separate coordinate ablation rebuilds both comparison trees on Math: aligned original coordinates yield 179 audit hits, versus 199 with the residual coordinates.
That 20-hit difference measures the coordinate ablation; the 174-hit increment above measures coverage added to the original Cauldron cache.

\FloatBarrier
\Needspace{8\baselineskip}
\section{Component Algorithms}
\label{app:algorithms}

The following algorithms expand Algorithm~\ref{alg:mlp-cache}.
For one frozen MLP $f$, calibration pairs are $\mathcal D=\{(\mathbf x_i,\mathbf y_i)\}_{i=1}^{N}$ with $\mathbf y_i=f(\mathbf x_i)$.
$B$ and $\tau$ denote predictor-memory and whole-layer error budgets.
As in Section~\ref{sec:mlp-cache}, $T$ is the candidate prefix tree, node $v$ identifies region $R_v$, rank $r$ counts selected Router coordinates, and $\mathcal P$ is a set of retained $(v,r)$ pairs.
Replay also supplies the workload weights and pre-MLP residuals used by Equation~\eqref{eq:fit}; these are omitted from procedure arguments.
Each retained $(v,r)$ is bound to its fitted coordinate indices, coefficients, and support ranges; passing $\mathcal P$ to a serving procedure includes access to these records.

\begin{algorithm}[H]
\caption{MLP Cache}
\label{alg:mlp-cache}
\small
\begin{algorithmic}[1]
\Require Calibration data $\{(\mathbf x_i,f(\mathbf x_i))\}_{i=1}^{N}$
\Require Frozen MLP $f$; storage $B$; error budget $\tau$
\Statex \textbf{Offline calibration} \Comment{Sections~\ref{sec:spectral-proposals} and~\ref{sec:joint-selection}}
\State $(\mathrm{Router},T)\gets\Call{BuildRegions}{\{\mathbf x_i\}}$
\For{region $R_v$ at $v\in T$ and eligible rank $r$}
  \State $g_{v,r}\gets\Call{Fit}{\{(\mathbf x_i,f(\mathbf x_i))\}_{\mathbf x_i\in R_v},r}$
\EndFor
\State $\mathcal P\gets\Call{TreeDP}{T,\{g_{v,r}\},B,\tau}$
\Statex \textbf{Online inference for input $\mathbf x$} \Comment{Section~\ref{sec:online-execution}}
\State $(\widehat{\mathbf s},\widehat q)\gets\mathrm{Router}(\mathbf x)$
\State $(v,r)\gets\Call{PrefixLookup}{\mathcal P,\pi_{d_s}(\mathbf x)}$
\If{no entry or either support check fails}
  \State \Return $f(\mathbf x)$ \Comment{Cache miss}
\EndIf
\State \Return $g_{v,r}(\mathbf x)$ \Comment{Cache hit}
\end{algorithmic}
\end{algorithm}

\subsection{Graph-spectral regions and Router training}

$\mathcal X$ is the anchor-candidate population; $\mathcal X_{\mathrm{train}}$ and $\mathcal X_{\mathrm{val}}$ contain the designated Router training and validation inputs, and $\mathcal X_{\mathrm{tree}}$ supplies the tree-fitting inputs.
\textsc{AppendOne} is the fixed-base extension in Appendix~\ref{efficient-implementation-of-the-append-one-teacher}.
Its internal state retains $p=255$ eigenvectors $\mathbf U_p$ and eigenvalues $\boldsymbol\Lambda_p$, including the trivial mode at column zero; only the $d_s=127$ nontrivial coordinates are Router targets.

\begin{algorithm}[H]
\caption{Graph-spectral regions and Router}
\label{alg:regions-router}
\small
\begin{algorithmic}[1]
\Require Input sets $\mathcal X,\mathcal X_{\mathrm{train}},\mathcal X_{\mathrm{val}},\mathcal X_{\mathrm{tree}}$; $n_a=10^6$ anchors; $d_s=127$ coordinates
\Procedure{BuildRegions}{$\mathcal X,\mathcal X_{\mathrm{train}},\mathcal X_{\mathrm{val}},\mathcal X_{\mathrm{tree}}$}
  \State $\mathcal A=\{\mathbf a_i\}_{i=1}^{n_a}\gets\Call{FPS}{\mathcal X,n_a}$ \Comment{Calibration anchors}
  \State Choose $\sigma$ so that the mean $k(\mathbf a_i,\mathbf a_j)$ is $0.8$
  \State $A_{ij}\gets k(\mathbf a_i,\mathbf a_j)$; $D_{ii}\gets\sum_j A_{ij}$ \Comment{Affinity and degree}
  \State $(\mathbf U_p,\boldsymbol\Lambda_p)\gets\Call{Eigenpairs}{\mathbf D^{-1/2}\mathbf A\mathbf D^{-1/2},p}$ \Comment{Internal extension subspace}
  \State $\mathbf U\gets(\mathbf U_p)_{:,1:d_s}$ \Comment{Nontrivial Router targets}
  \State $\mathcal G\gets(\mathcal A,\sigma,\mathbf A,\mathbf D,\mathbf U,\mathbf U_p,\boldsymbol\Lambda_p)$ \Comment{Frozen teacher state}
  \For{$\mathbf x\in\mathcal X_{\mathrm{train}}\cup\mathcal X_{\mathrm{val}}$}
    \State $\mathbf s^\star(\mathbf x)\gets\mathbf U_{i,:}$ if $\mathbf x=\mathbf a_i$, else $\Call{AppendOne}{\mathbf x,\mathcal G}$
  \EndFor
  \State $\mathrm{Router}\gets\Call{Train}{\mathcal X_{\mathrm{train}},\{\mathbf s^\star\}}$ \Comment{Predict shared coordinates}
  \State $T\gets\Call{PrefixTree}{\{(\ind[\widehat s_j(\mathbf x)\geq0])_{j=1}^{d_s}:\mathbf x\in\mathcal X_{\mathrm{tree}}\}}$
  \State \Return $(\mathrm{Router},T,\mathcal G)$
\EndProcedure
\end{algorithmic}
\end{algorithm}

The graph is built independently for each layer and modality. The multimodal implementation prepends the known modality bit to each sign address.
\textsc{AppendOne} uses the retained extension subspace and returns $d_s$ aligned nontrivial coordinates.
Non-anchor inputs receive independent extension targets; they do not change one another's graph.

\subsection{Budgeted region and predictor selection}

$\mathcal B$ is the set of budget pairs $(B,\tau)$ to materialize; $C_{\mathrm{mom}}$ is the measured moment-memory capacity.
$n_v$ counts eligible physical observations at node $v$.
$\mathbf M_v^{(d)}$ denotes fitting moments for $d$ output coordinates, and $N_1,N_2$ denote admitted nodes and selected node--rank pairs.
The fitting and replay operations follow Appendix~\ref{app:tree-construction}.

\begin{algorithm}[H]
\caption{Three-pass cache construction}
\label{alg:budgeted-cache}
\small
\begin{algorithmic}[1]
\Require Calibration replay $\mathcal D$; frozen $\mathrm{Router}$ and tree $T$; budgets $\mathcal B$; capacity $C_{\mathrm{mom}}$
\Procedure{ConstructCache}{$\mathcal D,\mathrm{Router},T,\mathcal B$}
  \State $(\{n_v\},W_{\mathrm{cal}})\gets\Call{CountReplay}{\mathcal D,\mathrm{Router},T}$ \Comment{Pass 1: counts and total call weight}
  \State $N_1\gets\Call{AdmitNodes}{T,\{n_v\},C_{\mathrm{mom}}}$ \Comment{Capacity-derived candidate set}
  \State $\{\mathbf M_v^{(128)}\}\gets\Call{MomentReplay}{\mathcal D,N_1,128}$ \Comment{Pass 2: projected-output moments}
  \For{$v\in N_1$ and $r\in\{2,4,8,16,32\}$ with $n_v\geq4r$}
    \State $g_{v,r}^{(128)}\gets\Call{NestedOMPFit}{\mathbf M_v^{(128)},r}$
    \State Record $\mathrm{Hit}(v,r)$, $\mathrm{Error}(v,r)$, and $\mathrm{Memory}(v,r)$
  \EndFor
  \State Discard candidates that fail the configured fitting-error filter
  \For{$(B,\tau)\in\mathcal B$}
    \State $\mathcal F\gets\Call{PriceSweepDP}{T,\{g_{v,r}^{(128)}\},B,\tau}$ \Comment{Feasible candidate policies $\mathcal Q$}
    \State $\mathcal P_{B,\tau}\gets\operatorname*{arg\,max}_{\mathcal Q\in\mathcal F}\mathrm{Hit}(\mathcal Q)$
  \EndFor
  \State $N_2\gets\bigcup_{(B,\tau)\in\mathcal B}\mathcal P_{B,\tau}$ \Comment{Selected node--rank union}
  \For{each capacity-bounded wave $\mathcal W$ of nodes represented in $N_2$}
    \State $\{\mathbf M_v^{(4096)}\}\gets\Call{MomentReplay}{\mathcal D,\mathcal W,4096}$ \Comment{Pass 3: full-output moments}
    \State $\{\mathcal I_{v,r},\mathbf c_{v,r},\mathbf W_{v,r}\}\gets\Call{ExactFit}{\{\mathbf M_v^{(4096)}\}}$ \Comment{Reselect from all Router scores}
    \State Attach INT8 coefficients, indices, and coordinate ranges to the selected cache entries
  \EndFor
  \State Replay all stored policies; \textbf{if} any budget or numerical check fails, \textbf{return failure}
  \State \Return $\{\mathcal P_{B,\tau}:(B,\tau)\in\mathcal B\}$
\EndProcedure
\end{algorithmic}
\end{algorithm}

For the DP below, $\Lambda$ is the fixed grid of nonnegative price pairs $(\lambda_{\mathrm{err}},\lambda_{\mathrm{mem}})$.
$\mathcal R_v=\{r:g_{v,r}\text{ was fitted and passed the candidate filter}\}$ contains the available ranks at node $v$.
For $v\notin N_1$, or when all its fits are filtered out, $\mathcal R_v=\varnothing$ and the retain option is unavailable; the original-MLP and child-policy options remain.
We use $\max\varnothing=-\infty$ for that retain option.
$\mathrm{Utility}(v,r)$ is the retain utility and $\mathrm{Utility}(v)$ is the best subtree utility.
$\mathcal F$ is a set of feasible candidate policies $\mathcal Q$.
Candidate $\mathrm{Error}(v,r)$ is a weighted error sum. The workload statistics accompanying the candidates include $W_{\mathrm{cal}}=\sum_i\omega_i$, the total calibration-call weight recorded by replay, including fallback calls. Policy error is
\[
 \mathrm{Error}(\mathcal Q)=\frac{1}{W_{\mathrm{cal}}}
 \sum_{(v,r)\in\mathcal Q}\mathrm{Error}(v,r).
\]
Policy hit mass and predictor storage are the corresponding sums of $\mathrm{Hit}(v,r)$ and $\mathrm{Memory}(v,r)$.

\begin{algorithm}[H]
\caption{Budgeted tree-policy search}
\label{alg:price-sweep}
\small
\begin{algorithmic}[1]
\Require Tree $T$; fitted candidates $\{g_{v,r}\}$ and their statistics; price grid $\Lambda$; budgets $B,\tau$
\Require Total calibration-call weight $W_{\mathrm{cal}}$ from replay
\Procedure{PriceSweepDP}{$T,\{g_{v,r}\},B,\tau$}
  \State $\mathcal F\gets\varnothing$ \Comment{Feasible candidate policies}
  \For{$(\lambda_{\mathrm{err}},\lambda_{\mathrm{mem}})\in\Lambda$}
    \For{$v\in\Call{Postorder}{T}$}
      \State $\mathrm{Utility}(v,r)\gets\mathrm{Hit}(v,r)-\lambda_{\mathrm{err}}\mathrm{Error}(v,r)-\lambda_{\mathrm{mem}}\mathrm{Memory}(v,r)$, $r\in\mathcal R_v$
      \State $\mathrm{Utility}(v)\gets\max\{0,\max_{r\in\mathcal R_v}\mathrm{Utility}(v,r),\sum_{c\in\operatorname{children}(v)}\mathrm{Utility}(c)\}$
    \EndFor
    \State $\mathcal Q\gets\Call{Traceback}{T,\{\mathrm{Utility}(v)\}}$ \Comment{Retain a predictor, descendants, or neither}
    \State \textbf{if} $\mathrm{Memory}(\mathcal Q)\leq B$ and $\mathrm{Error}(\mathcal Q)\leq\tau$, set $\mathcal F\gets\mathcal F\cup\{\mathcal Q\}$
  \EndFor
  \State \Return $\mathcal F$
\EndProcedure
\end{algorithmic}
\end{algorithm}

The three terms in the recurrence represent the original MLP, a retained local predictor, and the combined child policies.
A retained parent excludes its descendants. Calls served by the original MLP contribute zero approximation error but remain in the whole-layer denominator.
Policy selection takes the highest-coverage feasible result on the finite price grid.

\subsection{Logit-guided layer selection}

$\mathcal C$ contains calibration questions with fixed answer trajectories, and $\mathcal L=\{0,\ldots,L-1\}$ indexes model layers.
$p_{\mathrm{native}}$ denotes original-model next-token distributions; $p_\ell$ denotes distributions with the current candidate mask.
\textsc{QuestionMeanKL} is the question-balanced score in Equation~\eqref{eq:selection-kl}.

\begin{algorithm}[H]
\caption{Logit-guided layer selection}
\label{alg:layer-selection}
\small
\begin{algorithmic}[1]
\Require Calibration questions $\mathcal C$; layer set $\mathcal L$; fitted caches; removal count $K$
\Procedure{SelectLayers}{$\mathcal C,K$}
  \State $p_{\mathrm{native}}\gets\Call{OriginalModel}{\mathcal C}$ \Comment{Fixed answer trajectories}
  \State $D\gets\varnothing$ \Comment{Layers with caching disabled}
  \For{$k=1,\ldots,K$}
    \For{$\ell\in\mathcal L\setminus D$}
      \State $p_\ell\gets\Call{CachedModel}{\mathcal C,D\cup\{\ell\}}$ \Comment{Keep prior removals in place}
      \State $L_\ell\gets\Call{QuestionMeanKL}{p_{\mathrm{native}},p_\ell}$
    \EndFor
    \State $\ell^\star\gets\operatorname*{arg\,min}_{\ell\in\mathcal L\setminus D}L_\ell$ \Comment{Fixed layer-index tie break}
    \State $D\gets D\cup\{\ell^\star\}$ \Comment{Disable one more cache}
  \EndFor
  \State \Return $D$
\EndProcedure
\end{algorithmic}
\end{algorithm}

Each candidate is reevaluated after prior removals. The retained predictors and their per-layer budgets remain unchanged (Appendix~\ref{app:layer-selection-details}).

\subsection{Online inference}

The cache consists of a Router and a retained policy $\mathcal P$.
$m$ is the known modality bit. Each retained entry $v$ stores $\mathcal I_v,\mathbf c_v,\mathbf W_v$ and coordinate bounds $[\underline s_{v,j},\overline s_{v,j}]$.

\begin{algorithm}[H]
\caption{Online inference}
\label{alg:online-inference}
\small
\begin{algorithmic}[1]
\Require Input $\mathbf x$; MLP $f$; modality $m$; Router; policy $\mathcal P$
\Procedure{Evaluate}{$\mathbf x$}
  \State \textbf{if} caching is disabled, \textbf{return} $f(\mathbf x)$
  \State $\widehat{\mathbf s}\gets\mathrm{RouterCoordinates}(\mathbf x)$
  \State \textbf{if} $\mathrm{nonfinite}(\widehat{\mathbf s})$, \textbf{return} $f(\mathbf x)$
  \State $v\gets\Call{PrefixLookup}{\mathcal P,(m,(\ind[\widehat s_j\geq0])_{j=1}^{d_s})}$
  \State \textbf{if} $v=\varnothing$, \textbf{return} $f(\mathbf x)$ \Comment{Cache miss: no available tree prefix}
  \State \textbf{if} $\exists j\in \mathcal I_v:\widehat s_j\notin[\underline s_{v,j},\overline s_{v,j}]$, \textbf{return} $f(\mathbf x)$ \Comment{Predictor support check}
  \State \Return $\mathbf c_v+\mathbf W_v\widehat{\mathbf s}_{\mathcal I_v}$ \Comment{Cache hit: use local predictor}
\EndProcedure
\end{algorithmic}
\end{algorithm}

All nonfinite results, including reconstructed outputs, use the original MLP.
Lookup does not recover an ancestor after a miss or failed range check.

\FloatBarrier
\Needspace{8\baselineskip}
\section{Three-Pass Tree Construction and Dynamic Programming}
\label{app:tree-construction}
\label{sec:cache-construction}

This appendix describes the streaming construction path used to produce the assembled policies.
Candidate search uses counts and projected-output statistics before full-output fitting of selected entries.
Full-output moments are processed in memory-bounded waves, and serialized predictors are checked by replay with inference support and fallback.
Graph/Router fitting and tree construction use separately recorded input populations.
The tree population is selected from the immutable model-specific execution index using frozen question/image sampling buckets; the reported full-population trees use the 100\% condition.
Whole questions and canonical Vision components are preserved.
Every replay independently computes each question's vision and language states.
Canonical Vision rows carry recorded logical occurrence weights; physical rows are not duplicated, and GPU vision features are not reused.

\subsection{Selective execution and local fitting}
\label{app:local-fitting}

We restore the layer index $\ell$ in the workload criterion below.
For the original MLP $f_\ell$, policy $\mathcal P_\ell$ selects node--rank pairs $(v,r)$ from the layer's candidate tree $T_\ell$.
Node $v$ corresponds to region $R_v$, which is served by the selected rank-$r$ predictor $g_{v,r}$.
The predictor-width check in Section~\ref{sec:predictor-support} uses the selected coordinate ranges:
\begin{equation}
 a^{\mathrm P}_{v,r}(\mathbf x)=\ind\!\left[
 \underline s_{v,r,j}\leq\widehat s_j(\mathbf x)\leq\overline s_{v,r,j}
 \quad\text{for every }j\in \mathcal I_{v,r}\right].
 \label{eq:predictor-support-gate}
\end{equation}
Let $a_v$ combine the predictor-range and finite-value checks for the rank fixed by the selected entry.
Writing $v(\mathbf x)$ for that entry or $\varnothing$ if none exists, and suppressing the selected rank in $g_v$, the selective operator is
\begin{equation}
 \widetilde f_\ell(\mathbf x)=
 \begin{cases}
 g_{v(\mathbf x)}(\mathbf x),&v(\mathbf x)\ne\varnothing\ \text{and}\ a_{v(\mathbf x)}(\mathbf x)=1,\\
 f_\ell(\mathbf x),&\text{otherwise}.
 \end{cases}
 \label{eq:selective-operator}
\end{equation}
Local residual error uses the original post-MLP residual energy:
\begin{equation}
 e_{\ell,i}(g)=\frac{\|g(\mathbf x_i)-\mathbf y_i\|_2^2}
 {\max(\|\mathbf r_{\ell,i}^{\mathrm{pre}}+\mathbf y_i\|_2^2,\epsilon)},
 \qquad \mathbf y_i=f_\ell(\mathbf x_i).
 \label{eq:local-error-main}
\end{equation}
Here $\mathbf r_{\ell,i}^{\mathrm{pre}}$ is the residual before the MLP's input normalization.

The error budget covers the entire workload, including queries that fall back.
For policy $\mathcal P_\ell$ and calibration observations $\mathcal C_\ell$, we require
\begin{equation}
 \mathrm{Error}_\ell(\mathcal P_\ell)=
 \frac{\sum_{i\in\mathcal C_\ell}\omega_i\,e_{\ell,i}(\widetilde f_\ell)}
      {\sum_{i\in\mathcal C_\ell}\omega_i}
 \leq \tau_\ell .
 \label{eq:trust-criterion}
\end{equation}
The weight $\omega_i$ records how many logical occurrences an observation represents.
Fallback contributes zero local error while remaining in the average, and Vision and Other observations share the same layer budget.
Thus $\tau_\ell$ controls the overall tree's error rather than imposing the same threshold on every cached region.

Generated-answer evaluation measures the combined effect of local replacements across layers.

A rank-$r$ predictor selects $r$ Router coordinates, with $r\in\{2,4,8,16,32\}$.
The rank is the number of selected prediction coordinates.
Each entry stores $(r+1)4096$ coefficients, along with scales and metadata.
There is no intercept-only rank-zero entry; an empty policy executes the original MLP.
For the full-output fit, $\mathbf y_i=f_\ell(\mathbf x_i)$, $\mathbf r_{\ell,i}^{\mathrm{post}}=\mathbf r_{\ell,i}^{\mathrm{pre}}+\mathbf y_i$, and $\mathcal T_v$ contains the node's fitting observations.
For a fixed coordinate set $\mathcal I=\mathcal I_{v,r}$, suppress the entry subscripts on $\mathbf c$ and $\mathbf W$ and fit
\begin{equation}
 \min_{\mathbf c,\mathbf W}
 \sum_{i\in\mathcal T_v}
 \frac{\omega_i\norm{\mathbf y_i-\mathbf c-\mathbf W\widehat{\mathbf s}_{\mathcal I}(\mathbf x_i)}_2^2}
 {\max(\norm{\mathbf r_{\ell,i}^{\mathrm{post}}}_2^2,\epsilon)}
 +\lambda_{\mathrm{ridge}}\norm{\mathbf W}_F^2 .
 \label{eq:fit}
\end{equation}
The columns of $\mathbf W$ are the stored output directions in Equation~\eqref{eq:predictor}; its squared Frobenius norm is the sum of their squared norms.
The intercept is unregularized.
A nested orthogonal matching pursuit path selects features from all 127 Router scores, and the candidate ranks share that path.
Rank eligibility requires at least $4r$ eligible physical observations.
Projected-output fitting in Pass 2 uses projected residual denominators, whereas the final fit uses the full-output denominator above.

\subsection{Pass 1: count-only census and capacity-derived admission}

The first replay computes addresses and counts the observed prefix universe at depths 24--128.
The census retains the total population weight alongside the eligible prefix counts.
Rank $r\in\{2,4,8,16,32\}$ requires at least $4r$ observations.
Pass 2 compares all ranks that meet the count criterion.

A bounded calibration sample supplies coarse prediction-error priors.
The formal coarse path fits sample moments and uses their strict fitting error as a soft price, rather than applying the final population threshold to each node.
For a measured available host-memory budget $\mathrm{Memory}_{\mathrm{avail}}$, the candidate capacity is
\[
 |N_1|_{\max}=
 \left\lfloor
 \frac{\mathrm{Memory}_{\mathrm{avail}}-\mathrm{Memory}_{\mathrm{safety}}-\mathrm{Memory}_{\mathrm{fixed}}}
      {b_{\mathrm{projected\ moment}}+b_{\mathrm{candidate}}}
 \right\rfloor .
\]
The capacity calculation uses the measured bytes for each candidate's stored moments.
Scalar-DP candidates are admitted by expanding the coarse policy-byte budget until capacity is reached, the searchable universe is covered, or the enumerated frontier is exhausted.
Only compact counts, memberships, and receipts persist between stages.

\subsection{Pass 2: projected-output moments and fitting error}

We use column vectors throughout these fitting equations.
For a frozen scaled semi-orthogonal projection $\mathbf P\in\mathbb R^{4096\times128}$, define the projected output and residual by
\[
 \mathbf t_i=\mathbf P^\top\mathbf y_i,\qquad
 \mathbf z_i=\mathbf P^\top\mathbf r_{\ell,i}^{\mathrm{post}},\qquad
 w_i^{(128)}=\frac{\omega_i}{\max(\norm{\mathbf z_i}_2^2,\epsilon)}.
\]
The design vector $\boldsymbol\phi_i=[1,\widehat s_1(\mathbf x_i),\ldots,\widehat s_{127}(\mathbf x_i)]^\top$ includes the intercept at index zero.
The second replay accumulates
\[
 \mathbf G_v=\sum_iw_i^{(128)}\boldsymbol\phi_i\boldsymbol\phi_i^\top,
 \quad
 \mathbf C_v=\sum_iw_i^{(128)}\boldsymbol\phi_i\mathbf t_i^\top,
 \quad
 q_v=\sum_iw_i^{(128)}\norm{\mathbf t_i}_2^2 .
\]
Here $\mathbf G_v$ is the design Gram matrix, $\mathbf C_v$ the design--output cross-moment matrix, and $q_v$ the weighted output energy.
Counts, logical weights, and coordinate ranges are accumulated alongside these statistics.
All eligible ranks share a nested feature-selection path; node rank remains policy-specific.

For a candidate $(v,r)$, use the design indices $\mathcal I^+=\{0\}\cup\mathcal I_{v,r}$, including the intercept.
Let $\mathbf B_{v,r}\in\mathbb R^{(r+1)\times128}$ map the selected design vector to the projected prediction as $\mathbf B_{v,r}^\top\boldsymbol\phi_{i,\mathcal I^+}$.
The strict weighted fitting error is
\begin{equation}
 S_{v,r}=q_v-2\langle\mathbf B_{v,r},\mathbf C_{v,\mathcal I^+}\rangle_F
 +\operatorname{tr}(\mathbf B_{v,r}^\top\mathbf G_{v,\mathcal I^+,\mathcal I^+}\mathbf B_{v,r}).
 \label{eq:strict-sse}
\end{equation}
The subscript $\mathcal I^+$ selects matrix rows, $\mathcal I^+,\mathcal I^+$ selects rows and columns, and $\langle\cdot,\cdot\rangle_F$ is the Frobenius inner product.
Unlike the full-output coefficients $\mathbf c_{v,r},\mathbf W_{v,r}$, $\mathbf B_{v,r}$ is used only for projected-output candidate fitting.
The ridge penalty stabilizes the solve but is not added to this prediction SSE.
Small negative roundoff is handled by a frozen numerical tolerance; larger numerical failures cannot silently become zero-error actions.

\runin{Fitting error and GCV.}
The fitter also records a rank-based GCV diagnostic~\citep{golub1979gcv},
\begin{equation}
 \widehat e^{\mathrm{GCV}}_{v,r}=
 \frac{S_{v,r}}
 {\mathrm{Hit}(v)\,\max(10^{-6},1-(r+1)/n_v)^2},
 \label{eq:gcv}
\end{equation}
where $n_v$ is the served physical observation count and $\mathrm{Hit}(v)=\sum_{\mathrm{served}}\omega_i$.
The GCV diagnostic uses $r+1$ to approximate degrees of freedom rather than the exact ridge hat-matrix trace, and does not account for feature/policy selection or source-group dependence.
The diagnostic is not equivalent to grouped OOF validation.
Policy selection uses the strict fitting estimate $\widehat e_{v,r}=S_{v,r}/\mathrm{Hit}(v)$, not the GCV diagnostic in Equation~\eqref{eq:gcv}.
Changing the search to GCV would require rebuilding the policies; the reported construction results use strict SSE.

The assembled run configurations additionally specify a node--rank filter $\widehat e_{v,r}\leq0.1$, applied before DP and before forming the selected union.
This served-conditional projected-output fitting cap is separate from the population-overall policy error budget and does not bound full-output or logit error.

\subsection{Scalar DP and the policy menu}

For node $v$ and rank $r$, let $\mathrm{Hit}(v,r)$ be the weighted replaced-call count, $\mathrm{Error}(v,r)=\mathrm{Hit}(v,r)\widehat e_{v,r}$ the estimated weighted error sum, and $\mathrm{Memory}(v,r)$ the serialized predictor-storage bytes.
At fixed nonnegative error and memory prices, the utility of retaining node $v$ with rank $r$ is
\[
 \mathrm{Utility}(v,r)=\mathrm{Hit}(v,r)-\lambda_{\mathrm{err}}\mathrm{Error}(v,r)-\lambda_{\mathrm{mem}}\mathrm{Memory}(v,r).
\]
Let $\mathrm{Utility}(v)$ be the best utility achievable in the subtree rooted at $v$, and let $\mathcal R_v$ contain the fitted ranks that pass candidate screening.
The bottom-up recurrence is
\begin{equation}
 \mathrm{Utility}(v)=\max\!\Bigl\{
 \underbrace{0}_{\text{original MLP}},\quad
 \underbrace{\max_{r\in\mathcal R_v}\mathrm{Utility}(v,r)}_{\text{retain}},\quad
 \underbrace{\sum_{c\in\operatorname{children}(v)}\mathrm{Utility}(c)}_{\text{refine}}
 \Bigr\}.
 \label{eq:tree-dp}
\end{equation}
When $\mathcal R_v$ is empty, the retain option is unavailable.
Its alternatives are fallback, one predictor at $v$, or a combination of descendant policies.
Selecting a parent excludes all descendants, so the retained entries form a prefix-free antichain with additive hit/error accounting.
No ancestor predictor remains available on uncovered subpaths of a selected descendant policy.

The checked configurations use
\[
 \lambda_{\mathrm{err}}\in\{0,1,2,3,5,7,10,15,20,30,40,60,80,160,320\}
\]
and 97 automatically scaled RAM prices, including an empty-policy endpoint and $\lambda_{\mathrm{mem}}=0$.
The interior prices are geometrically spaced.
Among enumerated feasible policies, selection prioritizes hit mass under actual serializer bytes and
$\widehat{\mathrm{Error}}_\ell(\mathcal P_\ell)=\sum_{(v,r)\in\mathcal P_\ell}\mathrm{Error}(v,r)/W_\ell\leq\tau_\ell$, where $W_\ell=\sum_{i\in\mathcal C_\ell}\omega_i$ includes fallback observations.
The hat denotes the projected-output fitting estimate used by search, distinct from measured full-output replay or test error.
The search objective combines coverage, approximation error, and predictor storage.

We report the error-budget menu
\[
 \{0.001,0.003,0.005,0.007,0.01,0.03,0.05\},
\]
crossed with $1,2,4,8,16,32$ GiB: 42 error--memory budget winners from the shared search.
Full-output fitting is initially performed for error budgets $0.001,0.01,0.1$; the 0.003 experiment reuses its selected nodes and ranks in a separate full-output fit.
The union of selected nodes and the union of selected $(\text{node},\text{rank})$ actions are recorded separately.
Feature indices selected using projected outputs are provisional and are reselected during full-output fitting.

\runin{Price sweep.}
The two prices control the trade-off between coverage, prediction error, and storage.
Because selecting a node or replacing it with descendants changes these quantities discretely, a price pair does not map directly to a desired pair of budget ceilings.
We therefore solve the DP at multiple price pairs and, for each error--memory budget pair, retain the highest-hit feasible policy encountered.
All reported budget pairs share fitted moments and $15\times97=1{,}455$ DP solves.
There is one policy-level quality constraint, on population-overall NMSE, together with the memory constraint.

\runin{Discrete policy trade-offs.}
At fixed prices, Equation~\eqref{eq:tree-dp} exactly maximizes the additive utility over the admitted candidate forest.
A finite price grid can miss policies between sampled prices; moreover, discrete policy choices can produce a nonconvex trade-off for which some constrained optima are never selected by any linear price.
For example, consider three hypothetical policies with equal memory and $(\mathrm{error},\mathrm{hit})$ pairs $(0,0)$, $(1,1)$, and $(2,3)$ in arbitrary common units.
The middle policy is optimal under error $\leq1$, but maximizing $\mathrm{hit}-\lambda_{\mathrm{err}}\mathrm{error}$ would require both $\lambda_{\mathrm{err}}\leq1$ and $\lambda_{\mathrm{err}}\geq2$ for it to beat the other two.
The DP objective uses the admitted candidates and their projected-output fitting errors; the materialized policies are evaluated by full-output replay.

\begin{figure}[p]
\centering
\includegraphics[width=0.97\linewidth]{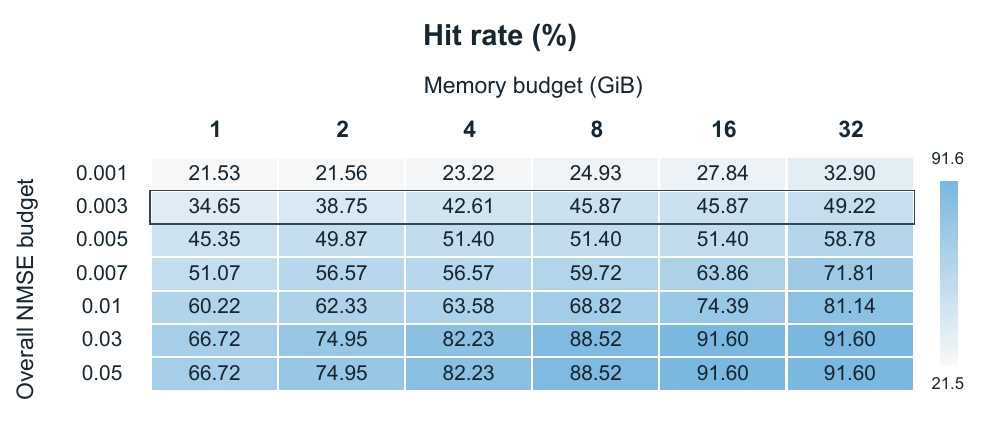}
\caption{\textbf{Coverage grows as either error tolerance or memory budget is relaxed, with plateaus from discrete policy selection.}
Cells report layer-16 construction hit rate; the outlined row marks $\tau=.003$.}
\label{fig:dp-grid-hit}
\vspace{6pt}
\includegraphics[width=0.97\linewidth]{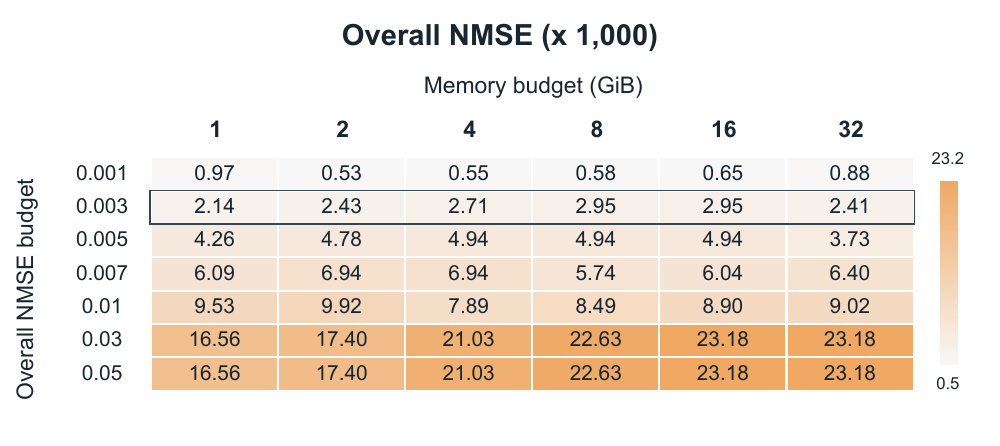}
\caption{\textbf{Selected-policy construction error stays within each nominal error ceiling across this budget grid.}
Values are projected-output fitting NMSE ($\times10^{-3}$) over the full construction population, with zero error assigned to fallback.}
\label{fig:dp-grid-nmse}
\vspace{6pt}
\includegraphics[width=0.97\linewidth]{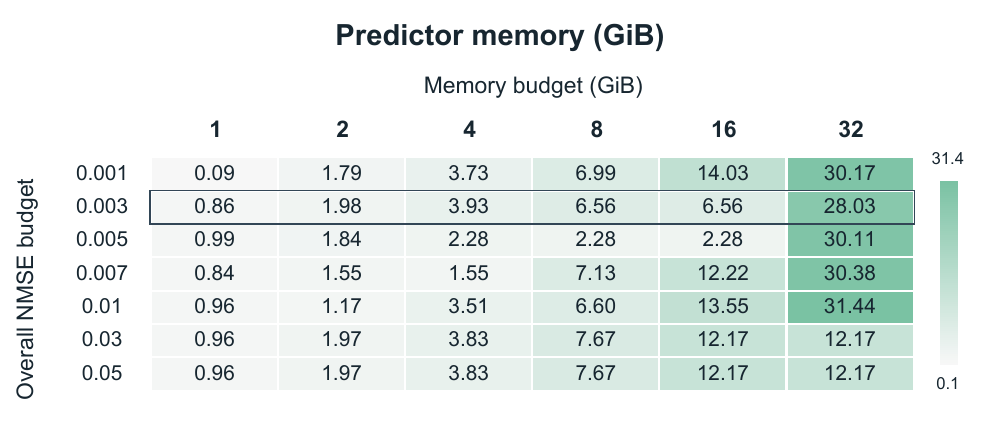}
\caption{\textbf{Nominal memory ceilings need not be filled.}
Cells report realized serialized predictor GiB for the same selected policies shown above; values can remain below the column budget when no additional selected entries use the available capacity.}
\label{fig:dp-grid-memory}
\end{figure}

\runin{Observed error--memory grid.}
Figures~\ref{fig:dp-grid-hit}--\ref{fig:dp-grid-memory} show the 42 reported budget winners for Qwen3.5-9B layer 16 on 140,775,851 construction activations, comprising 31 distinct policies.
Each cell reports one metric of the policy selected for that budget pair: hit rate, overall residual NMSE estimated from projected outputs, or actual serialized predictor memory.
At error budget 0.003, both the 8- and 16-GiB ceilings select a policy with 45.87\% hit rate, estimated overall NMSE $2.95\times10^{-3}$, and 6.56 GiB of predictor memory.

\clearpage
\clearpage

\subsection{Pass 3: full-output fitting, materialization, and replay}

Only node--rank pairs from policies chosen for evaluation enter full-output fitting.
The forest selected by the active policies is partitioned into capacity-bounded waves of indivisible root subtrees and the physical rows covered by those subtrees.
Each wave replays the population and holds required scores, native BF16 output rows, denominators, and weights in an attempt-local RAM arena.
The temporary activation arena is released after each wave.
GPU node batches construct moments and reselect coordinates from all 127 scores using full 4096-dimensional targets.
Ranks at the same node share a nested path, but have separate fits and quantized records.

Coefficients are stored as block-128 symmetric INT8 with scales.
One final joint replay measures the \emph{materialized} policies, including support checks, INT8 reconstruction, and exact fallback.
For a fixed retained entry $(v,r)$ and selected coordinate $j$, suppress the entry indices when computing the serving range
$[c_j-1.25a_j,c_j+1.25a_j]$, where
$c_j=(s_j^{\min}+s_j^{\max})/2$ and $a_j=(s_j^{\max}-s_j^{\min})/2$.
The endpoints $c_j-1.25a_j$ and $c_j+1.25a_j$ define the lower and upper bounds $\underline s_{v,r,j},\overline s_{v,r,j}$ in Equation~\eqref{eq:predictor-support-gate}.
The expanded coordinate-wise bounds limit the accepted predictor inputs.

The implementation performs one replay for counting, one for projected-output moments, one per full-output fitting wave, and a final joint replay on the frozen construction population.
Reports retain total and served logical mass, physical counts, hit rate, population and hit-conditional residual error, Y-only error, Vision/Other splits, nonfinite counts, and serialized bytes.
The Y-only diagnostic averages per-token errors normalized by $\norm{\mathbf y_i}_2^2$.

Construction logs record failed fits, any removed entries, and the resulting fallback mass.
The historical numerical audit classified measured errors up to $1.1\tau_\ell$ as passing its tolerance, $(1.1\tau_\ell,1.2\tau_\ell]$ as yellow, and larger errors as red.
The experiment tables report the measured construction errors and mark exceedances of the nominal target $\tau_\ell$.

\subsection{Predictor input representation}
\label{app:predictor-input-representation}

\noindent\begin{minipage}[t]{0.49\linewidth}
\vspace{0pt}
\centering\papertablestyle

\begin{tabular*}{\linewidth}{@{\extracolsep{\fill}}lrr@{}}
\toprule
Weight map ($r=4$) & \shortstack{Map\\parameters} & \shortstack{MACs/\\query}\\
\midrule
Selected coordinates & 0 & 0\\
Spectral (127-D) & 512 & 508\\
Router hidden (512-D) & 2,052 & 2,048\\
Raw input (4096-D) & 16,388 & 16,384\\
\bottomrule
\end{tabular*}
\captionof{table}{\textbf{Reusing Router coordinates removes an extra input-to-weight projection.}
For rank-4 predictors, the table counts the additional dense affine parameters and MACs needed to map each alternative feature vector to four reconstruction weights; routing and output reconstruction are excluded.}
\label{tab:coefficient-map-cost}
\end{minipage}\hfill
\begin{minipage}[t]{0.47\linewidth}
\vspace{0pt}
The predictor in Section~\ref{sec:local-predictors} uses selected Router coordinates directly as weights for stored output vectors.
Local fitting learns an output map from the selected Router coordinates to the MLP outputs.
The coordinate values are already available from routing, so the predictor needs no additional feature computation.

A more flexible alternative first maps an input feature vector to $r$ weights and then combines $r$ output directions.
For a $p$-dimensional feature vector, a dense affine weight map stores $r(p+1)$ parameters and evaluates $pr$ multiply--accumulates per query, in addition to the output reconstruction.
Direct coordinate selection eliminates this map, while restricting which input-dependent weights can be represented.
Table~\ref{tab:coefficient-map-cost} reports the added parameters and arithmetic.
\end{minipage}

\FloatBarrier
\Needspace{8\baselineskip}
\section{Spectral Teacher and Learned Router}
\label{efficient-implementation-of-the-append-one-teacher}

\subsection{Independent bases and direct supervision}
\label{teacher-coordinates}

Each layer has independent Vision and Other graphs, with $10^6$ anchors per class.
The anchor candidates form the shortest whole-unit priority prefix that reaches the class's 10-million-row target; the final whole unit may overshoot the target.
Other units are complete questions; Vision units are canonical image/component groups.
Farthest-point sampling selects the anchors from these candidates.
Whole units determine the sampling weights.
Each actual question runs its own vision tower; canonical Vision deduplication affects stored rows, not GPU feature reuse.

For basis row $i$, the supervised scores are the frozen normalized-affinity eigenvector entries $(\mathbf U_{i1},\ldots,\mathbf U_{i,127})$, where the trivial mode is indexed by zero and nontrivial coordinates by $1,\ldots,127$.
The row-rescaled matrix $\mathbf D^{-1/2}\mathbf U$ appears in the contraction below, not as the Router target.
The Router is first trained directly on spectral anchors, then further trained with additional inputs labeled by the append-one teacher.
The formal training cap per class is one million basis rows plus at most nine million append-one rows.
Whole-unit membership can leave the append-one population below the nine-million-row cap.
Router validation and final-audit groups are disjoint from Router fitting groups.

\subsection{Affinity and prefix definitions}
\label{app:graph-address-definitions}

For anchors $\mathbf x_i,\mathbf x_j$, the graph uses an equally weighted Gaussian--Laplacian mixture,
\begin{equation}
 k(\mathbf x,\mathbf a)=\tfrac12 e^{-\|\mathbf x-\mathbf a\|_2^2/(2\sigma^2)}
 +\tfrac12 e^{-\|\mathbf x-\mathbf a\|_2/\sigma},
 \label{eq:affinity}
\end{equation}
with bandwidth chosen so that mean pairwise affinity is 0.8 and $A_{ij}=k(\mathbf x_i,\mathbf x_j)$.
With $D_{ii}=\sum_j A_{ij}$, the normalized affinity is $\mathbf S=\mathbf D^{-1/2}\mathbf A\mathbf D^{-1/2}$, whose eigenvectors satisfy $\mathbf S\mathbf u_j=\lambda_j\mathbf u_j$.
The nontrivial modes are retained in a frozen eigenvalue order and gauge.
The coordinate signs define the nested input regions used for predictor fitting.

Let $m(\mathbf x)=0$ for Other and $1$ for Vision, as supplied by the model's actual modality mask.
Both construction and serving use the Router's predicted coordinates $\widehat{\mathbf s}(\mathbf x)$.
The implementation prepends $m(\mathbf x)$ to the spectral prefix defined in Section~\ref{sec:spectral-proposals}; a spectral prefix of length $d$ therefore has complete-address depth $d+1$.
Candidate complete-address depths are $24,\ldots,128$, including the modality bit.
Each layer has one prefix-key space; its Vision/Other bases and Routers remain independent.
The modality bit is supplied upstream.

\subsection{Fixed-base-degree arrowhead append-one}
\label{exact-append-one-graph}

For a new query $\mathbf x$, compute $a_i=k(\mathbf x,\mathbf x_i)$ and $d_x=1+\sum_i a_i$.
The current teacher holds the original base degrees $d_i$ and base eigensystem fixed:
\begin{equation}
 \alpha_x=1/d_x,\qquad
 \beta_{x,i}=\frac{a_i}{\sqrt{d_xd_i}},\qquad
 \mathbf z_x=\mathbf U_p^\top\boldsymbol\beta_x,\qquad
 \mathbf T_x=\begin{bmatrix}\alpha_x&\mathbf z_x^\top\\\mathbf z_x&\boldsymbol\Lambda_p\end{bmatrix}.
 \label{eq:arrowhead-teacher}
\end{equation}
Here $p=255$ is the retained base subspace width.
Each query has its own affinity, degree, and arrowhead problem; no query-query edges or shared query degree are introduced.
The bounded analytic secular solve and alignment use FP64.
The query coordinate is read from the aligned query row, and the leading trivial coordinate is discarded.
The current method is identified by fixed-base-degree independent arrowhead supervision.

\subsection{Alignment with the frozen coordinates}
\label{alignment-with-frozen-base-coordinates}

Buffered Procrustes alignment fixes the coordinate gauge relative to the frozen base subspace.
For $m$ jointly aligned modes, let $\mathbf B_x\in\mathbb R^{p\times m}$ contain the selected appended-mode coefficients on that subspace, and let $\mathbf E\in\mathbb R^{p\times m}$ select the corresponding frozen axes.
The singular value decomposition of the overlap matrix $\mathbf E^\top\mathbf B_x$ determines the right rotation:
\[
 \mathbf O_x=\mathbf E^\top \mathbf B_x=\mathbf P_x\boldsymbol\Sigma_x\mathbf Q_x^\top,
 \qquad \boldsymbol\Omega_x=\mathbf Q_x\mathbf P_x^\top.
\]
The query row and the selected base coefficients are both right-multiplied by $\boldsymbol\Omega_x$.
This preserves the selected subspace while fixing its axes; after rotation, the coordinates need not remain individual eigenvectors when the selected eigenvalues differ.
Near-degenerate modes therefore require alignment rather than eigenvalue ordering alone.
Coordinate-identity and finite-value checks are recorded for the current teacher and Router.

\subsection{Online coordinate prediction}

The modality-specific Router has hidden width 512.
Its 127 coordinate outputs approximate the direct-basis and independent append-one targets, with frozen per-coordinate training scales.
The coordinate signs form the address; the continuous values supply the regional predictor.
The address matches at most one retained entry.
The selected coordinates are checked against their fitting ranges, expanded by a factor of 1.25 about the midpoint.
A missing prefix, range violation, or nonfinite prediction sends the query to the original MLP.

\subsection{Learned Router quality}
\label{app:router-quality}

We evaluate the 64 learned Routers used for cache construction: one Vision Router and one Other Router at each of the 32 Qwen3.5-9B layers.
Each layer's final evaluation contains 19,985 Vision and 19,988 Other activations, with source-image groups disjoint from training and validation.
Training runs for 30 epochs; checkpoints are selected by validation NMSE among epochs with sign agreement at least 97\%, and the final evaluation is performed once after checkpoint selection.

Quality is measured on the 127 predicted spectral coordinates.
For $N$ held-out activations, let $\widehat{\mathbf s}_i$ and $\mathbf s_i^\star$ denote the predicted and teacher scores after reversing the training-time coordinate scaling.
We report
\begin{align}
 \mathrm{SignAgree}
 &=\frac{1}{127N}\sum_{i=1}^{N}\sum_{j=1}^{127}
 \mathbb{I}\!\left[\mathbb{I}[\widehat s_{ij}\geq0]
 =\mathbb{I}[s_{ij}^\star\geq0]\right],\\
 \mathrm{NMSE}
 &=\frac{\sum_{i=1}^{N}\|\widehat{\mathbf s}_i-\mathbf s_i^\star\|_2^2}
 {\sum_{i=1}^{N}\|\mathbf s_i^\star\|_2^2}.
\end{align}
Each held-out activation counts once; sign agreement is measured per coordinate, rather than per complete address.

\noindent\begin{minipage}[t]{0.49\linewidth}
\vspace{0pt}
\centering
\papertablestyle
\renewcommand{\arraystretch}{1.15}
\begin{tabular*}{\linewidth}{@{\extracolsep{\fill}}lrrrr@{}}
\toprule
& \multicolumn{2}{c}{\shortstack{Sign agreement\\(\%)}} & \multicolumn{2}{c}{\shortstack{Spectral NMSE\\($10^{-4}$)}}\\
\cmidrule(lr){2-3}\cmidrule(l){4-5}
Router & Mean $\uparrow$ & Min. $\uparrow$ & Mean $\downarrow$ & Max. $\downarrow$\\
\midrule
Vision & 99.44 & 98.89 & 4.15 & 12.12 \\
Other & 99.47 & 98.94 & 3.05 & 7.64 \\
All Routers & 99.46 & 98.89 & 3.60 & 12.12 \\
\bottomrule
\end{tabular*}
\captionof{table}{\textbf{The deployed Routers reproduce the Non-bisecting Spectral teacher with at least 98.89\% sign agreement.}
Each modality summarizes 32 layer-specific Routers; the final row summarizes all 64.
Means average Router-level metrics, and extrema report the worst individual Router.}
\label{tab:router-quality}

\end{minipage}\hfill
\begin{minipage}[t]{0.47\linewidth}
\vspace{0pt}
The Routers reproduce 99.46\% of teacher signs on average, with mean spectral NMSE $3.60\times10^{-4}$ (Table~\ref{tab:router-quality}).
Even the lowest sign agreement is 98.89\%, and the largest NMSE is $1.21\times10^{-3}$.
All 64 Routers have zero nonfinite values and zero output mismatches after reloading their checkpoints in a fresh process.
\end{minipage}

\runin{Implementation parameters.}
Each layer and modality uses $10^6$ anchors, 127 nontrivial coordinates, and a Router of hidden width 512.
The append-one solver retains 255 base modes.
Complete addresses contain 128 bits, with candidate depths 24--128 including the modality bit.
Sampling seeds, bandwidths, and optimizer settings are stored with the Router checkpoints.

\clearpage
\section{Router Support Check}
\label{app:router-support}
\label{app:router-support-quantile}
\label{sharing-affinities-with-the-router-support-target}

The Router support check rejects inputs with low predicted affinity to the spectral anchors.
The check precedes prefix lookup and sends rejected calls to the original MLP.

\runin{Score and threshold.}
A scalar head shares the Router's hidden layer with the 127 coordinate outputs.
Its target is the log mean of the 16 largest raw anchor affinities:
\[
q^\star(\mathbf x)=
\log\!\left(\frac1{16}\sum_{i\in\operatorname{Top16}(\mathbf a(\mathbf x))}
a_i(\mathbf x)+\epsilon\right).
\]
For each layer and modality, Q$k$ accepts a finite predicted score at or above its calibration percentile:
\begin{equation}
t_{\ell,m}(k)=q^{(\ell,m)}_{(\lceil kN_{\ell,m}/100\rceil)},\qquad
a_{\mathrm R}(\mathbf x)=\ind[\widehat q(\mathbf x)\geq t_{\ell,m}(k)].
\label{eq:router-support-gate}
\end{equation}
Calibration scores are sorted in ascending order.
Off bypasses the scalar threshold and retains prefix lookup and predictor-range checks.
Construction runs with the check enabled keep rejected calls in the total workload weight but exclude them from prefix fitting.

\runin{Calibration.}
The deployed check uses Q1 calibrated on Router-validation scores.
The sensitivity sweep recomputes thresholds on a frozen 10\% whole-group Cauldron sample: 34,560 source-image groups, 150,669 question--answer examples, 5,901,726 Other rows, and 8,116,617 canonical Vision rows.
The predictor-width sweeps use their original Q1 thresholds; the crossed partition--coordinate and fixed-region fitting studies bypass this check.

\runin{Quantile and on/off comparisons.}
Table~\ref{tab:router-support-summary} compares Q1, Q3, Q5, and Q10 at predictor width 1.25.
The second panel compares Q1 with Off at width 1.0, where matched on/off measurements are available.
The cache and 28-layer mask stay fixed across three generation runs (seeds 11, 22, 33).

\begin{table}[!htbp]
\centering\footnotesize
\setlength{\tabcolsep}{1.8pt}\renewcommand{\arraystretch}{1.12}
\begin{tabular*}{\linewidth}{@{\extracolsep{\fill}}ll
r@{\extracolsep{0pt}{\scriptsize$\pm$}}>{\scriptsize}r@{\,/\,}r
@{\extracolsep{\fill}\hspace{3pt}}
r@{\extracolsep{0pt}{\scriptsize$\pm$}}>{\scriptsize}r@{\,/\,}r
@{\extracolsep{\fill}\hspace{3pt}}
r@{\extracolsep{0pt}{\scriptsize$\pm$}}>{\scriptsize}r@{\,/\,}r@{}}
\toprule
Cache & Check & \multicolumn{3}{c}{MMStar-Coarse} & \multicolumn{3}{c}{MMStar-Math} & \multicolumn{3}{c}{MMStar-Logical}\\
\midrule
\multicolumn{11}{c}{Predictor width 1.25: quantile comparison}\\
\midrule
1 GiB & Q1 & 69.73 & 1.01 & 7.39 & 63.20 & 1.06 & 2.78 & 63.20 & 1.44 & 4.18\\
 & Q3 & 69.73 & 1.01 & 7.39 & 63.20 & 0.40 & 2.77 & 63.60 & 1.74 & 4.17\\
 & Q5 & 70.13 & 0.92 & 7.37 & 62.53 & 1.89 & 2.73 & 61.33 & 3.33 & 4.14\\
 & Q10 & 71.60 & 0.00 & 7.26 & 59.60 & 2.12 & 2.59 & 59.87 & 0.83 & 4.00\\
\addlinespace[3pt]
4 GiB & Q1 & 70.40 & 1.39 & 24.09 & 54.27 & 2.72 & 8.80 & 56.40 & 0.00 & 14.26\\
 & Q3 & 69.87 & 1.01 & 24.03 & 55.20 & 2.12 & 8.64 & 57.60 & 1.44 & 14.09\\
 & Q5 & 69.47 & 1.22 & 23.83 & 52.13 & 1.62 & 8.32 & 55.47 & 2.31 & 13.76\\
 & Q10 & 70.53 & 0.61 & 22.93 & 49.60 & 1.20 & 7.46 & 51.47 & 1.29 & 12.73\\
\midrule
\multicolumn{11}{c}{Predictor width 1.0: check enabled versus disabled}\\
\midrule
1 GiB & Q1 & 70.00 & 1.06 & 6.59 & 63.87 & 1.40 & 2.23 & 62.93 & 0.83 & 3.56\\
 & Off & 70.00 & 1.06 & 6.59 & 63.47 & 1.29 & 2.23 & 63.87 & 1.01 & 3.57\\
\addlinespace[3pt]
4 GiB & Q1 & 69.20 & 1.39 & 21.78 & 60.67 & 1.29 & 7.12 & 60.00 & 1.06 & 12.19\\
 & Off & 69.33 & 1.62 & 21.78 & 59.73 & 1.51 & 7.13 & 59.47 & 0.61 & 12.22\\
\bottomrule
\end{tabular*}
\caption{\textbf{Router support has a small effect on coverage in the paired on/off comparison.}
Each entry gives accuracy $\pm$ sample standard deviation / mean hit rate (\%), from three runs of 250 questions per subset.
The 1 and 4 GiB/layer caches use $\tau=.001$ and $\tau=.003$, respectively.
Widths are fixed within each panel.}
\label{tab:router-support-summary}
\label{tab:router-quantile-1gib}
\label{tab:router-quantile-4gib}
\end{table}

\runin{Observed effect.}
Disabling the check at width 1.0 changes hit rate by at most 0.03 percentage points across the six cache--subset pairs; accuracy changes by at most 0.94 points.
Increasing Q1 to Q10 reduces coverage without a consistent accuracy benefit: for the 4 GiB cache, Math and Logical accuracy fall by 4.67 and 4.93 points.

\clearpage
\section{Additional Related-Work Discussion}
\label{app:related-details}

\runin{Mutable model memory versus an execution cache.}
Fast-weight Product Key Memory (FwPKM) augments PKM with local updates that write recent sequence information into episodic model memory during training and inference~\citep{zhao2026fwpkm}.
The mutable memory state changes what the model remembers.
\method{} fits predictors to exact outputs of a fixed reference MLP during offline calibration; the backbone parameters remain unchanged.
Removing all cache entries restores ordinary backbone execution, including the same quantized operator when that is the chosen reference.

\runin{The input to the cached component.}
MoLE and MemoryLLM make the relevant expert or FFN inputs functions of token embeddings, so those components admit token-wise precomputation~\citep{jie2025mole,jaiswal2026memoryllm}.
Attention and routing retain contextual information in those models.
MLP Cache approximates contextual activation regions observed during calibration.

\runin{Approximate reuse in LLM attention.}
AttnCache accelerates LLM prefill through attention-map retrieval~\citep{song2025attncache}.
\method{} targets contextual MLP outputs and evaluates predictor accuracy and answer quality independently of cache construction.

\runin{Alternative addressing mechanisms.}
Faiss and HNSW offer efficient similarity search~\citep{johnson2017faiss,malkov2016hnsw}; Nystr\"om methods offer low-rank kernel approximation~\citep{williams2000nystrom}.
Our design uses an offline append-one teacher and a learned online Router.
The Router's ordered coordinates provide both nested addresses and predictor features.
An ANN-based or differently learned address could be used instead, but would still need an associated predictor, an empirical error criterion and independent evaluation, and a fallback rule.
The additional crossed-policy comparison in Appendix~\ref{app:crossed-policy-records} evaluates method-specific partitions and continuous features under common predictor-payload ceilings. Frontend storage is reported separately.

\FloatBarrier
\Needspace{8\baselineskip}
\section{A Possible Extension: Reuse Near Address Boundaries}
\label{app:boundary-reuse}

A coordinate close to zero can change the selected prefix after a small input perturbation.
We propose querying both sides of that boundary and combining their regional predictions; the measured policies use single-entry lookup.

\subsection{Neighbor lookup and interpolation}

For predicted coordinate $\widehat s_j(\mathbf x)$ with $|\widehat s_j(\mathbf x)|<\delta$, flip bit $j$ and query the same retained policy.
Define $\delta$ in the frozen Router's coordinate scale, cap the number of ambiguous bits, and deduplicate repeated entries.
Each predictor must pass its coordinate-range and finite-value checks.

For two distinct predictors $g_+$ and $g_-$ on opposite sides of one boundary, use
\begin{equation}
a_+(\mathbf x)=\frac12\left[1+
\operatorname{clip}\!\left(\frac{\widehat s_j(\mathbf x)}{\delta},-1,1\right)\right],
\qquad a_-(\mathbf x)=1-a_+(\mathbf x),
\label{eq:boundary-weights}
\end{equation}
and
\begin{equation}
g_{\mathrm{mix}}(\mathbf x)=a_+(\mathbf x)g_+(\mathbf x)+a_-(\mathbf x)g_-(\mathbf x).
\label{eq:boundary-mixture}
\end{equation}
Use the sole passing predictor when only one is available, and the original MLP when neither passes.

\clearpage
\section{Runtime on Two Platforms}
\label{app:runtime}

\subsection{Setup and scheduling}
All runs use Qwen3.5-9B on the MME-Coarse inputs, three passes each, one request at a time unless a batch size is given.
On the M5 Pro the baseline and the cache alternate inside one process; MLX does not run GPTQ or SmoothQuant kernels, so the quantized model there uses MLX's own 4-bit format.
Execution is layer by layer: the next layer starts only after the current layer's output has been assembled from both branches.
On the A100, the GPU computes the Router coordinates, looks up the region and runs the support check, which separates the hit rows from the miss rows; the CPU reconstructs the hit rows while the GPU runs the original MLP on the misses.
A host-synchronized runtime, in which each cached layer sends its routing decision to the host and waits for it, cannot run a decode step as one CUDA graph.
In our single-graph runtime the whole decode step is one CUDA graph: the GPU publishes the hit rows to pinned host memory, a resident CPU thread reconstructs them, and a conditional graph node runs the original MLP on the misses in parallel.
On the M5 Pro there is no CPU branch: the lookup, the reconstruction and the merge run on the GPU inside the compute graph.

\runin{What synchronization costs on the A100.}
In decoding with the host-synchronized runtime, synchronization added 0.87~ms per token: serving the hit rows on the host accounts for 0.62~ms, and giving up the single decode graph raised GPU idle time from 1.6 to 4.3~ms per step.
The single-graph runtime is 0.88~ms per token faster at the same hit rate; the cached path that remains inside the graph costs 0.98~ms per token, against 3.63~ms of MLP time that the hits save.
In the prefill of a 4,096-row batch, the two branches run concurrently, and CPU reconstruction overlaps the miss MLP for 82--93\% of its duration.
In the prefill of one request (227 rows on average), the miss MLP finishes before the CPU starts, so the branches overlap for only 3--14\% of the reconstruction time.
Tables~\ref{tab:a100-prefill} and~\ref{tab:a100-stages} break the prefill path down; they come from a separate run on 16 requests.
On the M5 Pro, the whole cached path costs 2.2--2.5~ms per decode step over the 28 layers.

\begin{table}[!htbp]
\centering\footnotesize
\setlength{\tabcolsep}{3pt}\renewcommand{\arraystretch}{1.05}
\begin{tabular*}{\linewidth}{@{\extracolsep{\fill}}lrrrrr@{}}
\toprule
Setting & Baseline & Forced miss & Cached & \shortstack{Fixed cost\\(forced miss $-$ baseline)} & \shortstack{Serving the hits\\(cached $-$ forced miss)}\\
\midrule
Batch of 4,096 rows & 414.0 & 437.2 & 455.9 & +23.2 (0.83 per layer) & +18.7\\
One request (227 rows) & 91.5 & 119.1 & 150.6 & +27.6 (0.98 per layer) & +31.5\\
\bottomrule
\end{tabular*}
\caption{\textbf{A100 prefill with the 4~GiB/layer cache (ms).}}
\label{tab:a100-prefill}
\end{table}

\begin{table}[!htbp]
\centering\footnotesize
\setlength{\tabcolsep}{3pt}\renewcommand{\arraystretch}{1.05}
\begin{tabular*}{\linewidth}{@{\extracolsep{\fill}}lrrr@{}}
\toprule
Stage & Host & GPU kernels & Copies\\
\midrule
Router, both token types & 11.4 & 7.0 & --\\
Lookup and support check & 2.7 & 1.5 & --\\
Routing decision copied to the host, and the wait for it & 8.3 & 2.8 & 0.8\\
Original MLP on the miss rows (submit / run) & 15.7 & 106.8 & --\\
CPU reconstruction of the hit rows, and their copy to the GPU & 84.0 & -- & 14.3\\
Assembly of the layer output & 2.7 & 0.5 & 0.1\\
Waiting for the previous pinned buffer & 1.6 & -- & --\\
Other host dispatch of the cached path (allocation, gather and scatter, checks) & 31.1 & -- & --\\
\bottomrule
\end{tabular*}
\caption{\textbf{The cached MLP path in one 4,096-row A100 prefill batch, by stage, summed over the 28 cached layers (ms).} Host times come from a profiled pass, which lengthens them, so they show proportions.}
\label{tab:a100-stages}
\end{table}

\runin{Why prefill is slower on the A100.}
Hit rates that vary across layers do not explain the slower A100 prefill.
The breakdown shows that the cost comes from the execution path, in three parts.
First, a fixed host cost per cached layer, paid even when nothing hits: with every lookup forced to miss, prefill still costs 0.83--0.98~ms more per layer.
Second, copying the hit rows back cancels the kernel time they save: MLP kernel time falls by 12.5~ms per batch, but copying the hit rows to the GPU adds 14.5~ms.
Third, CPU reconstruction is hidden in a large batch and exposed in a single request.

\subsection{Batched decoding and the cached-layer set}

Table~\ref{tab:batched-decode} gives decode throughput at batch 1 to 16, with the cache in all 28 cached layers and in only the seven layers with the highest decode hit rate (layers 4--8, 26 and 28 for the 1~GiB/layer cache; layers 4--6 and 27--30 for the 4~GiB/layer cache).
On the M5 Pro with BF16 weights the seven layers keep decoding faster up to batch 8 and within about 1\% of the baseline at batch 16, where all 28 layers are 7--13\% slower; on the A100 they halve the BF16 loss at batch 16, from 16\% to 7\%.
At batch 1 and 2, all 28 layers gain more.
The number of cached layers is thus a deployment choice that needs no rebuild.

\begin{table}[!htbp]
\centering\footnotesize
\setlength{\tabcolsep}{3pt}\renewcommand{\arraystretch}{1.05}
\begin{tabular*}{\linewidth}{@{\extracolsep{\fill}}lrrrrr@{}}
\toprule
Configuration & Batch 1 & Batch 2 & Batch 4 & Batch 8 & Batch 16\\
\midrule
M5 Pro, BF16 baseline (tokens/s) & 17.3 & 32.3 & 62.1 & 114.6 & 184.0\\
\quad + 1 GiB/layer & +19.3 / +9.3 & +10.7 / +6.0 & +3.6 / +5.2 & $-$3.8 / +2.5 & $-$13.0 / $-$1.1\\
\quad + 4 GiB/layer & +35.2 / +11.3 & +23.4 / +7.5 & +11.8 / +8.1 & +4.7 / +5.8 & $-$7.2 / +0.1\\
M5 Pro, 4-bit baseline (tokens/s) & 53.1 & 91.2 & 148.5 & 170.9 & 204.4\\
\quad + 1 GiB/layer & +1.9 / +4.2 & $-$4.0 / +0.6 & $-$7.5 / 0.0 & +1.7 / +3.4 & $-$3.0 / +1.3\\
\quad + 4 GiB/layer & +9.4 / +5.9 & $-$1.4 / +0.9 & $-$5.5 / +1.7 & +5.7 / +4.8 & +1.1 / +1.7\\
A100, BF16 baseline (tokens/s) & 61.7 & 122.4 & 234.6 & 431.5 & 745.6\\
\quad + 1 GiB/layer & +9.1 / +1.9 & +0.9 / +0.2 & $-$8.0 / $-$2.1 & $-$7.3 / $-$6.4 & $-$15.7 / $-$7.1\\
\quad + 4 GiB/layer & +15.8 / +2.5 & +6.4 / +0.9 & $-$4.4 / $-$2.3 & $-$5.5 / $-$6.1 & $-$15.6 / $-$7.0\\
A100, GPTQ baseline (tokens/s) & 107.8 & 201.8 & 342.5 & 492.3 & 640.5\\
\quad + 1 GiB/layer & $-$4.4 / $-$2.7 & $-$9.5 / $-$4.1 & $-$9.2 / $-$4.0 & $-$10.3 / $-$6.9 & $-$3.7 / $-$1.8\\
\quad + 4 GiB/layer & $-$1.7 / $-$2.7 & $-$10.4 / $-$3.7 & $-$8.0 / $-$3.6 & $-$7.9 / $-$4.0 & $-$1.7 / $-$2.5\\
\bottomrule
\end{tabular*}
\caption{\textbf{Full-model decode by batch size on MME-Coarse.} Baseline rows give decode throughput; the other rows give its change against the baseline (\%), with the cache in all 28 cached layers / in the seven layers with the highest decode hit rate.}
\label{tab:batched-decode}
\end{table}

\begin{figure}[!htbp]
\centering
\includegraphics[width=0.95\linewidth]{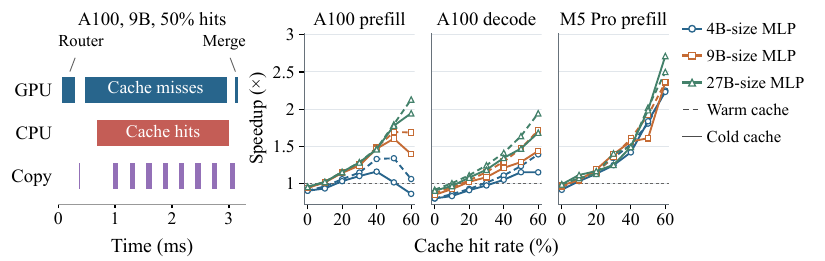}
\caption{\textbf{A cache hit yields a speedup when cache service is cheaper than the MLP (controlled single-MLP benchmark).}
Left: CPU reconstruction of hits overlaps GPU execution of misses in the controlled A100 prefill path.
Right: larger MLPs and slower hardware yield more speedup; a cold cache increases the cost of cache service.}
\label{fig:cache-execution-timeline}
\label{fig:runtime}
\end{figure}

\runin{A controlled single-MLP benchmark.}
To map the whole range of batch sizes, we extended the controlled benchmark of Appendix~\ref{app:synthetic-runtime} to batches of 1 to 4,096 rows and hit rates of 0 to 0.5, with each row hitting independently (Table~\ref{tab:single-mlp-batch}).
At batch 1 the cached MLP is faster from a hit rate of 0.1 on the M5 Pro and 0.2 on the A100.
On the M5 Pro, batch 2 to 128 stays within 7\% of the original MLP except at two points, and from batch 256 the cached MLP is 1.15--1.67$\times$ faster at hit rates of 0.3 and above.
On the A100, batch 2 to 256 is slower at every hit rate, because handing rows to the CPU at every layer costs more than the removed rows save, and the gain returns from batch 1,024.
Figure~\ref{fig:cache-execution-timeline} shows the timeline of the controlled prefill path.

\begin{table}[!htbp]
\centering\footnotesize
\setlength{\tabcolsep}{2.5pt}\renewcommand{\arraystretch}{1.05}
\begin{tabular*}{\linewidth}{@{\extracolsep{\fill}}rrrrrrrrrrrrr@{}}
\toprule
 & \multicolumn{6}{c}{A100, hit rate} & \multicolumn{6}{c}{M5 Pro, hit rate}\\
\cmidrule(lr){2-7}\cmidrule(l){8-13}
Batch & 0 & 0.1 & 0.2 & 0.3 & 0.4 & 0.5 & 0 & 0.1 & 0.2 & 0.3 & 0.4 & 0.5\\
\midrule
1 & 0.86 & 0.94 & 1.03 & 1.14 & 1.28 & 1.45 & 0.97 & 1.05 & 1.14 & 1.25 & 1.39 & 1.55\\
2 & 0.61 & 0.61 & 0.60 & 0.52 & 0.51 & 0.52 & 0.96 & 0.96 & 0.97 & 0.97 & 0.97 & 0.97\\
8 & 0.61 & 0.52 & 0.50 & 0.51 & 0.51 & 0.52 & 0.96 & 0.98 & 0.98 & 0.97 & 0.96 & 0.97\\
32 & 0.59 & 0.50 & 0.50 & 0.51 & 0.50 & 0.51 & 0.94 & 0.94 & 0.94 & 0.94 & 0.93 & 0.97\\
64 & 0.60 & 0.51 & 0.51 & 0.51 & 0.51 & 0.51 & 0.94 & 0.94 & 0.94 & 0.94 & 0.94 & 0.99\\
128 & 0.63 & 0.54 & 0.55 & 0.54 & 0.58 & 0.58 & 0.93 & 0.94 & 0.95 & 0.86 & 0.84 & 1.07\\
256 & 0.70 & 0.61 & 0.62 & 0.62 & 0.63 & 0.67 & 0.95 & 0.96 & 1.05 & 1.17 & 1.22 & 1.46\\
1,024 & 0.89 & 0.86 & 0.88 & 1.10 & 1.15 & 1.42 & 0.92 & 0.97 & 1.07 & 1.17 & 1.30 & 1.57\\
4,096 & 0.94 & 1.02 & 1.15 & 1.26 & 1.46 & 1.70 & 0.91 & 0.97 & 0.95 & 1.18 & 1.39 & 1.67\\
\bottomrule
\end{tabular*}
\caption{\textbf{Speedup of one cached 9B-shaped MLP over the original MLP, by batch size and hit rate.} Values above 1 mean that the cached MLP is faster.}
\label{tab:single-mlp-batch}
\end{table}

\subsection{Memory actually held}
Table~\ref{tab:model-results} measures steady-state performance after warm-up.
The 1~GiB/layer and 4~GiB/layer caches use only 1.1--1.2 and 8.1--8.5~GiB of resident predictor memory for MME-Coarse, against total serialized payloads of 17.77 and 96.36~GiB; only 35~MiB of it serves decoding.
To check that the gain does not depend on having seen the questions, we replayed the cache traffic of MME-Coarse as a stream of new questions, in random image order, through a memory tier of fixed size that starts empty and evicts the least recently used entries (Table~\ref{tab:memory-tier}).
Decoding carries most of the M5 gain (16.5 of the 20.5~ms saved per request), and on unseen questions a 4--8~GiB tier already holds 89--93\% of the decode entries.
Beyond the predictors, the Routers, the lookup directory and the support metadata take 1.8~GiB of GPU memory and 0.83~GiB of host memory, 2.7\% of the payload.
A deployment that caches only decoding can drop the image-token predictors and keep 41.75 of the 96.36~GiB.

\begin{table}[!htbp]
\centering\footnotesize
\setlength{\tabcolsep}{3pt}\renewcommand{\arraystretch}{1.05}
\begin{tabular*}{\linewidth}{@{\extracolsep{\fill}}lrrr@{}}
\toprule
Memory tier (LRU) & Decode hits in memory & Prefill hits in memory & All hits in memory\\
\midrule
2 GiB & 79\% & 65\% & 65\%\\
4 GiB & 89\% & 70\% & 71\%\\
8 GiB & 93\% & 75\% & 76\%\\
Unlimited & 93\% & 76\% & 76\%\\
\bottomrule
\end{tabular*}
\caption{\textbf{Share of hits whose entry is already in the memory tier when a question starts}, over the second half of a stream of unseen MME-Coarse questions (mean over 10 orders).}
\label{tab:memory-tier}
\end{table}

\subsection{Results with the host-synchronized runtime}
Table~\ref{tab:model-results-submitted} reports the full-model results measured with the host-synchronized A100 runtime.
The three 89.31 entries on MME-Coarse are three independent runs on the BF16, GPTQ and SmoothQuant backbones with the same total, 643 of 720 question--seed pairs correct, and different per-seed counts (standard deviations 1.05, 1.34 and 2.71).
SmoothQuant was not measured with the single-graph runtime.

\vspace{-2pt}
\begin{table}[!htbp]
\centering\footnotesize
\setlength{\tabcolsep}{1.4pt}\renewcommand{\arraystretch}{1.2}
\begin{tabular*}{\linewidth}{@{\extracolsep{\fill}}lr
  r@{\extracolsep{0pt}{\fontsize{6.5}{7}\selectfont$\pm$}}>{\fontsize{6.5}{7}\selectfont}r@{\,/\,}r
  @{\extracolsep{\fill}\hspace{2.8pt}}
  r@{\extracolsep{0pt}{\fontsize{6.5}{7}\selectfont$\pm$}}>{\fontsize{6.5}{7}\selectfont}r@{\,/\,}r
  @{\extracolsep{\fill}\hspace{2.8pt}}
  r@{\extracolsep{0pt}\,/\,}r
  @{\extracolsep{\fill}\hspace{2.8pt}}
  r@{\extracolsep{0pt}\,/\,}r@{}}
\toprule
Method & \shortstack{Predictor\\GiB} & \multicolumn{3}{c}{\shortstack{MME-Coarse\\Acc. / Hit (\%)}} & \multicolumn{3}{c}{\shortstack{MMStar-Coarse\\Acc. / Hit (\%)}} & \multicolumn{2}{c}{\shortstack{Prefill (ms)\\GPU / Wall}} & \multicolumn{2}{c}{\shortstack{Decode (ms)\\GPU / Wall}}\\
\midrule
BF16 & 0.00 & 91.53 & 0.87 & 0.00 & 71.60 & 1.20 & 0.00 & 332.9 & 414.1 & 16.0 & 18.1\\
\quad + Cache ($\tau{=}.001$, 1GiB) & 17.77 & 91.53 & 0.87 & 8.48 & 69.73 & 1.01 & 7.39 & 341.0 & 456.1 & 14.4 & 17.4\\
\quad + Cache ($\tau{=}.003$, 4GiB) & 96.36 & 89.31 & 1.05 & 27.67 & 70.67 & 1.15 & 24.09 & 317.0 & 466.0 & 13.4 & 16.4\\
\midrule
GPTQ W4A16 & 0.00 & 91.25 & 0.42 & 0.00 & 71.47 & 1.01 & 0.00 & 346.8 & 435.4 & 9.2 & 11.2\\
\quad + Cache ($\tau{=}.003$, 4GiB) & 96.36 & 89.31 & 1.34 & 27.48 & 68.67 & 1.15 & 23.94 & 335.9 & 488.3 & 8.6 & 11.8\\
\midrule
SmoothQuant W8A8 & 0.00 & 92.64 & 0.24 & 0.00 & 71.20 & 0.00 & 0.00 & 274.6 & 396.6 & 10.8 & 13.1\\
\quad + Cache ($\tau{=}.003$, 4GiB) & 96.36 & 89.31 & 2.71 & 27.49 & 69.60 & 1.06 & 23.90 & 267.9 & 469.7 & 9.8 & 13.1\\
\bottomrule
\end{tabular*}
\caption{\textbf{Host-synchronized runtime. Full-model results separate cache coverage from realized execution savings.}
The higher-coverage BF16 cache reduces batch-one decode wall-clock, while prefill and quantized compositions show that lower GPU activity need not produce an incremental latency gain.
GPU and wall-clock columns measured on A100; prefill is per 4,096-token cohort and decode per batch-one step.}
\label{tab:model-results-submitted}
\end{table}

\clearpage
\section{Full Benchmarks, Evidence Answers and Data Separation}
\label{app:full-benchmarks}

\subsection{All of MME and MMStar with paired intervals}
We reran both caches on all of MME (2,374 questions) and MMStar (1,500) on the A100, with three sampling seeds.
The rerun used a different GPU and runtime than Table~\ref{tab:model-results-submitted}, with the same inputs and seeds; its values differ from that table by 0.1--1.3 points, within the spread across seeds.
Each interval is a paired bootstrap over questions, with the three seeds of a question resampled together (10,000 resamples).
The caches are built from Cauldron General VQA, so coarse perception is their workload; the other categories are a workload shift.
The predictor-range width scales the range of inputs each predictor accepts relative to the range it was fitted on; outside it, the original MLP runs.
The paper uses 1.25, chosen on construction data alone; 0.9 is a runtime setting chosen on MMStar Math and Logical, the two shifted categories of Section~\ref{sec:workload-shift}, without looking at any other category.

\begin{table}[!htbp]
\centering\footnotesize
\setlength{\tabcolsep}{2.5pt}\renewcommand{\arraystretch}{1.05}
\begin{tabular*}{\linewidth}{@{\extracolsep{\fill}}llrrrrr@{}}
\toprule
 & & & \multicolumn{2}{c}{Width 1.25 (paper)} & \multicolumn{2}{c}{Width 0.9}\\
\cmidrule(lr){4-5}\cmidrule(l){6-7}
Benchmark & Cache & BF16 (\%) & Change & Hit (\%) & Change & Hit (\%)\\
\midrule
MME-Coarse (240) & 1 GiB & 91.39 & $-$0.28 ($-$1.81, +1.39) & 8.50 & -- & --\\
MME-Coarse (240) & 4 GiB & 91.39 & $-$0.83 ($-$2.92, +1.25) & 27.65 & -- & --\\
MMStar-Coarse (250) & 1 GiB & 71.87 & $-$1.07 ($-$3.33, +1.07) & 7.39 & -- & --\\
MMStar-Coarse (250) & 4 GiB & 71.87 & $-$0.80 ($-$4.13, +2.53) & 24.09 & -- & --\\
\midrule
MME, other (2,134) & 1 GiB & 84.46 & $-$2.30 ($-$3.08, $-$1.50) & 6.68 & $-$1.30 ($-$1.92, $-$0.69) & 4.82\\
MME, other (2,134) & 4 GiB & 84.46 & $-$2.17 ($-$3.00, $-$1.34) & 20.24 & $-$0.83 ($-$1.55, $-$0.11) & 14.04\\
MMStar, other (1,250) & 1 GiB & 65.44 & $-$1.97 ($-$3.25, $-$0.69) & 4.57 & $-$0.05 ($-$1.01, +0.93) & 3.06\\
MMStar, other (1,250) & 4 GiB & 65.44 & $-$6.88 ($-$8.69, $-$5.09) & 15.13 & $-$2.99 ($-$4.48, $-$1.55) & 9.70\\
\midrule
Full MME (2,374) & 1 GiB & 85.16 & $-$2.09 ($-$2.84, $-$1.36) & 6.87 & $-$1.24 ($-$1.83, $-$0.65) & 5.02\\
Full MME (2,374) & 4 GiB & 85.16 & $-$2.04 ($-$2.81, $-$1.28) & 21.04 & $-$0.98 ($-$1.66, $-$0.31) & 14.71\\
Full MMStar (1,500) & 1 GiB & 66.51 & $-$1.82 ($-$2.96, $-$0.71) & 4.91 & $-$0.07 ($-$0.91, +0.80) & 3.32\\
Full MMStar (1,500) & 4 GiB & 66.51 & $-$5.87 ($-$7.49, $-$4.29) & 16.21 & $-$2.78 ($-$4.07, $-$1.47) & 10.51\\
\bottomrule
\end{tabular*}
\caption{\textbf{Accuracy change against BF16 in points, with the 95\% paired interval, and the hit rate over the 28 cached layers.} Coarse perception at the paper's width; the shifted categories and the full benchmarks at both widths.}
\label{tab:full-bench}
\end{table}

\runin{MMStar Math and Logical.}
Table~\ref{tab:mathlogic} adds the uncached baselines for the two shifted categories of Section~\ref{sec:workload-shift}.

\begin{table}[!htbp]
\centering\footnotesize
\setlength{\tabcolsep}{3pt}\renewcommand{\arraystretch}{1.05}
\begin{tabular*}{0.7\linewidth}{@{\extracolsep{\fill}}lrr@{}}
\toprule
Configuration & Math & Logical\\
\midrule
BF16 & 64.00 $\pm$ 1.44 & 66.27 $\pm$ 1.89\\
GPTQ W4A16 & 60.53 $\pm$ 1.40 & 63.47 $\pm$ 1.15\\
SmoothQuant W8A8 & 55.73 $\pm$ 0.23 & 62.00 $\pm$ 0.40\\
BF16 + 4 GiB/layer cache, width 1.25 & 55.47 $\pm$ 2.84 & 57.07 $\pm$ 0.61\\
BF16 + 4 GiB/layer cache, width 0.9 & 61.33 $\pm$ 1.62 & 60.40 $\pm$ 1.74\\
\bottomrule
\end{tabular*}
\caption{\textbf{MMStar Math and Logical, 250 questions each:} accuracy (\%), mean $\pm$ standard deviation over three sampling runs.}
\label{tab:mathlogic}
\end{table}

\subsection{Answers with evidence}
We ran the evidence prompt of Figure~\ref{fig:token-layer-hits} on MME-Coarse and MMStar-Coarse with the deployed caches unchanged, three seeds, at widths 1.25 and 0.9 (Table~\ref{tab:evidence}).
The caches were built from short answers, so the explanation tokens were never seen during construction.
Answers run 30--42 tokens instead of 3--4.
Prefill coverage does not depend on the format (22--25\% with the 4~GiB/layer cache), while decode coverage falls from 51--56\% to 13\% with the 4~GiB/layer cache and from 36--39\% to 2.4--2.7\% with the 1~GiB/layer cache, so most generated tokens use the original MLP.
At width 1.25, accuracy stays within its 95\% interval of BF16 in all four settings.
On the M5 Pro, prefill is 2--6\% shorter in these runs and decoding runs at about baseline speed.

\begin{table}[!htbp]
\centering\footnotesize
\setlength{\tabcolsep}{3pt}\renewcommand{\arraystretch}{1.05}
\begin{tabular*}{\linewidth}{@{\extracolsep{\fill}}lrrrr@{}}
\toprule
Configuration & MME: change & MMStar: change & Hit, MME (\%) & Hit, MMStar (\%)\\
\midrule
BF16 (accuracy) & 92.50\% & 72.80\% & -- & --\\
1 GiB/layer, width 1.25 & $-$0.83 ($-$1.94, +0.14) & $-$0.40 ($-$2.00, +1.07) & 7.8 / 2.7 & 6.5 / 2.4\\
1 GiB/layer, width 0.9 & +0.14 ($-$0.69, +1.11) & $-$0.53 ($-$1.73, +0.53) & 5.8 / 1.4 & 4.4 / 1.3\\
4 GiB/layer, width 1.25 & $-$1.11 ($-$3.06, +0.69) & $-$2.67 ($-$6.13, +0.67) & 25.3 / 13.0 & 21.7 / 12.5\\
4 GiB/layer, width 0.9 & $-$0.69 ($-$2.50, +0.97) & $-$2.27 ($-$4.40, $-$0.13) & 18.0 / 8.8 & 14.5 / 8.3\\
\bottomrule
\end{tabular*}
\caption{\textbf{A100, answers with evidence on MME-Coarse (240) and MMStar-Coarse (250).} Accuracy change against BF16 in points, with the 95\% paired interval; hit rates are prefill / decode over the 28 cached layers.}
\label{tab:evidence}
\end{table}

\subsection{Does the error budget predict error on new inputs?}
We replayed both deployed caches at layers 2, 8, 16, 24 and 30 on the construction set and on two held-out sets: MME- and MMStar-Coarse, close to the construction distribution, and MMStar Math and Logical, a shift.
Overall error averages the cache's error over all tokens, with misses adding none, and is the quantity $\tau$ budgets; error per accepted token averages it over hits only.
Error per accepted token grows on new inputs, but the lookup and the support check send most shifted tokens back to the original MLP, so $\tau$ predicts the overall error on new inputs within 1.0--1.4$\times$ in the median (Table~\ref{tab:heldout-error}).
Tokens between widths 0.9 and 1.25 carry 1.5--2.0$\times$ the error per token of those within 0.9, and tokens beyond 1.25 would carry 5--7$\times$; they are only 0.8--3.0\% of all tokens, yet without the support check they would raise the overall error to 2.0--3.1$\times$ of the construction error (Table~\ref{tab:heldout-bands}).
Narrowing the width to 0.9 lowers it to 0.5--0.8$\times$, for 31--40\% fewer hits.

\begin{table}[!htbp]
\centering\footnotesize
\setlength{\tabcolsep}{3pt}\renewcommand{\arraystretch}{1.05}
\begin{tabular*}{\linewidth}{@{\extracolsep{\fill}}lrrrrrr@{}}
\toprule
 & \multicolumn{3}{c}{$\tau=.001$, 1 GiB} & \multicolumn{3}{c}{$\tau=.003$, 4 GiB}\\
\cmidrule(lr){2-4}\cmidrule(l){5-7}
Held-out / construction ratio & No check & 1.25 & 0.9 & No check & 1.25 & 0.9\\
\midrule
Overall error, close inputs & 2.00$\times$ & 1.01$\times$ & 0.53$\times$ & 2.09$\times$ & 1.37$\times$ & 0.77$\times$\\
Overall error, shifted inputs & 2.67$\times$ & 1.09$\times$ & 0.66$\times$ & 3.09$\times$ & 1.34$\times$ & 0.57$\times$\\
Error per accepted token, close inputs & 5.3$\times$ & 3.6$\times$ & 3.0$\times$ & 4.0$\times$ & 2.8$\times$ & 2.4$\times$\\
Error per accepted token, shifted inputs & 16.0$\times$ & 10.1$\times$ & 8.5$\times$ & 12.0$\times$ & 5.9$\times$ & 5.4$\times$\\
Largest overall error (layer 2, shifted) & 5.52$\times$ & 3.30$\times$ & 1.98$\times$ & 4.37$\times$ & 3.16$\times$ & 2.15$\times$\\
\bottomrule
\end{tabular*}
\caption{\textbf{Error on held-out inputs as a ratio to the construction-set error at width 1.25} (median over five layers), without the support check, with it at width 1.25, and at width 0.9.}
\label{tab:heldout-error}
\end{table}

\begin{table}[!htbp]
\centering\footnotesize
\setlength{\tabcolsep}{3pt}\renewcommand{\arraystretch}{1.05}
\begin{tabular*}{\linewidth}{@{\extracolsep{\fill}}lrrrr@{}}
\toprule
 & \multicolumn{2}{c}{$\tau=.001$, 1 GiB} & \multicolumn{2}{c}{$\tau=.003$, 4 GiB}\\
\cmidrule(lr){2-3}\cmidrule(l){4-5}
Tokens & Close & Shifted & Close & Shifted\\
\midrule
Share of tokens, within 0.9 & 4.5\% & 1.6\% & 15.2\% & 4.8\%\\
Share of tokens, 0.9 to 1.25 & 1.6\% & 1.0\% & 7.7\% & 3.5\%\\
Share of tokens, beyond 1.25 & 1.0\% & 0.8\% & 2.2\% & 3.0\%\\
Error per token, within 0.9 & 3.0$\times$ & 8.5$\times$ & 2.4$\times$ & 5.4$\times$\\
Error per token, 0.9 to 1.25 & 6.1$\times$ & 13.1$\times$ & 3.5$\times$ & 7.2$\times$\\
Error per token, beyond 1.25 & 24.1$\times$ & 45.9$\times$ & 17.6$\times$ & 31.0$\times$\\
\bottomrule
\end{tabular*}
\caption{\textbf{Held-out tokens by the smallest predictor-range width that accepts them:} their share of all tokens, and their error per token as a ratio to the construction-set error per accepted token (median over five layers). Tokens beyond 1.25 are sent back to the original MLP at the paper's width; the error shown is what the predictor would have produced for them.}
\label{tab:heldout-bands}
\end{table}

\subsection{Data roles and separation from the evaluation sets}
Predictor fitting and candidate-error estimation use the construction set, all of Cauldron General (1.51M question--answer pairs over 346,153 images).
Layer selection uses 1,000 questions from the same population, so it is not disjoint from fitting.
The predictor-range width of 1.25 was chosen on construction data alone, before any benchmark was evaluated: on layer-16 Cauldron activations, widening it from 1.0 to 1.25 added 1.2 points of coverage at a 2.7\% relative increase in error.
No construction step uses evaluation data.
We hashed the decoded pixels (SHA-256) of all 346,153 construction images and all 2,607 images of the full MME and MMStar: no evaluation image appears in the construction set.
A perceptual hash also finds 53 evaluation images that show the same COCO or Visual Genome photograph as a construction image at a different resolution or encoding (77 questions).
The cache does not hit more often on them (6.94\% against 6.57\% on MME-Coarse with the 1~GiB/layer cache, 20.58\% against 20.14\% with the 4~GiB/layer cache), and removing all 77 questions moves the accuracy change on the full benchmarks by at most 0.2 points.

\clearpage
\section{Construction Cost}
\label{app:construction-cost}

A layer has about 7.3 million candidate regions.
Fitting every one of them at the full 4,096-dimensional MLP output would need about 15.5~TB per layer for the running sums the predictors are fit from, 8 to 12 times the host memory of the node, so predictor fitting runs in the three passes of Appendix~\ref{app:tree-construction}.
Pass 1 counts the tokens in each candidate region and runs the price sweep of the dynamic program (33~GB).
Pass 2 scores every candidate region with a 128-dimensional proxy of the output, which needs 21 times less memory (about 0.7~TB), and selects the regions the cache keeps; in an audit on layer 16, the proxy's error estimates for 84 cache settings match the exact fit (Pearson 0.9999, identical ranking).
Pass 3 fits the exact 4,096-dimensional predictors only for the about 0.76 million selected regions, quantizes them to INT8 and replays the model once more to finalize the cache (0.72~TB).
Table~\ref{tab:construction-cost} times every stage on one node (8 $\times$ H100 80~GB, 192 vCPUs of an Intel Xeon Platinum 8481C, 1.68~TiB of host memory).

\begin{table}[!htbp]
\centering\footnotesize
\setlength{\tabcolsep}{3pt}\renewcommand{\arraystretch}{1.05}
\begin{tabular*}{\linewidth}{@{\extracolsep{\fill}}lrrr@{}}
\toprule
Stage & Time & Peak host & Peak GPU (per H100)\\
\midrule
Activation collection & 1,380 s & 164 GB & 73 GiB\\
Spectral solve (anchors) & 1,017 s & 8 GB / token type & 21.1 GB\\
Router targets (coordinates of training rows) & 766 s & up to 430 GB & 22 GB\\
Router training & 1,532 s & 84 GB & 0.22 GB\\
Fitting, pass 1 (counts, DP price sweep) & 6,944 s & 33 GB & 66.5 GiB\\
Fitting, pass 2 (128-d proxy) & 7,613 s & 620 GB & 67.1 GiB\\
Fitting, pass 3 (exact fit, replay) & 12,390 s & 0.72 TB & 68.9 GiB\\
\midrule
Total & 31,750 s (8.8 h) & 0.72 TB & 73 GiB\\
\bottomrule
\end{tabular*}
\caption{\textbf{Construction cost per layer for the $\tau=.003$, 4~GiB/layer cache}, median over layers.}
\label{tab:construction-cost}
\end{table}

Layers are independent: the 28 layers take about 1,980 H100-hours, or about 10 hours when built in parallel.
Each pass replays the model instead of storing per-token activations, so the passes are bound by GPU compute, not by reading data.
A full rebuild after a workload shift takes the same 8.8 hours per layer, or 7.5 hours when the Router is kept.
A shift does not need one: the supplemental tree of Section~\ref{sec:workload-shift} keeps the original cache and Router and adds a small tree queried only on misses, which takes about 16 minutes per layer.
Beyond the 96.4~GiB predictor payload of the 28 layers, the Routers, the prefix directory and the support metadata take 1.8~GiB of GPU memory and 0.83~GiB of host memory, 2.7\% of the payload.

\end{document}